%% file: root.tex
\pdfoutput=1

\documentclass[Afour,sageh,times]{sagej}

\usepackage{moreverb,url}
\usepackage{booktabs,tabularx,pifont}
\usepackage{multirow}
\usepackage{graphicx}
\usepackage[colorlinks,bookmarksopen,bookmarksnumbered,citecolor=red,urlcolor=red]{hyperref}
\usepackage[capitalize]{cleveref}
\usepackage{colortbl}
\usepackage{rotating}
\usepackage{pifont}
\usepackage{circledsteps}
\usepackage{makecell}
\usepackage{graphicx}
\usepackage{subcaption}

\usepackage{xcolor}
\usepackage{tikz}
\usetikzlibrary{arrows.meta,positioning,calc}
\usepackage{fontawesome5}
\usepackage{amsmath}

\newcommand{\cmark}{\textcolor{green!60!black}{\ding{51}}}\newcommand{\xmark}{\textcolor{red!75!black}{\ding{55}}}\newcommand{\rgbtext}[2]{\textcolor[RGB]{#1}{#2}}
\makeatletter
\def\@maketitle{\vspace*{-34pt}\null\begin{center}
\begin{sf}
\begin{minipage}[t]{\textwidth-57.625mm}
  \vskip 12.5pt{\raggedright\titlesize\textbf{\@title} \par}\vskip 1.5em\vskip 12.5mm\end{minipage}\hspace{15mm}\begin{minipage}[t]{42.625mm}\mbox{}\end{minipage}
{\par\large\lineskip .5em{\raggedright\textbf{\@author}
      \par}}
     \vskip 40pt{\noindent\usebox\absbox\par}
    {\vspace{20pt}{\noindent\normalsize\@keywords}\par}
      \end{sf}
      \end{center}
      \vspace{22pt}
        \par}
\def\ps@title{\def\@oddhead{\parbox{\textwidth}{\mbox{}\\[-1pt]\noindent\rule{\textwidth}{0.5pt}}}\let\@evenhead\@oddhead
\let\@oddfoot\@empty
\let\@evenfoot\@empty}
\def\ps@sagepage{\let\@mkboth\@gobbletwo
\def\@evenhead{\parbox{\textwidth}{\normalsize\sagesf\thepage\hfill\mbox{}\\[-6pt]
\noindent\rule{\textwidth}{0.25pt}}}
\def\@oddhead{\parbox{\textwidth}{\normalsize\sagesf{\itshape{\leftmark}}\hfill\thepage\\[-6pt]
\noindent\rule{\textwidth}{0.25pt}}}
\let\@evenfoot\@empty
\let\@oddfoot\@empty}
\makeatother

\begin{document}

\newcommand{\papertitle}{{NeuROAM}: A Dataset for Large-Scale, Heterogeneous, Multi-Robot SLAM with Real Communication Measurements}
\title{\papertitle}
\renewcommand{\endpage}{\pageref{MainLastPage}}

\newcommand{\jointfirst}{\scalebox{1.35}{$\ast$}}
\newcommand{\equalcontrib}{\scalebox{1.2}{$\dagger$}}

\author{Aniket~Gupta\affilnum{1,\boldmath\jointfirst},
Zihao~Dong\affilnum{1,\boldmath\jointfirst},
Ajinkya~Bhandare\affilnum{1,\boldmath\equalcontrib},
Andrew~Snowdy\affilnum{1,\boldmath\equalcontrib},
Carlos~Anzola~Castellanos\affilnum{1,\boldmath\equalcontrib},
Abhinav~Reddy~Kowkuntla\affilnum{1},
Alenna~Spiro\affilnum{1},
Bishoy~Galoaa\affilnum{1},
Dennis~Giaya\affilnum{1},
Jasen~Levoy\affilnum{1},
Jonah~Jaffe\affilnum{1},
Lillian~Miles\affilnum{1},
Mia~Yim\affilnum{1},
Nikolas~R.~Sanderson\affilnum{1,2},
Parth~Mahajan\affilnum{1},
Raj~Harshit~Srirangam\affilnum{1},
Rohith~Poola\affilnum{1},
Srijan~Dokania\affilnum{1},
Tapan~Shashikant~Patil\affilnum{1},
Xiangyu~Bai\affilnum{1},
Zhexin~Xu\affilnum{1},
Sarah~Ostadabbas\affilnum{1},
Huaizu~Jiang\affilnum{1},
Michael~Everett\affilnum{1},
Hanumant~Singh\affilnum{1},
David~M.~Rosen\affilnum{1},
Alan~Papalia\affilnum{2}
}

\affiliation{\affilnum{1}Institute for Experiential Robotics, Northeastern University, Boston, MA, USA\\
\affilnum{2}University of Michigan, Ann Arbor, MI, USA\\
\affilnum{\jointfirst}Joint first authors. \affilnum{\equalcontrib}These authors contributed equally.}

\makeatletter
\setcounter{secnumdepth}{3}
\renewcommand{\@seccntformat}[1]{{\csname the#1\endcsname.}\hspace{0.5em}}
\makeatother
\DeclareRobustCommand{\secref}[1]{\cref{#1}}

\corrauth{Aniket Gupta, Institute for Experiential Robotics, Northeastern University, Boston, MA, USA}

\email{gupta.anik@northeastern.edu}

\input{sections/1_abstract_250}
\keywords{Data Set, Collaborative SLAM, Dynamic Scenes, Multi-Modal Perception, Communication Constraints}

\maketitle

\input{sections/2_introduction}
\input{sections/3_related_work}
\input{sections/4_data_collection_setup}

\input{sections/5_dataset}

\input{sections/6_experiments}

\input{sections/7_conclusion}

\begin{acks}
We thank Samriddhi~Singh, Trishal~Sai~Srinivas~Vengetela, Rituraj~Harish~Navindgikar,
Sriman~Raghav and Gowtham~Parasuraman for teleoperating the robots during the data collection.
We would also like to thank Brett Lopez and Yanlong Ma for their insightful feedback and support in
testing DLIOM multi.
\end{acks}

\begin{dci}
Michael Everett is currently employed by Boston Dynamics. His contributions to this manuscript were made in his capacity at Northeastern University.
\end{dci}

\begin{funding}
This work was funded by the Institute for Experiential Robotics at Northeastern University, with dataset collection and benchmarking conducted jointly by several research laboratories within the Institute. Alan Papalia was supported by the Institute for Experiential Robotics Postdoctoral Fellowship and by the DEVCOM Army Research Laboratory under awards W911NF-24-2-006 and SARA CRA W911NF-24-2-0017. David Rosen was supported in part by MIT Lincoln Laboratory through Air Force Contract FA8702-15-D-0001.
\end{funding}

\bibliography{references}

\input{sections/8_supplementary}

\end{document}

%% file: sections/1_abstract_250.tex
\begin{abstract}
Reliable collaborative SLAM (C-SLAM) requires robots to \emph{perceive} robustly enough to remain localized independently, \emph{associate} observations across viewpoints and platforms while rejecting false matches from perceptual aliasing, and \emph{communicate} over intermittent, bandwidth-limited links.
Existing multi-robot datasets capture only subsets of these challenges.
We present the Northeastern University Robotic Observation and Mapping (NeuROAM) dataset, collected simultaneously by five heterogeneous robots on Northeastern University's Boston campus.
NeuROAM comprises 67 sequences spanning 3.95\,h and 12.7\,km across 14 floors of two buildings and outdoor routes, including 28 elevator rides.
The robots record stereo images, LiDAR scans, inertial measurements, and inter-robot link statistics, all timestamped by a shared GNSS-disciplined clock.
We provide ground-truth trajectories in a common frame and 246 manually verified intra- and inter-robot revisits.
We benchmark eight single-robot SLAM systems and find that no method evaluated on complete multi-floor routes tracks all of them reliably.
Camera-based methods lose tracking during rapid motion in poorly lit or textureless areas, while LiDAR-based methods struggle in geometrically degenerate environments.
To separate local estimation errors from failures in collaborative mapping, we evaluate two C-SLAM systems with ground-truth odometry.
Even with unrestricted communication, both systems produce distorted team maps by accepting false loop closures between floors with similar layouts.
Replaying the measured communication links further limits collaboration, with both systems detecting substantially fewer inter-robot revisits.
NeuROAM provides a test bed for C-SLAM systems that sustain localization, resolve perceptual ambiguity, and make effective use of intermittent communication.
The dataset and payload design are available at \href{https://neufieldrobotics.github.io/NeuROAM/}{Project NeuROAM}.

\end{abstract}

%% file: sections/2_introduction.tex
\section{Introduction}

\input{figures/teaser}

Collaborative Simultaneous Localization and Mapping (C-SLAM), also commonly referred to as multi-robot SLAM, enables teams of robots to localize and construct consistent maps of large-scale environments.
By sharing observations, the robots can explore faster, reduce localization drift through inter-robot loop closures, and cover more ground than a single robot~\citep{burgard2005coordinated,lajoie2022towards}.
Teams in the DARPA Subterranean Challenge relied on multi-robot mapping to explore tunnels, caves, and underground urban spaces, where sensing was degraded and communication was limited~\citep{tranzatto_team_2022,chang_lamp_2022,ebadi2024present}.
C-SLAM deployments ask three things of a robot team. First, each robot must \emph{perceive}, staying localized in challenging conditions (e.g. dense crowds, in darkness, and during elevator rides). Second, the robots must \emph{associate} observations, recognizing the same place across viewpoints and platforms while rejecting matches between distinct places that look alike. Third, the robots must \emph{communicate} over intermittent links with limited bandwidth.

Despite recent advances in single-robot SLAM~\citep{shan2020lio,campos2021orb,teed2021droid,maggio2026vggt} and C-SLAM~\citep{tian2022kimera,lajoie2023swarm,greve2024collaborative,deng2025mne}, the available datasets still limit how well we can evaluate perception, data association, and communication together. For example, a gap in connectivity can prevent two robots from exchanging the observations needed to recognize a shared corridor. If the robots instead traverse similar corridors on different floors, the observations they exchange can lead to a false loop closure. Evaluating both cases requires synchronized sensor observations from the team, ground-truth trajectories in a common frame, and measurements of the radio links during the run. The Multi-Robot Planetary dataset measures inter-robot bandwidth on open, single-level terrain~\citep{lajoie2025multi}. Kimera-Multi covers indoor and outdoor campus routes but simulates communication range and disconnections~\citep{tian2022kimera}, while COSMO-Bench models connectivity from inter-robot distance~\citep{mcgann2025cosmo}. In the field, robot teams must perceive, associate, and communicate even when degraded sensing, perceptual aliasing, and intermittent connectivity occur together. Existing multi-robot datasets capture only subsets of these conditions (\cref{tab:dataset_capabilities}).

To enable evaluation under these real-world constraints, we introduce the \textbf{N}orth\textbf{e}astern \textbf{U}niversity \textbf{R}obotic \textbf{O}bservation \textbf{A}nd \textbf{M}apping (\textbf{NeuROAM}) dataset (\cref{fig:teaser}).
Five heterogeneous robots spanning wheeled, legged, and wheeled-legged locomotion were teleoperated simultaneously across Northeastern University's Boston campus.  The routes cover challenging conditions such as dense crowds, dark basements, indoor--outdoor transitions, and elevator rides between floors with similar layouts. 
Each robot carried a sensor suite and radio based on a common payload design.
Our benchmark evaluates each condition in turn. 
We first evaluate how well single-robot SLAM systems maintain tracking along these routes. We then evaluate C-SLAM with ground-truth odometry and unrestricted communication to isolate the effect of data association on the shared map, including false loop closures between floors. Finally, we repeat the C-SLAM evaluation with the measured radio links to determine how communication constraints affect loop closure detection and map accuracy.

\textbf{NeuROAM} provides the following:

\begin{itemize}
    \item \textbf{Measured inter-robot links.}
    Each robot logs signal strength and packet loss for every radio neighbor and periodically measures throughput to a selected peer. These measurements are synchronized with the sensor observations, allowing the links to be replayed as the team moves across campus, enters buildings, and travels between floors.

    \item \textbf{Simultaneous recordings from a heterogeneous team.}
    Spot, Hunter, Scout Mini, Go2, and Go2-W operated simultaneously, covering wheeled, legged, and wheeled-legged locomotion. Their overlapping routes allow us to evaluate place recognition across platform-dependent motion and viewpoints.

    \item \textbf{Campus-scale, multi-floor coverage.}
    NeuROAM contains 67 sequences totaling 3.95 hours and 12.7\,km across Northeastern University's Boston campus, including 14 floors across two buildings (\cref{fig:clock}). The routes include 28 elevator rides, unlit basements, dense crowds, and indoor--outdoor transitions. Similar layouts on different floors create opportunities for false loop closures both within and between robots.

    \item \textbf{Ground-truth trajectories and revisits.}
    Ground-truth poses are provided for all five robots in a common world frame. 
    A \emph{revisit} is a continuous segment of a robot's route that overlaps an earlier traversal by the same robot or another team member. Using ground-truth trajectories, we identified and manually verified 143 intra-robot and 103 inter-robot revisits. These annotations let us report which revisits a system detects, which it misses, and how many false loop closures it produces.

    \item \textbf{Multi-modal sensor payload.}
    Each robot carried a payload based on a common design, with stereo RGB cameras, a high resolution LiDAR, an IMU, a multi-band GNSS receiver, and a 2.4\,GHz long range mesh radio. A shared GNSS-disciplined time base synchronizes observations across sensors and robots.

    \item \textbf{Open data and hardware.}
    The release includes ROS~2 bags in MCAP format, per-payload calibrations in Kalibr format, ground-truth trajectories in TUM format, revisit annotations as a CSV file, and radio logs. The data, hardware specifications, and payload build instructions are available on the \href{https://neufieldrobotics.github.io/NeuROAM/}{Project NeuROAM}.
\end{itemize}

\input{tables/dataset_comparison}

Our experiments show how perception, data association, and communication affect tracking and map accuracy on NeuROAM. For perception, LiDAR-based methods track most sequences with sub-meter error, while camera-based methods trade accuracy for trajectory coverage. On the full-length routes, which include elevator rides and stair traversals between floors, every method we evaluated loses tracking or diverges at least once. To isolate data association, we give both C-SLAM systems exact odometry and allow unrestricted communication between all robot pairs. Even then, neither system produces an accurate team map. False loop closures between floors with similar layouts survive verification and robust estimation. In Swarm-SLAM, more than half of all intra-robot LiDAR loop closures connect different floors. To evaluate communication, we restrict data exchange to the periods when each robot pair was connected, at the throughput measured for that pair. Both systems then detect substantially fewer inter-robot revisits. With exact odometry, connectivity thus limits how much overlap the team can exploit, while perceptual aliasing across floors remains the main source of map error. 

\vspace{-10pt}

%% file: figures/teaser.tex
\definecolor{robotP0}{HTML}{1F77B4}
\definecolor{robotP1}{HTML}{FF5100}
\definecolor{robotP2}{HTML}{00B960}
\definecolor{robotP3}{HTML}{E3B51F}
\definecolor{robotP4}{HTML}{9467BD}
\providecommand{\robotkey}{}
\DeclareRobustCommand{\robotkey}[2]{\mbox{\textcolor{#1}{\rule{1.3ex}{1.3ex}}\,#2}}
\begin{figure*}
    \includegraphics[width=\textwidth]{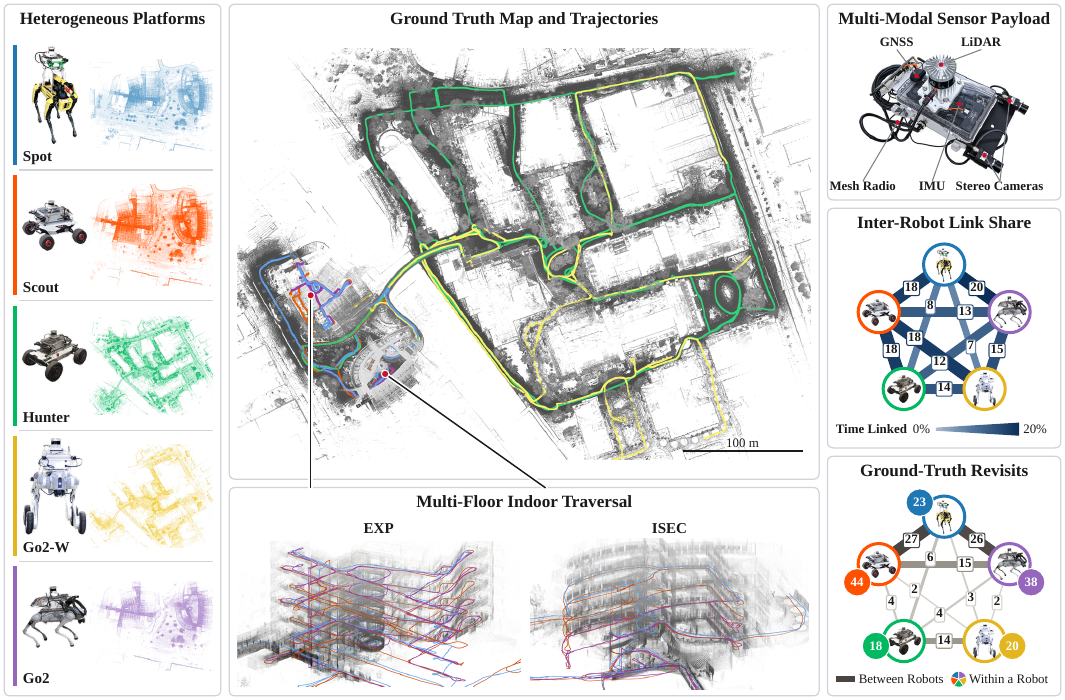}
    \caption{\textbf{The NeuROAM dataset.}
     Five heterogeneous robots recorded simultaneously across Northeastern University's Boston campus and multiple floors of the EXP and ISEC buildings. We use the same color for each robot throughout the paper (\robotkey{robotP0}{P0 (Spot)}, \robotkey{robotP1}{P1 (Scout)}, \robotkey{robotP2}{P2 (Hunter)}, \robotkey{robotP3}{P3 (Go2-W)}, \robotkey{robotP4}{P4 (Go2)}). Link share is the percentage of time that each pair of robots had a direct radio link. Ground-truth revisits count the stretches of route that a robot revisits itself (badges) or shares with another robot (edges).
    }
    \label{fig:teaser}
\end{figure*}

%% file: tables/dataset_comparison.tex
\begin{table*}[t]
    \centering
    \small
    \setlength{\tabcolsep}{2pt}
    \begin{tabular*}{\textwidth}{@{\extracolsep{\fill}} l c c c c c c c c c c @{}}
        \toprule
        \multirow{2}{*}{Dataset}
        & \multirow{2}{*}{Platform}
        & \multicolumn{5}{c}{Sensing Modalities}
        & \multicolumn{3}{c}{Environment} \\
        \cmidrule(lr){3-7} \cmidrule(lr){8-10}
        &
        & Camera & LiDAR & IMU & GPS/RTK & Radio
        & Indoor & Outdoor & Multi-level & Elevator\\
        \midrule
        MRCLAM~\citep{leungMrclam11}
            & 5W
            & \cmark & \xmark & \xmark & \xmark & \xmark
            & \cmark & \xmark & \xmark & \xmark \\

        AirMuseum~\citep{dubois_airmuseum_2020}
            & 3W, 1A
            & \cmark & \xmark & \cmark & \xmark & \xmark
            & \cmark & \xmark & \xmark & \xmark \\

        CoPeD~\citep{zhouCoped24}
            & 3W, 2A
            & \cmark & \cmark & \cmark & \cmark & \xmark
            & \cmark & \cmark & \xmark & \xmark \\

        S3E~\citep{feng2024s3e}
            & 3W
            & \cmark & \cmark & \cmark & \cmark & \xmark
            & \cmark & \cmark & \xmark & \xmark \\

        CU-Multi~\citep{albinCumulti25}
            & 4W
            & \cmark & \cmark & \cmark & \cmark & \xmark
            & \xmark & \cmark & \xmark & \xmark \\

        Nebula~\citep{chang_lamp_2022}
            & 4W, 3L
            & \xmark & \cmark & \xmark & \xmark & \xmark
            & \cmark & \xmark & \cmark & \xmark \\

        Kimera-Multi~\citep{tianDataset23}
            & 8W
            & \cmark & \cmark & \cmark & \xmark & \xmark
            & \cmark & \cmark & \xmark & \xmark \\

        GRACO~\citep{zhu2023graco}
            & 1W, 1A
            & \cmark & \cmark & \cmark & \cmark & \xmark
            & \xmark & \cmark & \xmark & \xmark \\

        DiTer++~\citep{kim2025diter++}
            & 2L
            & \cmark & \cmark & \cmark & \xmark & \xmark
            & \cmark & \cmark & \xmark & \xmark \\

        MR Planetary~\citep{lajoie2025multi}
            & 1W, 2T
            & \xmark & \cmark & \cmark & \cmark & \cmark
            & \xmark & \cmark & \xmark & \xmark \\

        \midrule
        \textbf{NeuROAM (ours)}
            & \textbf{2W, 2L, 1WL}
            & \cmark & \cmark & \cmark & \cmark$^\dagger$ & \cmark
            & \cmark & \cmark & \cmark & \cmark \\
        \bottomrule
    \end{tabular*}
    \caption{
        \textbf{Taxonomy of multi-robot SLAM datasets.} Platforms: W=wheeled, L=legged, WL=wheeled+legged,
        T=tracked, A=aerial.
        $^\dagger$NeuROAM includes GPS primarily for cross-robot precise sensor
        time synchronization; due to operations indoors and near tall buildings,
        GPS data quality was often low.
    }
    \label{tab:dataset_capabilities}
\end{table*}

%% file: sections/3_related_work.tex
\section{Related Work}
\label{sec:related-works}

\subsection{Datasets for Single-Robot SLAM}
KITTI~\citep{Geiger2012CVPR}, EuRoC~\citep{burri2016euroc}, TUM~VI~\citep{schubert2018tumvi}, and Oxford RobotCar~\citep{maddern2017robotcar} established widely used benchmarks for single-robot SLAM.
Later datasets broadened coverage to campuses and large buildings~\citep{carlevaris2016nclt,ramezani2020newer,zhang2023hiltioxford,nguyen2024mcd,tao2026spires} and captured conditions such as changing illumination, darkness, and fog~\citep{zuniga2020vi,yin_m2dgr_2022,zhao2024subt}.
NUFR-M3F~\citep{kaveti2023challenges} includes multi-floor indoor routes with glass surfaces and elevator rides.
GrandTour~\citep{tuna2026grandtour} follows a quadruped in the field, while FusionPortableV2~\citep{wei2025fusionportablev2} uses the same sensor suite on a handheld rig, a quadruped, a wheeled robot, and a car.
These datasets cover a range of environments and platform types, but each traversal follows a single platform. Evaluating collaborative SLAM under realistic communication conditions requires simultaneous recordings from multiple robots.

\subsection{Datasets for C-SLAM}

\vspace{2pt}\noindent\textbf{Challenges in C-SLAM.}
In addition to the perceptual challenges exposed by single-robot datasets 
(e.g., degraded sensing~\citep{zhao2024subt} and multi-floor buildings~\citep{kaveti2023challenges}),
C-SLAM faces unique challenges.
In C-SLAM, robots must recognize places observed by teammates, often from
different platforms and viewpoints, and exchange data over limited and
intermittent links~\citep{lajoie2022towards}.

\vspace{2pt}\noindent\textbf{Existing Multi-Robot Datasets.}
Early datasets established the foundations for evaluating collaborative localization and mapping.
MRCLAM~\citep{leungMrclam11} introduced a five-robot indoor benchmark using fiducial landmarks and odometry, while AirMuseum~\citep{dubois_airmuseum_2020} incorporated wheeled and aerial platforms with stereo cameras and IMUs.
Subsequent datasets substantially expanded the scale and sensing capabilities of multi-robot evaluation: S3E~\citep{feng2024s3e}, CU-Multi~\citep{albinCumulti25}, and Nebula~\citep{chang_lamp_2022} provide kilometer-scale, long-horizon trajectories, while Kimera-Multi~\citep{tianDataset23}, GRACO~\citep{zhu2023graco}, and DiTer++~\citep{kim2025diter++} incorporate dynamic environments.
Other datasets focused on extending platform diversity: AirMuseum, GRACO, and CoPeD~\citep{zhouCoped24} combine ground and aerial robots, while Nebula~\citep{chang_lamp_2022} incorporates wheeled and legged platforms.
Together, these datasets broadened the scale, sensing, and platform diversity of multi-robot evaluation, but each captures only some of the challenges that deployed teams face (\cref{tab:dataset_capabilities}).

\vspace{2pt}\noindent\textbf{Communication Constraints.}
Communication determines which observations a robot can access, and therefore how well a team can resolve ambiguity or recover from local failures.
Few multi-robot datasets record the links between robots (\cref{tab:dataset_capabilities}).
The Multi-Robot Planetary dataset~\citep{lajoie2025multi} measures communication bandwidth, but on open, single-level terrain.
Kimera-Multi~\citep{tianDataset23} replays its recordings on robots connected by a wireless network, but the communication constraints in its evaluation are simulated, by disconnecting robots beyond a distance threshold, outside a radius around a base station, or at random.
COSMO-Bench~\citep{mcgann2025cosmo} instead builds C-SLAM back-end benchmarks from CU-Multi~\citep{albinCumulti25} and MCD~\citep{nguyen2024mcd}, using pose graphs generated by a front end and a distance-based communication model.
Such models make it easy to vary communication conditions and compare methods repeatably, but they do not capture how obstacles, interference, and protocol overhead affect real wireless links.
In contrast, NeuROAM provides the radio link state and throughput measured between the robots during data collection, both outdoors and inside cluttered, multi-floor buildings, so C-SLAM methods can be evaluated under the measured connectivity rather than a simulated model.

\subsection{Summary and Motivation for NeuROAM}
Deployed robot teams must perceive, associate, and communicate under adverse conditions that occur together, but existing multi-robot datasets capture only subsets of these conditions.
As \cref{tab:dataset_capabilities} shows, heterogeneous platforms, multi-modal sensing, communication measurements, and indoor--outdoor operation across multiple floors and elevators are rarely recorded together.
NeuROAM records these conditions together with five heterogeneous robots on a shared clock, so that C-SLAM can be evaluated both under individual challenges and under their combination.

%% file: sections/4_data_collection_setup.tex
\section{Data Collection Setup}

\input{sections/4a_hardware_setup}

\input{sections/4b_calibration}
\input{sections/4c_ground_truth_generation}

%% file: sections/4a_hardware_setup.tex
\subsection{Hardware Setup}
\label{sec:hardware-setup}

Five custom payloads were built, one per robot. Each integrates the sensors and a computing module in a waterproof electrical enclosure. \Cref{tab:sensors} lists the sensors.

\input{figures/hardware_setup}

\input{tables/sensors}

\input{figures/trajectories}

\vspace{2pt}\noindent\textbf{Internal Architecture and Computing.} The components are stacked on acrylic plates (\cref{fig:hardware-setup}). Every payload computes on a reComputer J3011 housing an NVIDIA Jetson Orin Nano 8\,GB (110110147), with a 2\,TB Samsung 990 EVO Plus SSD and an Anker Ultra Slim USB hub. System status is shown live on a 7-inch Waveshare touchscreen LCD on the enclosure.

\vspace{2pt}\noindent\textbf{Power Management.} Power is supplied via an internal battery or a direct connection to a 120\,V, 15\,A AC outlet. The internal source is a 14.4\,V, 6.8\,Ah, 8-cell Li-ion 18650 array (Inspired Energy NH3054HD34), which interfaces with an EB335A charging board for regulated output. With wall power connected through a barrel jack, the payload automatically runs on the higher-voltage source while recharging the battery. The charger output feeds a custom power distribution board (PDB), which supplies raw voltage to the LiDAR interface board and the Jetson, while a 5\,V buck converter (SparkFun BabyBuck AP63357) isolates and regulates power for the radio. A manual switch disables the charger output.

\vspace{2pt}\noindent\textbf{Vision System.} Each payload carries a forward-facing stereo pair of FLIR Blackfly S color cameras with 5\,MP global-shutter sensors and Tamron 8\,mm lenses, held on a rigid mount with a baseline of about 22\,cm (\cref{tab:calibration}). The synchronization board triggers both cameras simultaneously at 20\,Hz. Images are released at $1224 \times 1024$ pixels. Both cameras use auto-exposure, so image brightness can change abruptly at indoor-outdoor transitions.

\vspace{2pt}\noindent\textbf{LiDAR.} A LiDAR sensor is mounted to the top lid of each enclosure, utilizing a custom 3D-printed adapter to compensate for lid curvature and ensure a level mounting interface. 
Power, communication, and synchronization are managed by dedicated interface boards.

\vspace{2pt}\noindent\textbf{Inertial Measurements.} Inertial data are recorded using a VectorNav VN-100 IMU. On every payload, the IMU is mounted directly onto a 1/4-inch polyurethane rubber sheet (McMaster 8514K63, 30A Durometer). The IMU interfaces via an M80-FE21068F2-0450L cable assembly connected to a TTL-232R-5V-PCB FTDI adapter.

\vspace{2pt}\noindent\textbf{GNSS.} Each payload carries a SparkFun GNSS Timing Breakout (ZED-F9T) with a 30\,dB, 1575--1610\,MHz antenna (HG-GPSGL30M-SMA). The receiver records a 1\,Hz position fix and its raw observations. Because much of the data was recorded indoors or near tall buildings, the GNSS quality is often low, and the receiver serves mainly as the time source for the system clock described below.

\vspace{2pt}\noindent\textbf{Global System Clock.}\label{sec:sync}
The ZED-F9T receiver on each payload serves as the time base for all sensors.
It sends a pulse-per-second (PPS) signal and NMEA time messages to the Ouster, which stamps its data with GNSS time in hardware.
The PPS signal also drives the synchronization board, following \citep{gupta2025multiview}, that triggers both cameras simultaneously at 20\,Hz.
The Jetson clock is disciplined to GNSS time by chrony, which receives the NMEA messages and PPS through gpsd.
The camera and VN-100 drivers stamp each message with this host clock when it arrives, and both images of a stereo pair share one timestamp.
The recordings confirm that the five payloads share one time base, as also shown in \cref{fig:clock}.
Throughout every recording, the difference between the recorder's receive time and each message's timestamp stays small, positive, and constant, with less than 2\,ms of drift over up to 80\,min.
It is 0.6--0.9\,ms for the Ouster IMU, 112--127\,ms for point clouds, whose timestamp marks the start of the 100\,ms sweep, and about 35\,ms for images.
Because the Ouster takes its time from GNSS independently of the host, each host clock must stay within about a millisecond of GNSS time.
Stamping on arrival leaves fixed offsets between the sensors, which we estimate for each payload.
Camera timestamps are about 20\,ms later than the LiDAR time of the same instant, which is consistent with each frame being stamped only after exposure, readout, and USB transfer.
VN-100 measurements are also stamped on arrival, about 8--12\,ms late, so the camera lags the IMU by only 9--11\,ms.

\vspace{2pt}\noindent\textbf{Communication.}\label{sec:comm}
Each payload carries a Doodle Labs Mesh Rider radio (RM-2450-12M3), whose two antenna ports connect through bulkhead connectors (CA-MMNFBCN19) to a pair of 2.4\,GHz, 3\,dBi antennas (L-Com HG2403-NM) for 2$\times$2 MIMO operation.
A sixth radio serves as a base station.
All radios operate on a single 26\,MHz channel centered at 2450\,MHz, with the firmware adjusting the transmit power dynamically up to 32\,dBm.
They form a self-organizing mesh using the stock Doodle Labs firmware, in which batman-adv routes traffic over 802.11s links and forwards it over multiple hops when two nodes are out of direct range.

%% file: figures/hardware_setup.tex
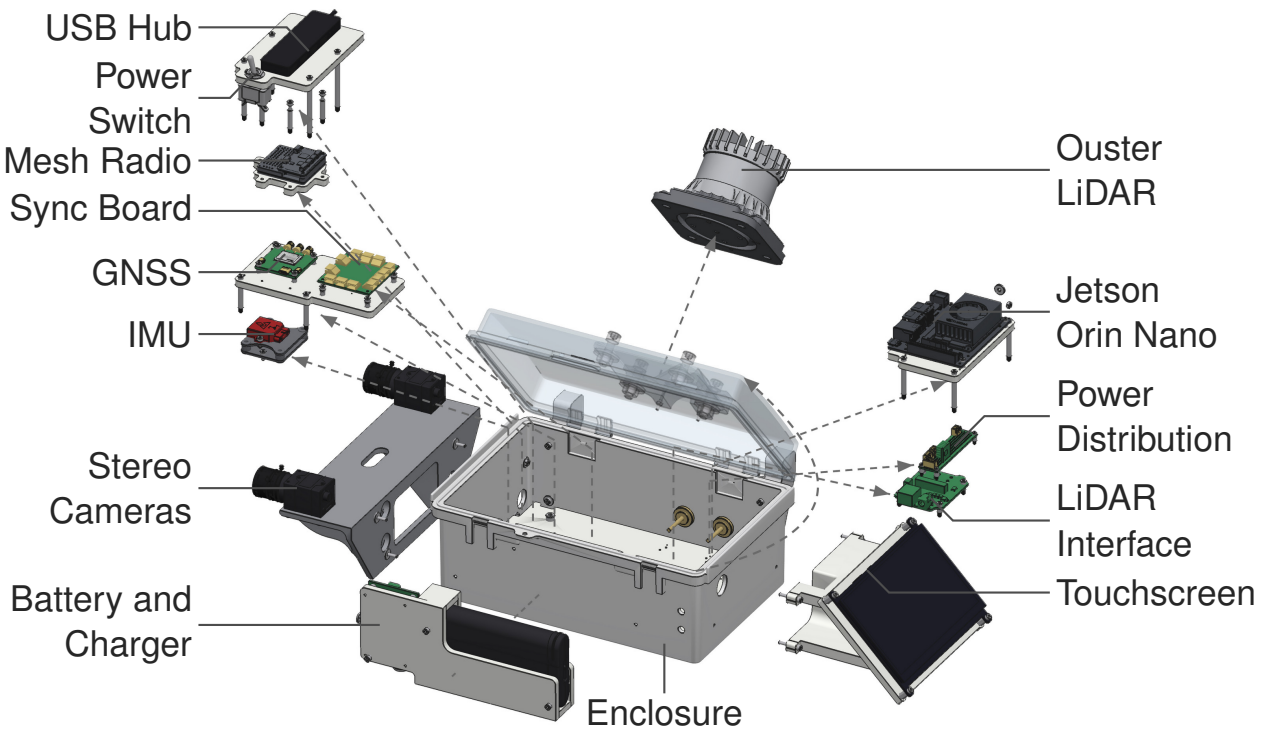
\begin{figure}[t]
\centering
\begin{tikzpicture}[x=1mm, y=1mm, font=\sffamily\footnotesize,
    call/.style={font=\sffamily\scriptsize, text=black!85, inner sep=1pt},
    lead/.style={draw=black!70, line width=0.4pt},
  ]
  \node[anchor=north west, inner sep=0pt] (d) at (15.2,0) {\includegraphics[width=52mm]{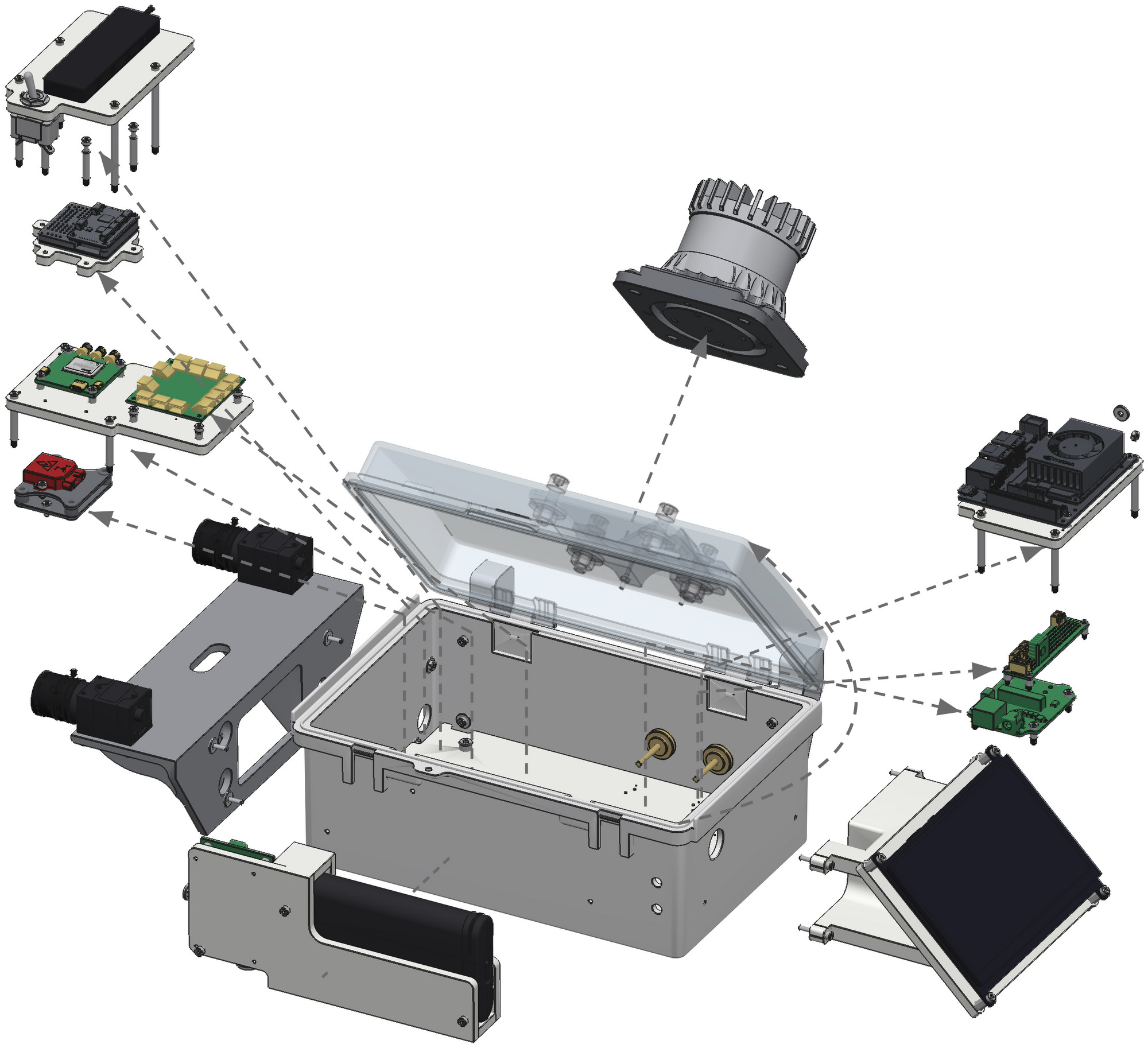}};
  \begin{scope}[shift={(d.south west)}, x={($(d.south east)-(d.south west)$)}, y={($(d.north west)-(d.south west)$)}]
    \foreach \u/\v/\e/\l/\txt in {0.10/0.937/0.072/0.970/USB Hub, 0.028/0.904/0.0/0.872/{Power\\Switch},
        0.075/0.785/0.075/0.785/Mesh Radio, 0.165/0.64/0.097/0.715/Sync Board, 0.07/0.655/0.047/0.63/GNSS,
        0.056/0.544/0.056/0.544/IMU, 0.085/0.33/0.085/0.33/{Stereo\\Cameras}, 0.19/0.14/0.19/0.14/{Battery and\\Charger}}
      \draw[lead] (\u,\v) -- (\e,\l) -- (-0.04,\l) node[call, anchor=east, align=right] {\txt};
    \foreach \u/\v/\e/\l/\txt in {0.649/0.772/0.649/0.772/{Ouster\\LiDAR}, 0.892/0.56/0.906/0.575/{Jetson\\Orin Nano},
        0.919/0.388/0.957/0.43/{Power\\Distribution}, 0.889/0.316/0.917/0.285/{LiDAR\\Interface},
        0.808/0.216/0.836/0.185/Touchscreen}
      \draw[lead] (\u,\v) -- (\e,\l) -- (1.04,\l) node[call, anchor=west, align=left] {\txt};
    \draw[lead] (0.551,0.114) -- (0.551,0.045) node[call, anchor=north] {Enclosure};
  \end{scope}
\end{tikzpicture}
\caption{\textbf{The sensor payload.} Every robot carries a common payload design: an Ouster LiDAR, stereo RGB cameras, a VectorNav IMU, a Doodle Labs mesh radio and a GNSS receiver, with a Jetson Orin Nano for computing.}\label{fig:hardware-setup}\end{figure}

%% file: tables/sensors.tex
\begin{table}[t]
\centering
\footnotesize
\setlength{\tabcolsep}{4pt}
\begin{tabularx}{\columnwidth}{@{}l r >{\raggedright\arraybackslash}X@{}}
\toprule
\textbf{Sensor} & \textbf{Rate} & \textbf{Model and specifications} \\
\midrule
Stereo camera & 20\,Hz & 2\,$\times$ FLIR Blackfly S BFS-U3-50S4C-C with Tamron M118FM08 8\,mm lens; Sony IMX547 1/1.8\,in color global-shutter CMOS \\
\addlinespace
\begin{tabular}[t]{@{}l@{}}LiDAR\\P0 (Spot)\\P2 (Hunter)\end{tabular} & 10\,Hz & Ouster OS1-128 ($128\times1024$); $360^\circ\times42^\circ$ FoV\\
\addlinespace
\begin{tabular}[t]{@{}l@{}}LiDAR\\P1 (Scout)\\P3 (Go2-W)\\P4 (Go2)\end{tabular} & 10\,Hz & Ouster OS1-32 ($32\times1024$); $360^\circ\times42^\circ$ FoV\\
\addlinespace
IMU & 200\,Hz & VectorNav VN-100; gyro $\pm2000^\circ$/s, $0.0035^\circ$/s/$\sqrt{\text{Hz}}$; accel. $\pm16\,g$, 0.14\,m$g$/$\sqrt{\text{Hz}}$ \\
\addlinespace
GNSS & 1\,Hz & u-blox ZED-F9T timing receiver with a 30\,dB active L1 antenna (1575--1610\,MHz) \\
\addlinespace
Radio & 0.2\,Hz & Doodle Labs RM-2450-12M3 Mesh Rider; 2.4\,GHz, $2\times2$ MIMO, two 3\,dBi antennas\\
\bottomrule
\end{tabularx}
\caption{\textbf{Sensor specifications.} Description of sensors used in the NeuROAM dataset.}
\label{tab:sensors}
\end{table}

%% file: figures/trajectories.tex
\begin{figure*}[t]
  \centering
  \includegraphics[width=\textwidth]{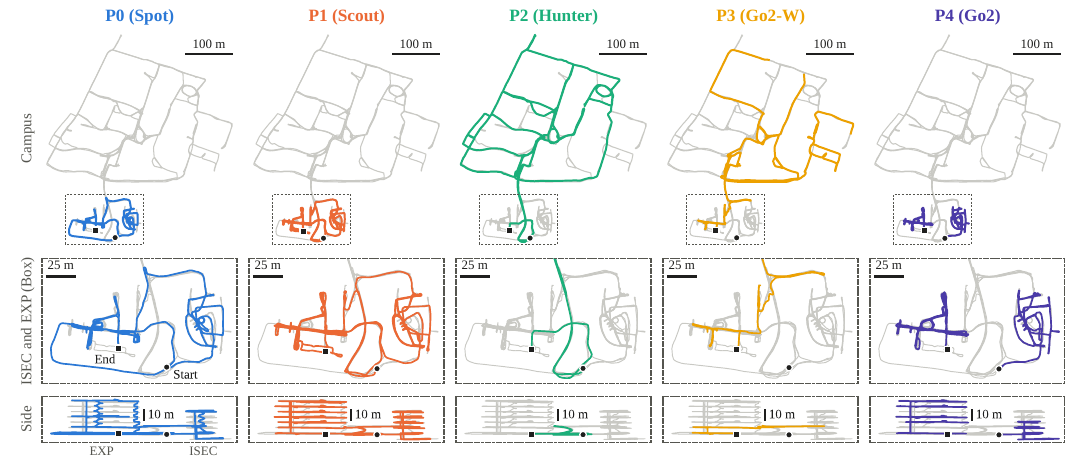}
  \caption{
      \textbf{Ground-truth trajectories of the five payloads.} 
      \textbf{\rgbtext{150, 150, 150}{Gray}}: The ground-truth trajectories of all five robots, expressed in a shared world frame (\cref{sec:gt}).
      The data from \textbf{\rgbtext{42, 120, 214}{P0 (Spot)}}, \textbf{\rgbtext{235, 104, 52}{P1 (Scout)}},
      and \textbf{\rgbtext{27, 175, 122}{P2 (Hunter)}} are one continuous recording each.
      \textbf{\rgbtext{237, 161, 0}{P3 (Go2-W)}} and \textbf{\rgbtext{74, 58, 167}{P4 (Go2)}} data are three continuous segments.
      The middle and bottom rows show the enlarged top-down and side views around the ISEC and EXP buildings, where the indoor sections of the dataset were collected.
  }
  \label{fig:trajectories}
\end{figure*}

%% file: sections/4b_calibration.tex
\subsection{Calibration}
\label{sec:calibration}

Every payload is calibrated on its own. Supplementary \cref{tab:calibration} gives the results, which
are released per payload in the Kalibr format~\citep{furgale2013unified}.

\vspace{2pt}\noindent\textbf{Camera--Camera.}
The intrinsics of the two cameras and the extrinsic between them are estimated with Kalibr's
multi-camera calibration, using a pinhole model with radial--tangential distortion.

\vspace{2pt}\noindent\textbf{Camera--IMU.}
The extrinsic and the time offset between the cameras and the VN-100 are estimated with Kalibr's camera--IMU calibration~\citep{furgale2013unified}.
Kalibr requires the white-noise density and bias random walk of each IMU axis, which we obtain for each unit from an Allan variance analysis of a static recording.
The white-noise densities are about $3\times10^{-3}$\,m\,s$^{-2}/\sqrt{\mathrm{Hz}}$ for the accelerometer and 1--2.5$\times10^{-4}$\,rad\,s$^{-1}/\sqrt{\mathrm{Hz}}$ for the gyroscope, and all noise parameters are released with the dataset.
We then run online stereo--inertial calibration on top of Kalibr, following VINS-Fusion~\citep{qin2019general}, to obtain the final time offsets in \cref{tab:calibration}.

\vspace{2pt}\noindent\textbf{Camera--LiDAR.}
The extrinsic and the time offset between the cameras and the LiDAR are estimated with our own target-based calibration.
A matte steel plate of 64$\times$88\,cm carrying an 8$\times$11 checkerboard of 80\,mm squares is moved by hand in front of the static payload for about two minutes, at distances of up to 11\,m, and is then held still facing the payload at 2 to 6\,m.
In every frame we detect the checkerboard corners in the image and segment the plate from the LiDAR sweep.
We then jointly optimize all plate poses, the extrinsic, and a range scale and offset for the LiDAR, minimizing the corner reprojection error together with the point-to-plane distance between the LiDAR points and the plate.
We formulate the calibration ourselves so that the range correction and the time offset can be estimated together with the extrinsic.
The range correction is needed because each LiDAR reads distances slightly long or short, within the manufacturer's specification, and this bias would otherwise shift the estimated translation along the optical axis.
The time offset is observable only while the plate moves, so it is estimated from the hand-held part of the recording as the value that minimizes the point-to-plane distance.
The resulting extrinsics are accurate to about 5\,mm laterally and vertically and 10\,mm along the optical axis.

%% file: sections/4c_ground_truth_generation.tex
\subsection{Ground Truth Generation}
\label{sec:gt}
\input{figures/clock}

Our localization ground truth is obtained by registering each robot's LiDAR scans to a dense prior map of the campus.
We recorded the data for this map in a separate collection with a 128-beam LiDAR.
The collection took place at night to minimize the number of pedestrians and other dynamic objects, which was possible because the map relies on LiDAR alone.
All scans, from this collection and from the robots, are first motion-corrected with the deskewing procedure of DLIO~\citep{chen2022direct}.
The keyframes of the map are roughly aligned by DLIOM~\citep{chen2023direct} and then refined with Hierarchical Bundle Adjustment (HBA)~\citep{liu2023large} for global consistency.
Glass and other reflective surfaces produce spurious returns that leave some keyframes misaligned after HBA, so we inspect the map and manually correct the keyframes whose alignment is visibly off. 
To get ground-truth poses, the motion-corrected scans from each payload are then registered to the map with Generalized ICP (GICP)~\citep{segal2009generalized}.
Inside an elevator car, the LiDAR observes only the moving car, so the horizontal pose is held fixed and the change in height is estimated from the VN-100's pressure measurements until the doors open and GICP registration resumes on the new floor.
The ground-truth poses are released in the TUM format (\texttt{timestamp tx ty tz qx qy qz qw}).
There is one pose per LiDAR sweep, at 10\,Hz, and each pose gives the Ouster's internal IMU frame (\texttt{os\_imu}) in the frame of the prior map, which all five robots share.
Because the poses are stamped on the common clock, systems built on any of the sensors can be evaluated against them through the calibrated extrinsics.

To evaluate C-SLAM, we also identify ground-truth \emph{revisits}.
A revisit is a continuous stretch of a robot's trajectory that passes within 5\,m horizontally and 1.5\,m vertically of an earlier part of a trajectory.
If the earlier part belongs to the same robot, the revisit is \emph{intra-robot}, and the two stretches must be more than 10\,m apart along the trajectory. Otherwise it is \emph{inter-robot}.
A SLAM system closes a \emph{loop} when it recognizes a previously visited place and adds a constraint between the two keyframes, and a single retraced corridor can yield many such loop closures.
We therefore count revisits rather than keyframe pairs, so that each retraced stretch counts as one opportunity to close a loop.
We exclude poses inside elevator cars because the cabin appears the same on every floor.
We manually verify each candidate using camera images and ground-truth-aligned LiDAR scans from both traversals.
After removing incorrect candidates, 143 intra-robot and 103 inter-robot revisits remain (\cref{tab:cslam_loops}, Supplementary \cref{fig:supp_gt_revisits}).
Because the cameras observe only the scene ahead, we evaluate visual place recognition on the 139 revisits where both traversals view the same scene, comprising 59 intra-robot and 80 inter-robot revisits.

To assess the accuracy of the ground truth, we re-register the ground-truth-aligned scans of the two traversals at each revisit with GICP and take the correction needed to align them as their disagreement.
The median correction is 1.0\,cm horizontally and 0.07$^\circ$ in rotation, with 90th percentiles of 2.9\,cm and 0.18$^\circ$.
Between different robots, the median is 1.5\,cm, slightly above the 0.9\,cm obtained when two halves of the same traversal are registered to each other, which reflects the repeatability of the registration itself.
When GICP registration resumes after an elevator ride, the height differs from the pressure-based estimate by at most 5\,cm.

%% file: figures/clock.tex
\begin{figure*}[t]
  \centering
  \input{figures/clock_table}
  \caption{\textbf{Timeline of Sequences.} Each block is a sequence, labeled with its number where
  space allows. 
  Hatched areas mark time without released data. For P0 (Spot), P1 (Scout), and P2 (Hunter) this time lies outside the robot's recording. The recordings of P3 (Go2-W) and P4 (Go2) are interrupted by frequent stops, so only their three longest segments are released.
  Beside each robot: its number of sequences, their time and ground-truth length, with the totals in bold below, and the conditions met by its benchmark sequences. Environment challenges are labeled by \condicon{dark}~low light, \condicon{texture}~little texture, \condicon{glare}~glass and glare,  \condicon{crowd}~crowds, \condicon{stairs}~stairs, \condicon{bridge}~bridge, \condicon{outdoor}~long outdoor route. All sensors of all payloads are stamped on one GNSS-disciplined clock.
  }
  \label{fig:clock}
\end{figure*}

%% file: figures/clock_table.tex
\definecolor{ink}{HTML}{1F1F1E}\definecolor{ink2}{HTML}{55554F}
\ifdefined\condh\else\newlength{\condh}\fi
\protected\gdef\condicon#1{\settoheight{\condh}{\faSquare}\csname condicon-#1\endcsname}
\expandafter\gdef\csname condicon-dark\endcsname{\faMoon}
\expandafter\gdef\csname condicon-texture\endcsname{\faSquare[regular]}
\expandafter\gdef\csname condicon-glare\endcsname{\faSun}
\expandafter\gdef\csname condicon-crowd\endcsname{\faUsers}
\expandafter\gdef\csname condicon-stairs\endcsname{\tikz[baseline=0pt,x=\condh,y=\condh]\fill (0,0) -- (1,0) -- (1,1) -- (0.667,1) -- (0.667,0.667) -- (0.333,0.667) -- (0.333,0.333) -- (0,0.333) -- cycle;}
\expandafter\gdef\csname condicon-bridge\endcsname{\tikz[baseline=0pt,x=\condh,y=\condh]{\fill (-0.15,0.70) rectangle (1.15,0.86); \fill (-0.15,0.70) -- (-0.15,0) -- (0.05,0) arc[start angle=180, end angle=0, x radius=0.45, y radius=0.50] -- (1.15,0) -- (1.15,0.70) -- cycle;}}
\expandafter\gdef\csname condicon-outdoor\endcsname{\faTree}
\expandafter\gdef\csname condicon-elevator\endcsname{\tikz[baseline=0pt,x=\condh,y=\condh]{\fill[even odd rule] (0.06,0) [rounded corners=0.12\condh] rectangle (0.94,1) (0.18,0.12) rectangle (0.82,0.88); \fill (0.5,0.80) -- (0.72,0.55) -- (0.28,0.55) -- cycle; \fill (0.5,0.20) -- (0.72,0.45) -- (0.28,0.45) -- cycle;}}
\begin{tikzpicture}[x=1pt, y=1pt, font=\rmfamily\scriptsize, inner sep=0pt,
    num/.style={anchor=east, text=ink}, head/.style={text=ink, font=\rmfamily\scriptsize\bfseries, anchor=base east},
    rule/.style={draw=ink2!60, line width=0.4pt}]
  \node[anchor=south west] at (0,0) {\includegraphics[width=369.08pt]{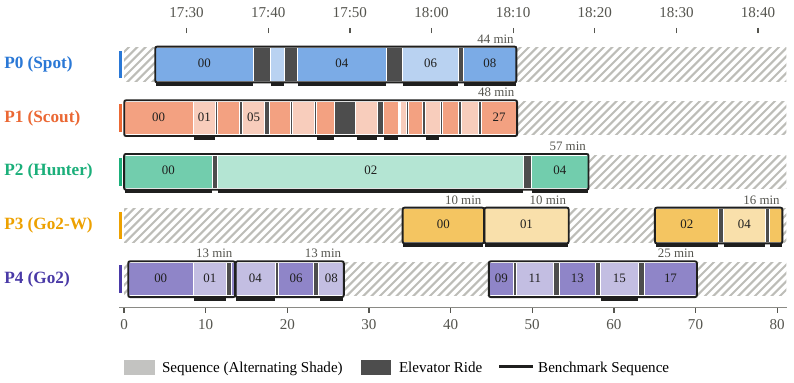}};
  \node[head] at (388.08,169.01) {Seq.};
  \node[head] at (420.08,169.01) {Time};
  \node[head] at (450.08,169.01) {Length};
  \node[head, anchor=base west] at (456.08,169.01) {Conditions};
  \draw[rule] (372.08,160.28) -- (494.08,160.28);
  \draw[rule] (372.08,36.27) -- (494.08,36.27);
  \node[num] at (388.08,148.05) {9}; \node[num] at (420.08,148.05) {44.2 min}; \node[num] at (450.08,148.05) {1.67 km};
  \node[anchor=west, text=ink] at (456.08,148.05) {\condicon{dark}\hspace{2.5pt}\condicon{texture}\hspace{2.5pt}\condicon{glare}\hspace{2.5pt}\condicon{stairs}};
  \node[num] at (388.08,123.09) {28}; \node[num] at (420.08,123.09) {48.1 min}; \node[num] at (450.08,123.09) {3.02 km};
  \node[anchor=west, text=ink] at (456.08,123.09) {\condicon{dark}\hspace{2.5pt}\condicon{texture}\hspace{2.5pt}\condicon{crowd}};
  \node[num] at (388.08,98.14) {5}; \node[num] at (420.08,98.14) {56.9 min}; \node[num] at (450.08,98.14) {3.56 km};
  \node[anchor=west, text=ink] at (456.08,98.14) {\condicon{crowd}\hspace{2.5pt}\condicon{bridge}\hspace{2.5pt}\condicon{outdoor}};
  \node[num] at (388.08,73.19) {7}; \node[num] at (420.08,73.19) {35.9 min}; \node[num] at (450.08,73.19) {2.52 km};
  \node[anchor=west, text=ink] at (456.08,73.19) {\condicon{glare}\hspace{2.5pt}\condicon{crowd}\hspace{2.5pt}\condicon{bridge}\hspace{2.5pt}\condicon{outdoor}};
  \node[num] at (388.08,48.24) {18}; \node[num] at (420.08,48.24) {51.8 min}; \node[num] at (450.08,48.24) {1.96 km};
  \node[anchor=west, text=ink] at (456.08,48.24) {\condicon{dark}\hspace{2.5pt}\condicon{texture}\hspace{2.5pt}\condicon{glare}\hspace{2.5pt}\condicon{crowd}};
  \node[num, font=\rmfamily\scriptsize\bfseries] at (388.08,26.31) {67}; \node[num, font=\rmfamily\scriptsize\bfseries] at (420.08,26.31) {3.95 h}; \node[num, font=\rmfamily\scriptsize\bfseries] at (450.08,26.31) {12.7 km};
\end{tikzpicture} 

%% file: sections/5_dataset.tex
\section{Dataset}
\label{sec:dataset}

\subsection{Overview}
\label{sec:overview}
The five robots of NeuROAM recorded simultaneously on Northeastern University's Boston campus, on one shared clock (\cref{fig:clock}).
They start together from one location and then follow separate routes that run along outdoor paths and through two multi-story buildings, ISEC and EXP (\cref{fig:trajectories}).
P0 (Spot), P1 (Scout), and P4 (Go2) operate mostly indoors, through corridors, dim basements, and glass-walled atria, while P2 (Hunter) and P3 (Go2-W) cover long outdoor routes, including crowded paths during class changes.
In total, the dataset contains 3.95\,h of robot operation and 12.7\,km of ground-truth trajectory, with approximately 568{,}000 camera images (284{,}000 stereo pairs) and 142{,}000 LiDAR sweeps.

\subsection{Organization and Format}
\label{sec:release}

\vspace{2pt}\noindent\textbf{Recordings, Segments and Sequences.}
The data are organized hierarchically.
Each robot's \emph{recording} is the single bag that contains all of its sensor streams over the collection.
A \emph{segment} is a continuous stretch of a recording, and each segment is divided into \emph{sequences}, which end at natural breaks such as a change of floor or building.
We release the full recordings of P0 (Spot), P1 (Scout), and P2 (Hunter), divided into 9, 28, and 5 sequences.
The recordings of P3 (Go2-W) and P4 (Go2) are interrupted by frequent stops, so for these robots we release only their three longest segments, divided into 7 and 18 sequences.
This gives 67 sequences in total.
Sequences are numbered in recording order and named after the place they cover, for example \texttt{05\_exp\_floor\_4} or \texttt{02\_neu\_campus}, and every elevator ride is a sequence of its own.

\vspace{2pt}\noindent\textbf{Data Format.}
The data are released as ROS~2 bags in the MCAP format, containing all the streams listed in \cref{tab:sensors}, with one bag per recording for P0 (Spot), P1 (Scout), and P2 (Hunter), and one bag per segment for P3 (Go2-W) and P4 (Go2).
Each payload comes with a JSON file that lists every sequence with its bag and its start and end time.
Because all payloads share a common clock (\cref{sec:sync}), images, LiDAR sweeps, and ground-truth poses from different robots can be associated by their timestamps.
Calibration, ground truth, and the ground-truth revisits are provided for each payload.
The radio logs use standard ROS~2 message types, with the radio status reports and iperf3 results stored as JSON text.

\subsection{Inter-Robot Communication}
\label{sec:comm-links}

\input{figures/comm_links}
\input{figures/comm_map}

Each payload logs the state of its radio every 5\,s by reading the link-state report that the Doodle Labs firmware maintains on the radio.
For every neighboring radio, the report gives the received signal strength on each antenna, the modulation and coding scheme, packet loss, and transmit retries, together with the batman-adv routing table and the link-quality score of each route.
We count two nodes as directly linked while either radio has received a frame from the other within the last 5\,s, and as linked over multiple hops while a route between them with a nonzero link-quality score has been refreshed within the last 10\,s.

To measure throughput, each payload also runs 1\,s TCP iperf3 tests to the other payloads on a fixed schedule driven by the common clock, and a scheduled test is skipped when its target is out of reach.
Each test records the achieved throughput, the number of retransmissions, and the round-trip time.
Apart from the monitoring, no other traffic used the mesh, so each test measures the throughput the link could carry at that moment.
Because a 1\,s test also includes TCP's ramp-up, these rates are conservative estimates of the link capacity.

\Cref{fig:comm_links} shows every link between the five robots and the base station over the collection.
The network is fully connected while the robots are together at the start, but once they disperse into the buildings it breaks into isolated pairs and single robots.
Direct links come up 60 times in 1.3\,h, and each robot is directly linked to another robot or the base station for 25--61\,\% of its released time.
Gaps in a payload's monitor logs, where the link state is unknown, are counted as unlinked, so these shares are lower bounds.
Multi-hop routes account for less than 0.5\,\% of any robot's time, so in practice two robots are either within direct range or likely unable to communicate at all.
Across the 366 completed iperf3 tests, the median throughput is 5.4\,Mbit/s, with 10th and 90th percentiles of 0.7 and 18\,Mbit/s, and the median round-trip time is 77\,ms.

\Cref{fig:comm_map} places these links on the campus map, coloring each robot's trajectory by the number of nodes it reaches directly.
All payloads are connected at the shared start, and links form again near the shared end and wherever robots come close to each other.
At comparable distances, link availability varies substantially with the environment.
Between 20 and 40\,m, nodes outdoors or on the same floor were linked in every sample, compared with 31\,\% of samples for nodes on different floors and only 10\,\% for pairs with one robot inside an elevator.
Outdoors, the probability of a link fell below 50\,\% at about 70\,m. For nodes two or more floors apart, no link was observed beyond 33\,m.
The logged link states can therefore be replayed to evaluate a C-SLAM system under the communication conditions measured during the collection, rather than under a distance-based model.

\input{figures/scenario}

\subsection{Applications}
\label{sec:enables}

NeuROAM enables, among others, the following research problems.

\vspace{2pt}\noindent\textbf{Communication-Aware C-SLAM.}
NeuROAM pairs overlapping robot trajectories with inter-robot bandwidth
measurements, making it possible to study when teammates can exchange
observations of a shared location and how delays affect map alignment.
All robots start at the same location, and their ground-truth trajectories
share a common world frame.
Three or more robots contribute data simultaneously for 54 of the
81\,min, with at least two robots in EXP for 13.8\,min, in ISEC for
8.1\,min, and outdoors for 17.5\,min.
Using the link measurements in \cref{sec:comm-links}, researchers can
compare policies for deciding which observations to transmit, when to
send them, and which teammate to send them to.
The shared ground truth supports evaluation of inter-robot loop closures,
map merging, and relocalization in a teammate's map under each policy.
Because the robots follow different routes, one can also measure how
quickly observations from across the campus become available to each
teammate under the recorded bandwidth constraints.

\vspace{2pt}\noindent\textbf{Cross-Platform Variation in Motion and Viewpoint.}
Although all robots carry the same sensor payload, the recorded motion varies substantially across platforms. 
Excluding elevator rides, the median magnitude of angular velocity ranges from 4.6$^\circ$/s on P1 (Scout) to 21$^\circ$/s on P4 (Go2), whose gait continuously rocks the payload.
Foot strikes on the legged platforms also produce large acceleration spikes. The 99.9th percentile of acceleration magnitude reaches 5.4\,$g$ on P4 (Go2) and 3.6\,$g$ on P0 (Spot), compared with 1.6\,$g$ and 2.6\,$g$ on the wheeled P1 (Scout) and P2 (Hunter), respectively, and 3.5\,$g$ on the wheel-legged P3 (Go2-W).
These differences allow SLAM methods to be evaluated across a wide range of platform dynamics while keeping the sensing hardware fixed.
Sensor mounting heights also vary from 0.3 to 1.1\,m above the ground, such that different robots observe the same place from different viewpoints, enabling the evaluation of cross-platform place recognition and loop closure under changes in sensor height.

\vspace{2pt}\noindent\textbf{Degraded Localization.}
NeuROAM contains many scenarios that can degrade localization and mapping
(\cref{fig:scenario}).
During the 28 elevator rides in NeuROAM, the cameras and LiDAR observe
only the cabin interior, so neither sensor directly measures the robot's
vertical displacement.
Even after the doors open, the robot may face a lobby nearly identical
to the one it just left (\cref{fig:scenario:aliasing}), making it difficult
to distinguish a floor change from a return to a previously visited place.
Elsewhere along the routes, dim corridors and blank walls offer few visual
features to track, while crowds can briefly obscure those that are visible.
At glass entrances, the cameras also undergo abrupt exposure changes as
the robots move between indoors and outdoors.
Glass walls and reflective floors reflect LiDAR beams, producing ghost points, which are spurious returns that appear behind the reflecting surface. On the long bridge, parallel walls constrain lateral motion, but the geometry barely changes along its length, so LiDAR registration constrains motion along the bridge only weakly.
\Cref{sec:res-where} identifies the locations where the evaluated methods lose track, providing specific route segments for testing failure detection and recovery.

%% file: figures/comm_links.tex
\begin{figure*}[t]
  \centering
  \includegraphics[width=\textwidth]{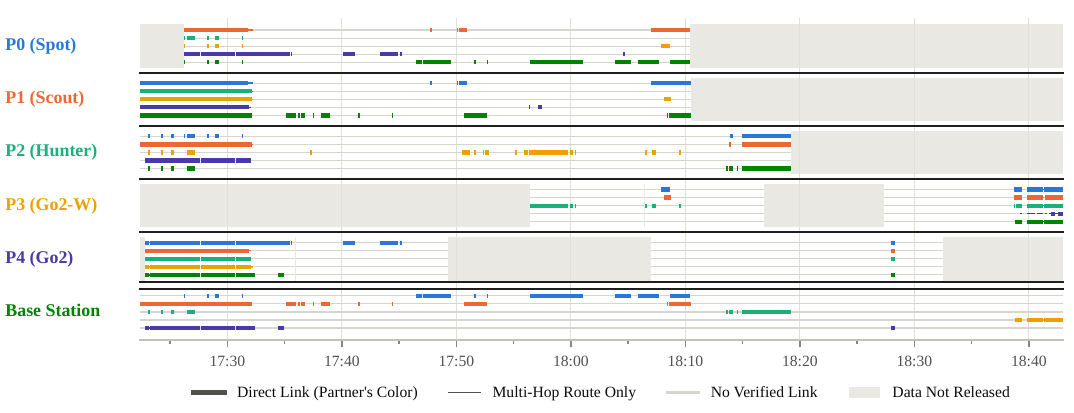}
  \caption{\textbf{Direct radio links of every node over the collection.} Each node has one band with one track per partner. A track is thick in the partner's color while the two nodes are directly linked, thin while they are linked only over multiple hops, and a light line when there is no verified link. Gray zones mark time without released data. 
  The base station records no data of its own, so its band shows the links seen in the robots' radio logs.
  }
  \label{fig:comm_links}
\end{figure*}

%% file: figures/comm_map.tex
\begin{figure*}[t]
  \centering
  \includegraphics[width=0.97\textwidth]{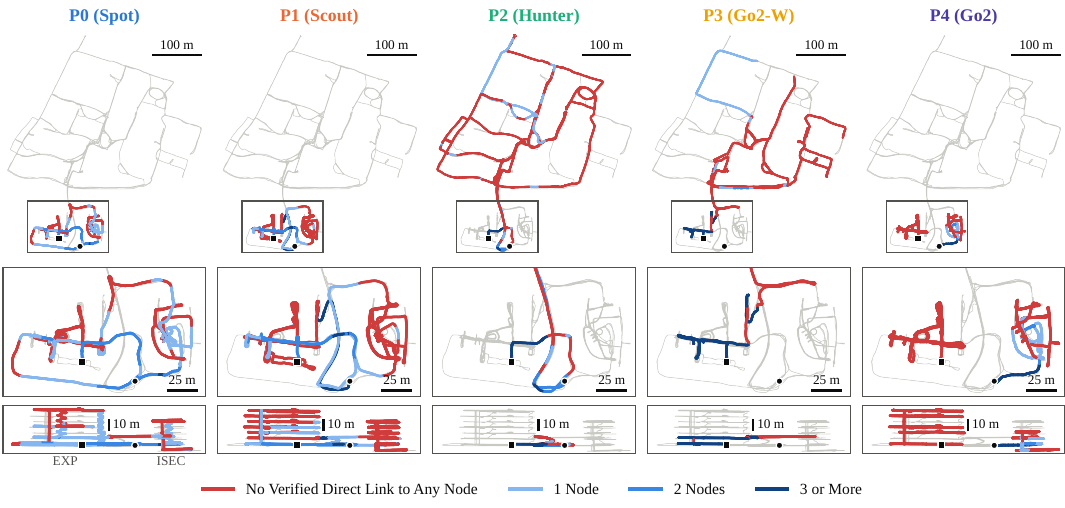}
  \caption{
    \textbf{Where each robot could communicate.} Each column shows one robot's released trajectory, colored by the number of nodes (robots or base station) it had a direct radio link to at that point.
    }
  \label{fig:comm_map}
\end{figure*}

%% file: figures/scenario.tex
\begin{figure*}[t]
    \centering
    \setlength{\fboxsep}{0pt}\setlength{\fboxrule}{0.5pt}

    \begin{subfigure}[t]{0.19\textwidth}
        \centering
        \fbox{\includegraphics[width=\dimexpr\linewidth-2\fboxrule\relax]{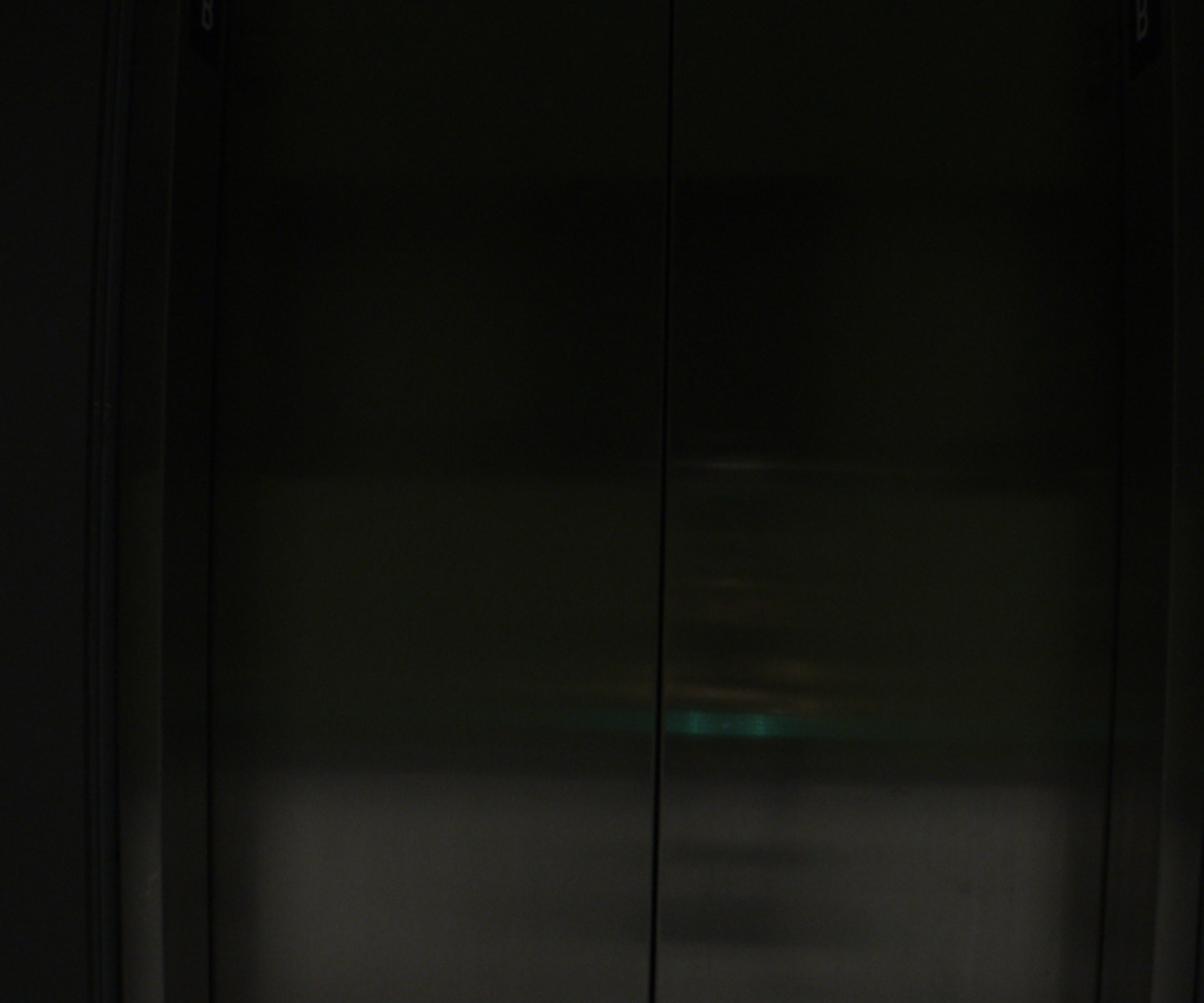}}
        \caption{Traversing multi-floor buildings using elevators.}
        \label{fig:scenario:elev}
    \end{subfigure}
    \hfill
    \begin{subfigure}[t]{0.19\textwidth}
        \centering
        \fbox{\includegraphics[width=\dimexpr\linewidth-2\fboxrule\relax]{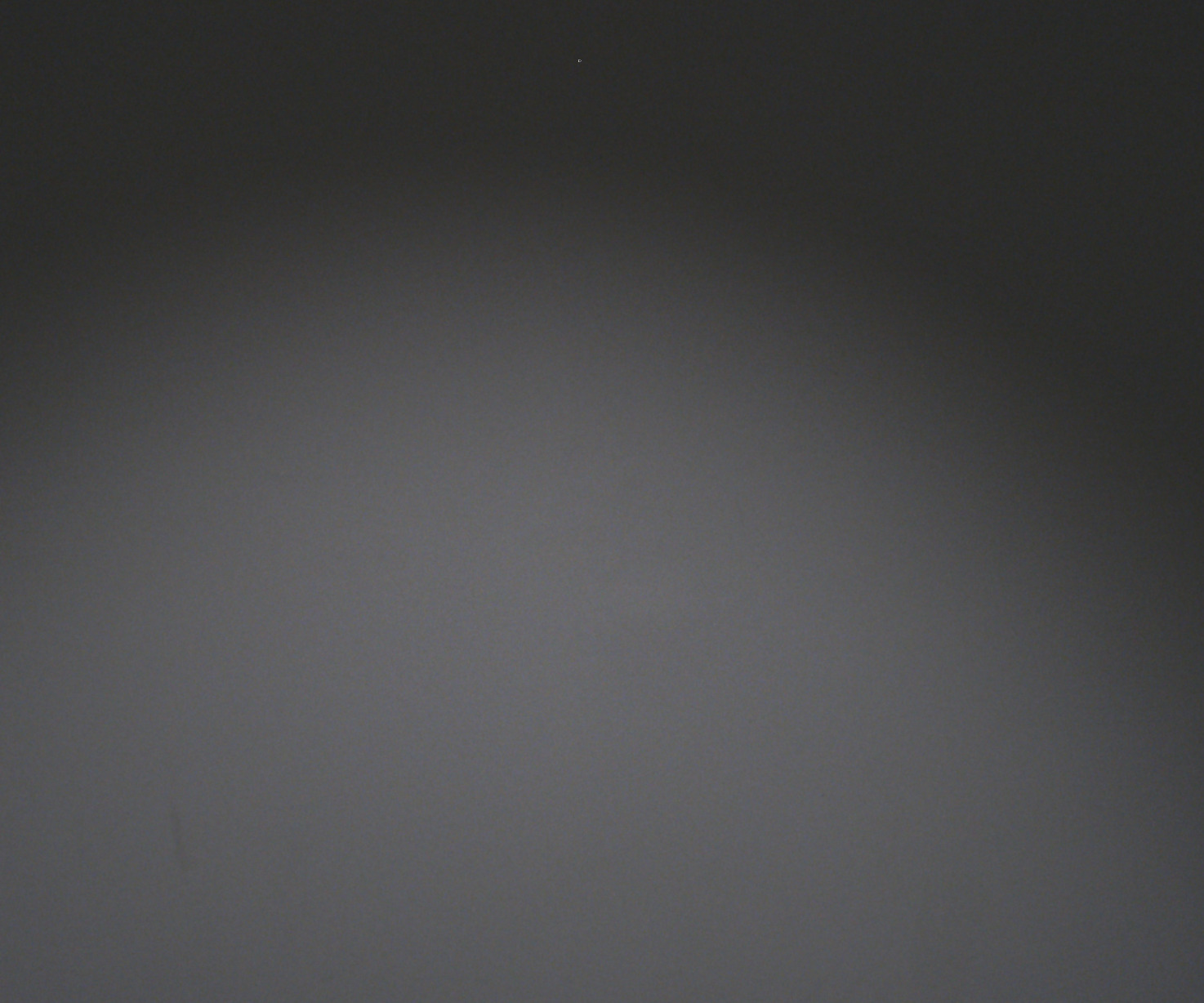}}
        \caption{Facing a plain wall with no usable visual features.}
        \label{fig:scenario:visual_degenerate}
    \end{subfigure}
    \hfill
    \begin{subfigure}[t]{0.19\textwidth}
        \centering
        \fbox{\includegraphics[width=\dimexpr\linewidth-2\fboxrule\relax]{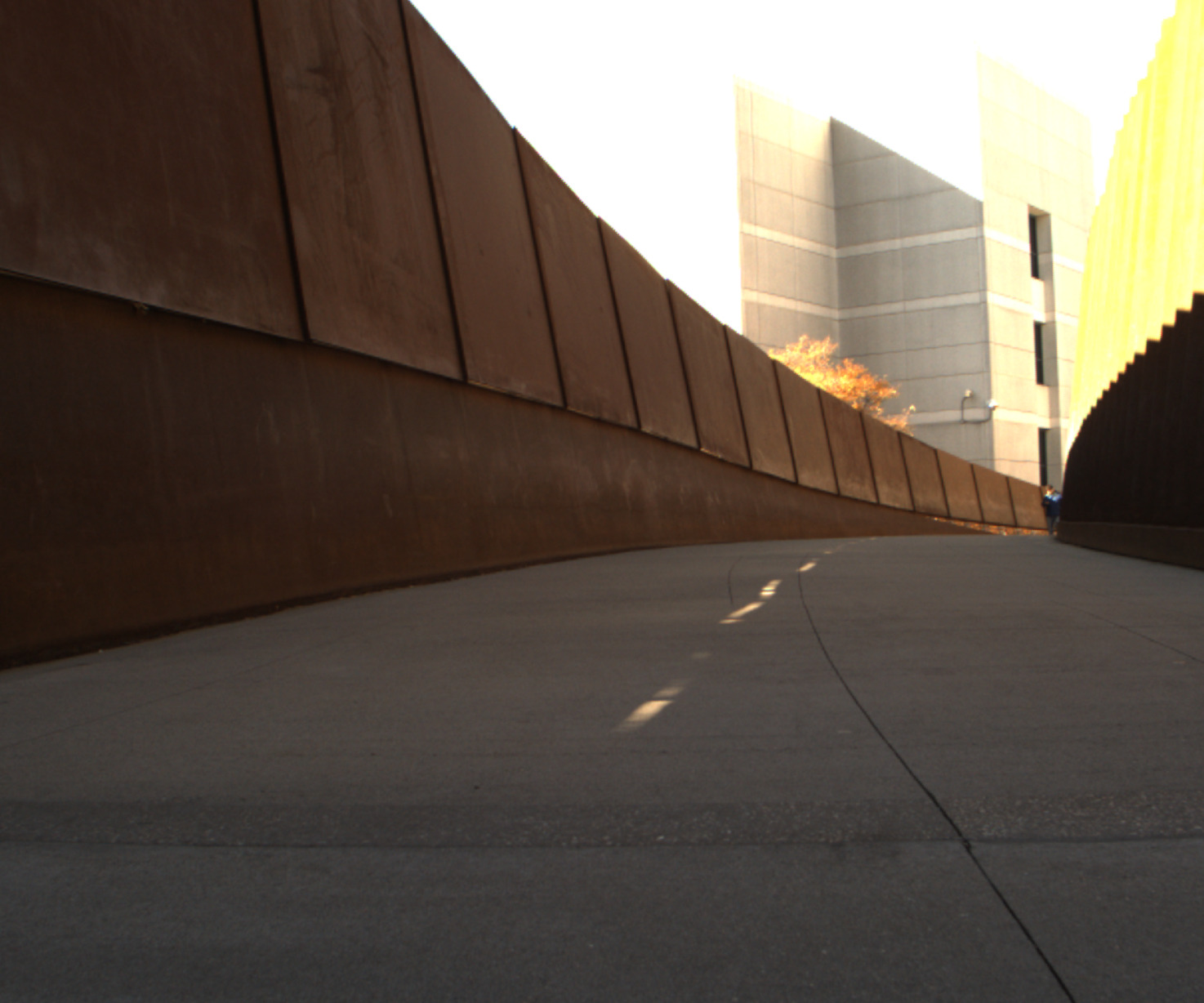}}
        \caption{Degenerate point clouds on the long bridge.}
        \label{fig:scenario:lidar_degenerate}
    \end{subfigure}
    \hfill
    \begin{subfigure}[t]{0.19\textwidth}
        \centering
        \fbox{\includegraphics[width=\dimexpr\linewidth-2\fboxrule\relax]{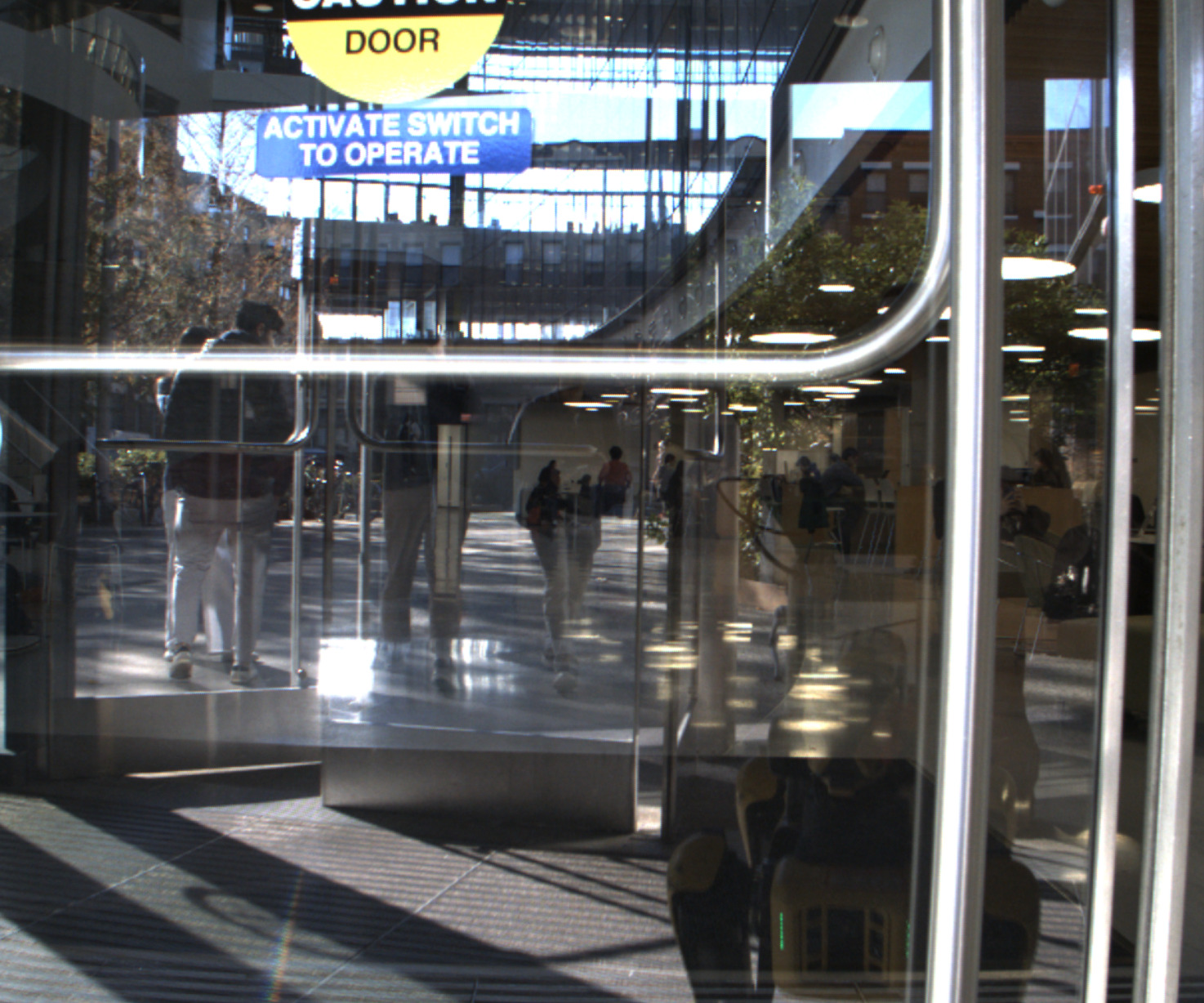}}
        \caption{Transitions through glass doors.}
        \label{fig:scenario:transition}
    \end{subfigure}
    \hfill
    \begin{subfigure}[t]{0.19\textwidth}
        \centering
        \fbox{\includegraphics[width=\dimexpr\linewidth-2\fboxrule\relax]{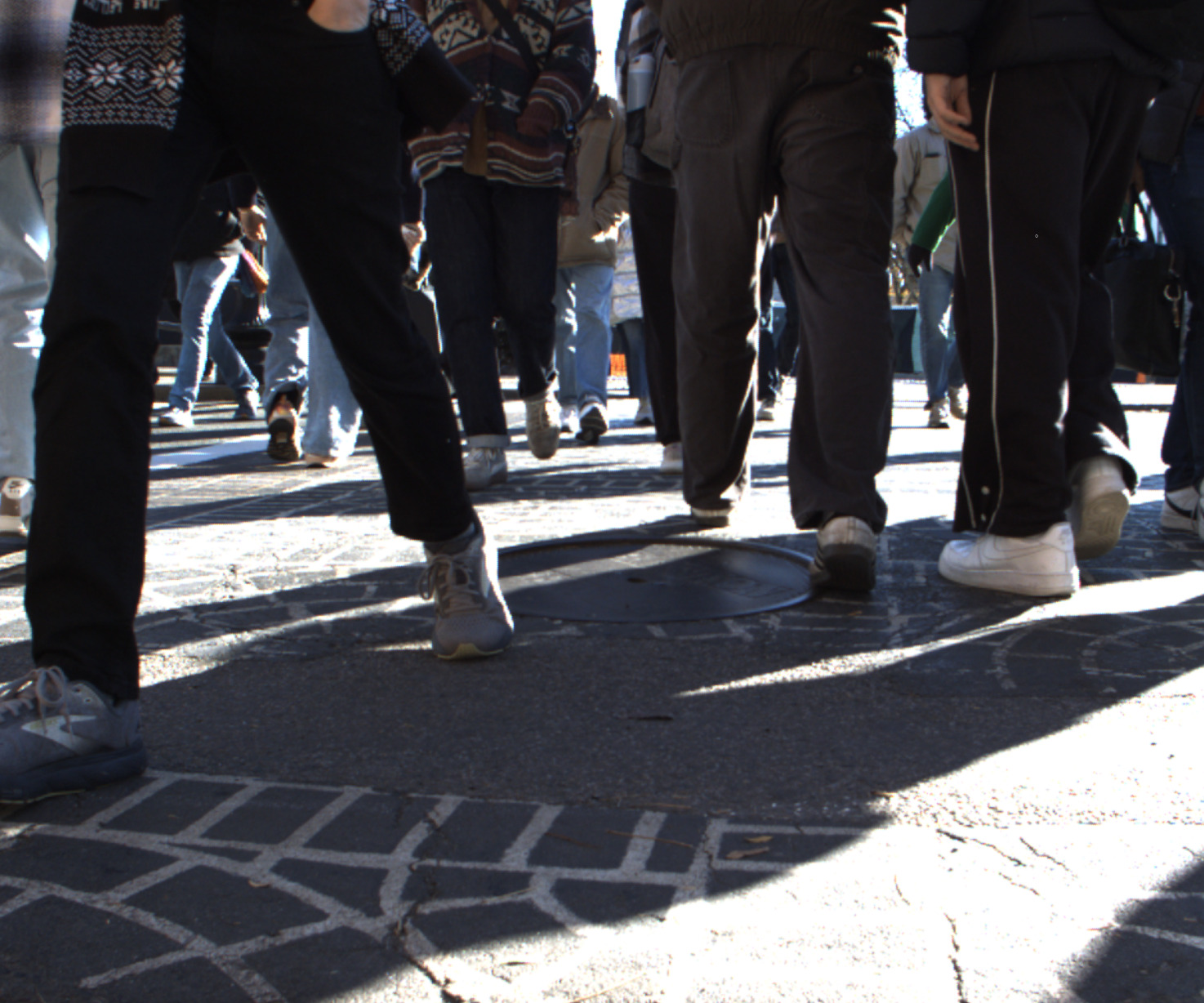}}
        \caption{Navigating through crowds during school hours.}
        \label{fig:scenario:dynamic}
    \end{subfigure}

    \vspace{0.5em}

    \begin{subfigure}[t]{0.19\textwidth}
        \centering
        \fbox{\includegraphics[width=\dimexpr\linewidth-2\fboxrule\relax]{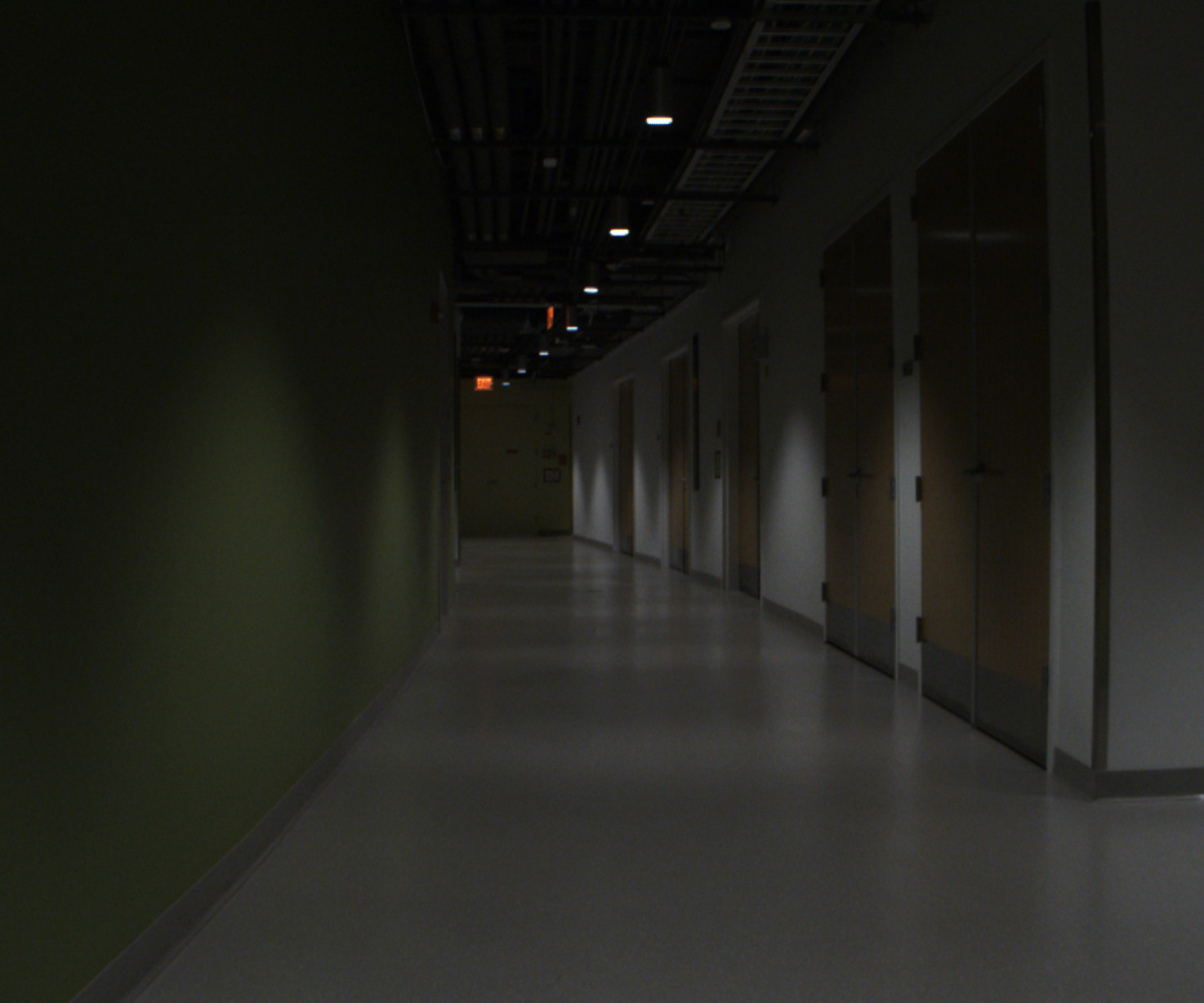}}
        \caption{Basement with limited communication signal.}
        \label{fig:scenario:basement}
    \end{subfigure}
    \hfill
    \begin{subfigure}[t]{0.19\textwidth}
        \centering
        \fbox{\includegraphics[width=\dimexpr\linewidth-2\fboxrule\relax]{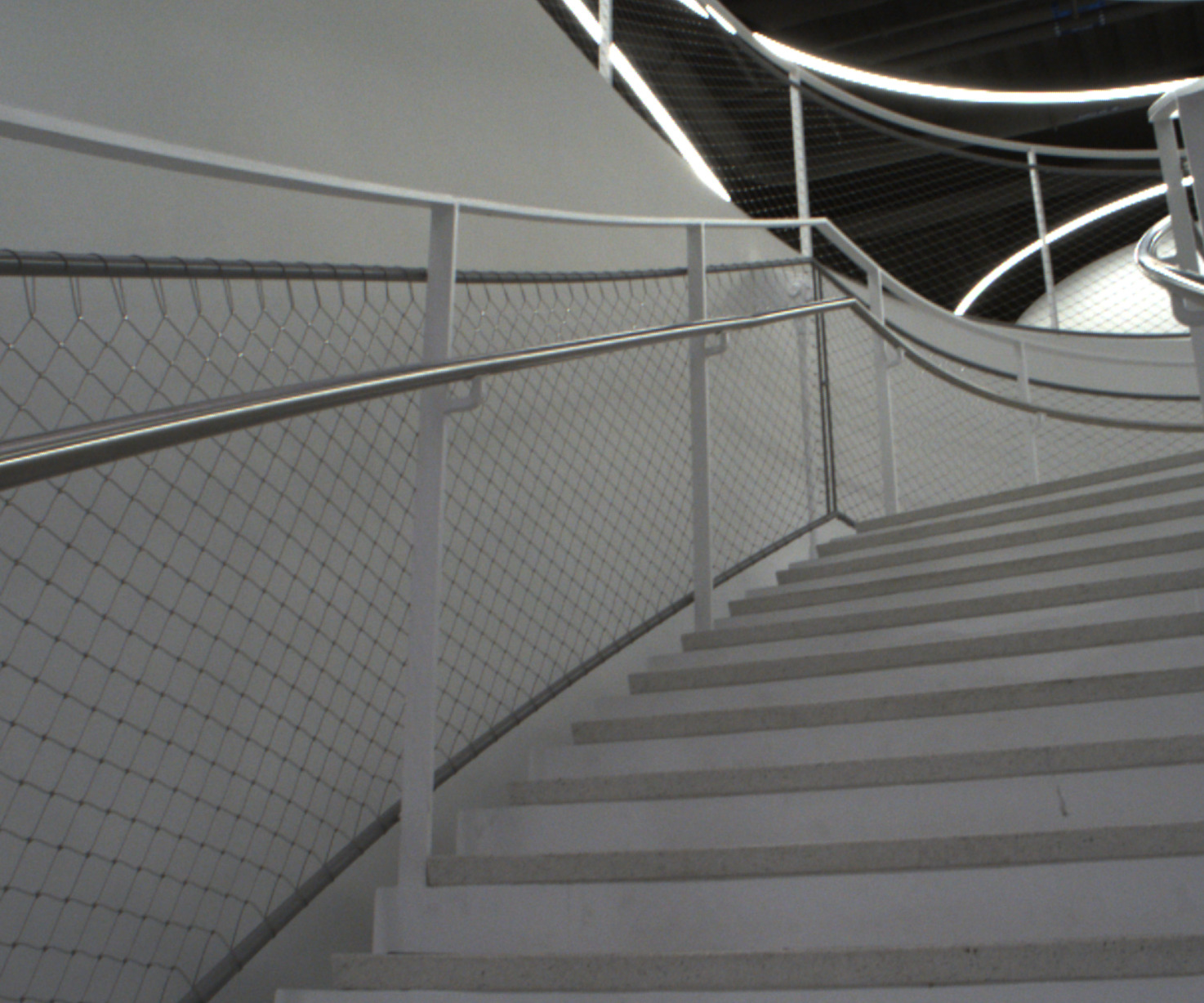}}
        \caption{Long, irregularly shaped staircases.}
        \label{fig:scenario:irreg_stair}
    \end{subfigure}
    \hfill
    \begin{subfigure}[t]{0.19\textwidth}
        \centering
        \fbox{\includegraphics[width=\dimexpr\linewidth-2\fboxrule\relax]{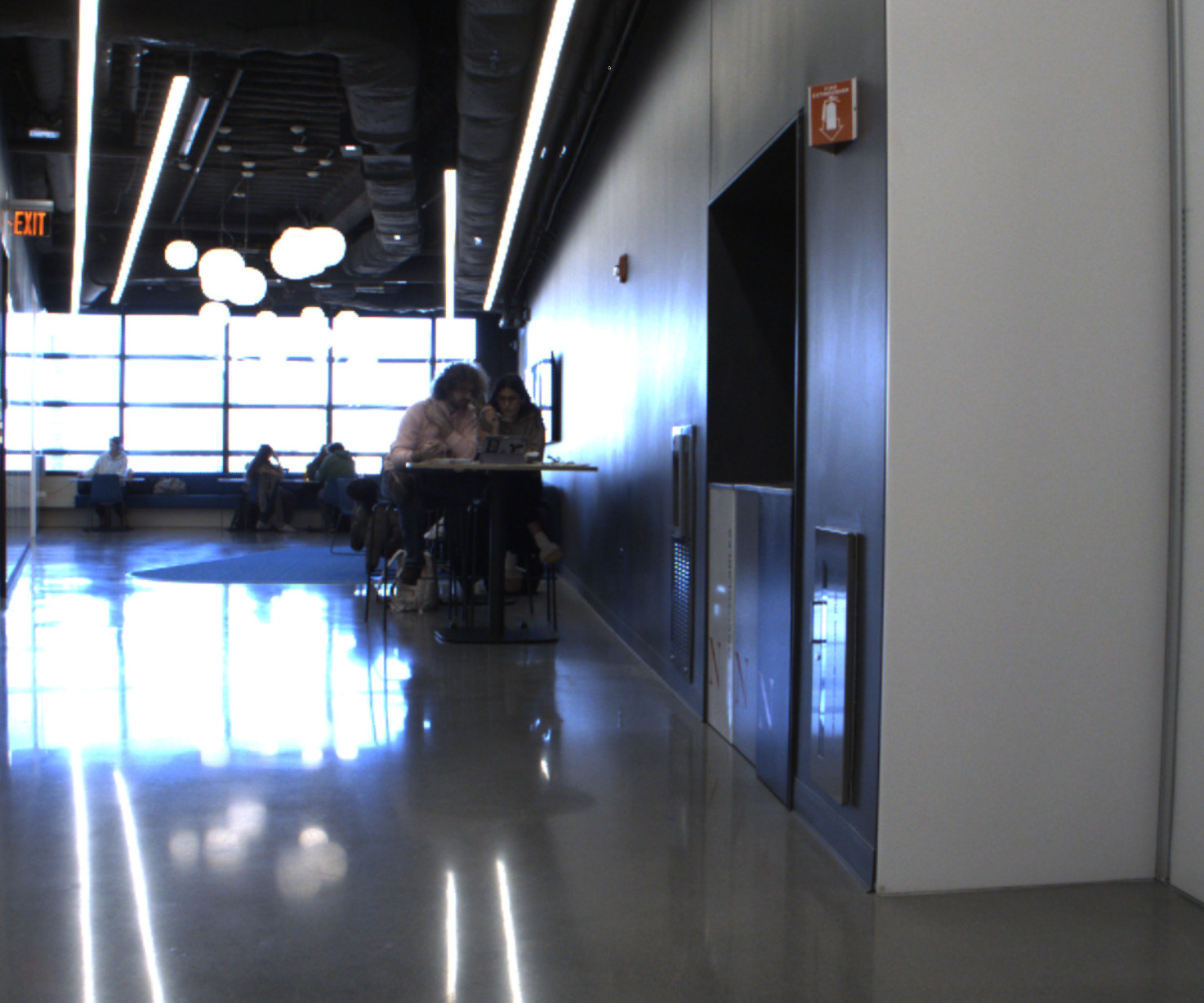}}
        \caption{Ghost points caused by reflective floor materials.}
        \label{fig:scenario:reflective_floor}
    \end{subfigure}
    \hfill
    \begin{subfigure}[t]{0.19\textwidth}
        \centering
        \fbox{\includegraphics[width=\dimexpr\linewidth-2\fboxrule\relax]{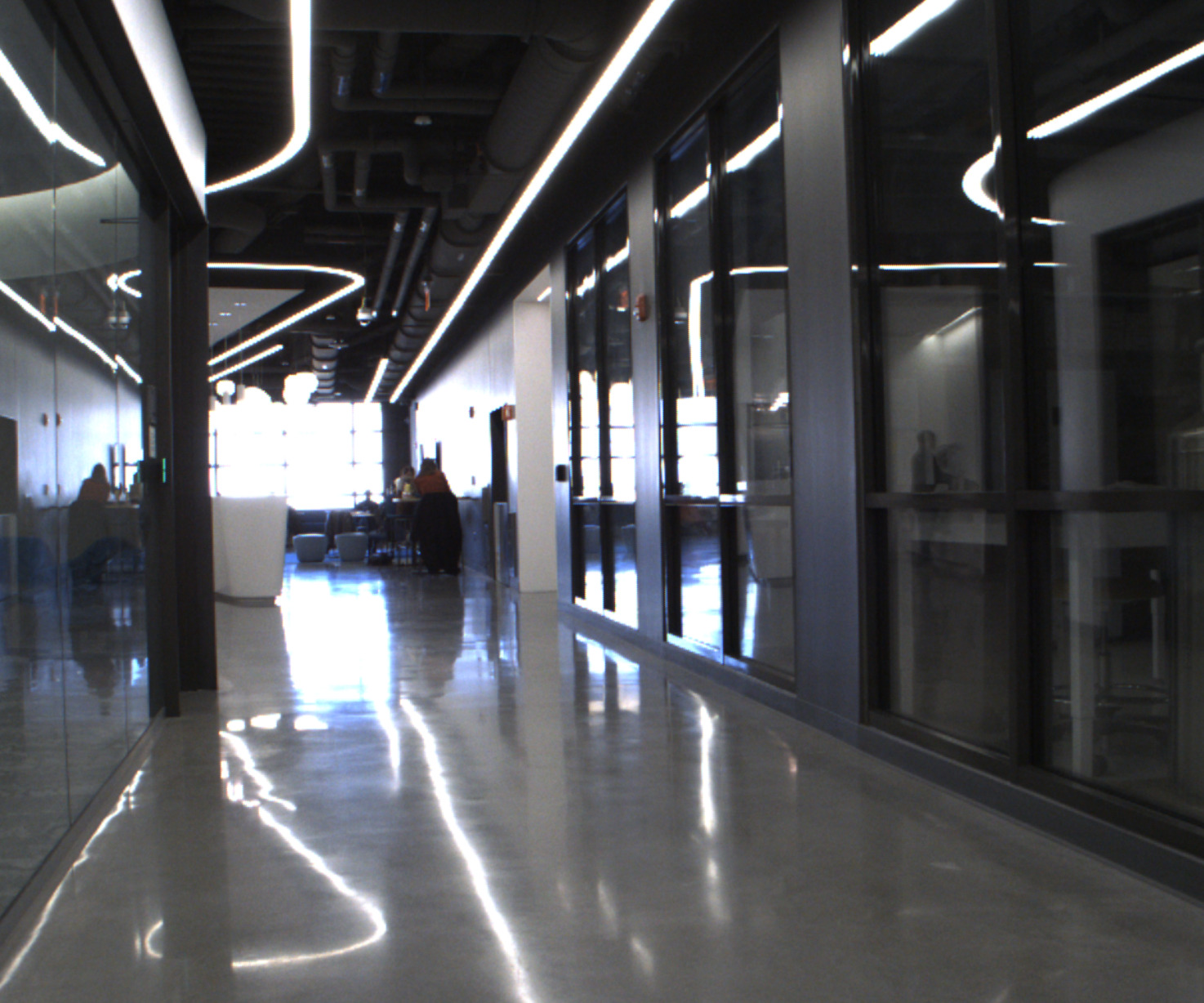}}
        \caption{Large and curved glass surfaces.}
        \label{fig:scenario:glass}
    \end{subfigure}
    \hfill
    \begin{subfigure}[t]{0.19\textwidth}
        \centering
        \fbox{\includegraphics[width=\dimexpr\linewidth-2\fboxrule\relax]{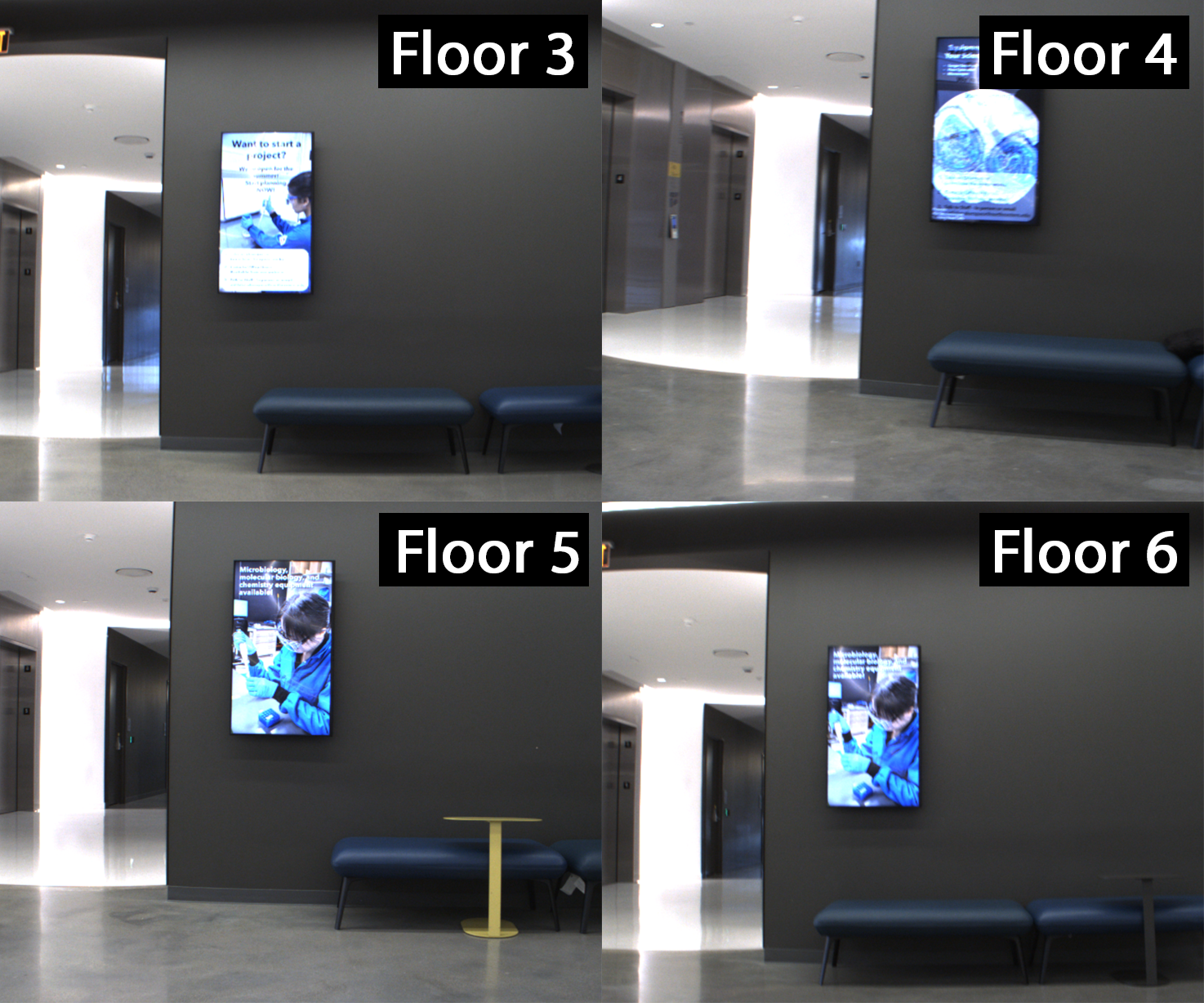}}
        \caption{Severe perceptual aliasing in the buildings.}
        \label{fig:scenario:aliasing}
    \end{subfigure}

    \caption{\textbf{Challenging conditions in NeuROAM.} Camera views of the conditions that stress
    localization, mapping and communication across the dataset: (a)--(j) as labeled.}
    \label{fig:scenario}
\end{figure*}

%% file: sections/6_experiments.tex
\section{Experiments}
\label{sec:experiments}

We evaluate how well current SLAM and C-SLAM systems handle the conditions in NeuROAM, including where they succeed as well as where they fail. Our evaluation follows the three requirements of a robot team set out in the introduction, to \emph{perceive}, \emph{associate}, and \emph{communicate}. For perception, we benchmark eight single-robot SLAM systems in ten configurations (visual, visual--inertial, and LiDAR--inertial). We examine how accurately each method tracks the sequences, and where and why it loses track. For association, we run two C-SLAM systems with ideal communication, in which every message between the robots is delivered. Each robot is given its ground-truth poses as odometry to isolate failures in place recognition (within and between robots). For communication, we repeat these runs over the measured communication links, which deliver messages only while a pair of robots is linked, and at the throughput measured for that pair.

\subsection{Benchmark Setup}
\label{sec:setup}

\vspace{2pt}\noindent\textbf{Sequences.}
We benchmark 22 sequences, three to five per robot, chosen to cover each environment, such as EXP, ISEC and the outdoor routes. To evaluate tracking over a long deployment, we also benchmark the full recordings of P0 (Spot), P1 (Scout), and P2 (Hunter), which span each robot's whole route and include 19 elevator rides between them. Inside a closed elevator car, the cameras and the LiDAR observe only the car, so a method without an IMU has no information about the vertical motion of the ride. We therefore do not benchmark elevator rides as separate sequences, and we evaluate the full recordings only with methods that use an IMU. The C-SLAM runs cover the whole collection with all five robots (\cref{sec:cslam_bench}).

\vspace{2pt}\noindent\textbf{Methods.}
We group single-robot SLAM methods by the sensors they use:
\begin{itemize}
    \item \emph{Monocular:}
    DROID-SLAM~\citep{teed2021droid}, MASt3R-SLAM~\citep{murai2025mast3r} and VGGT-SLAM~2.0~\citep{maggio2026vggt}.

    \item \emph{Stereo:}
    DROID-SLAM in stereo mode and ORB-SLAM3~\citep{campos2021orb}.

    \item \emph{Stereo--inertial:}
    Basalt VIO~\citep{usenko2020visual}, VINS-Fusion~\citep{qin2019general} and ORB-SLAM3 in stereo--inertial mode.

    \item \emph{LiDAR--inertial:}
    DLIOM~\citep{chen2023direct} and LIO-SAM~\citep{shan2020lio}.
\end{itemize}

For C-SLAM, we benchmark Swarm-SLAM~\citep{lajoie2023swarm} and DLIOM multi, an internal baseline that extends DLIOM with PinNet~\citep{pinnet} descriptors for place recognition and coarse initial alignment. 
Swarm-SLAM uses ScanContext~\citep{kim2018scan} descriptors of the LiDAR scans and CosPlace~\citep{berton2022rethinking} descriptors of the camera images for place recognition. 
Running Swarm-SLAM on NeuROAM exposed five implementation faults. We fixed them, and all reported Swarm-SLAM results use the corrected implementation. Supplementary \cref{sec:supp-config} describes the faults and their fixes, together with the preprocessing and configuration of every method. We will release the corrected Swarm-SLAM code and its configuration.

\vspace{2pt}\noindent\textbf{Metrics.}
To evaluate a trajectory, we first express every estimate in the ground-truth body frame, the Ouster's internal IMU frame (\texttt{os\_imu}), and move its timestamps onto the LiDAR clock. 
We report the following metrics:
\begin{itemize}
    \item \textbf{Absolute trajectory error (ATE)} is the position RMSE after SE(3) alignment, or Sim(3) alignment for the monocular methods~\citep{umeyama1991least,sturm2012benchmark}.

    \item \textbf{Relative pose errors} $\mathbf{RPE_t}$ and $\mathbf{RPE_r}$ measure the translation and rotation error over non-overlapping 1\,m intervals of the ground-truth path~\citep{zhang2018tutorial}.

    \item \textbf{Coverage} is the percentage of the ground-truth path length over which the method outputs pose estimates.
    A gap of more than 20\,s between consecutive poses counts as untracked, which allows for methods that export only keyframe poses and add none while the robot stands still or moves slowly.
    Coverage depends only on when poses are available, so a method can achieve 100\,\% coverage even if its trajectory drifts substantially.
    We compute ATE and RPE only over the covered portions.
\end{itemize}
A run is \emph{complete} if its coverage rounds to 100\,\%. A run \emph{loses tracking} where its exported poses stop, start late, or end early while the robot is moving. A run \emph{fails} (\ding{55}) if a crash or divergence leaves it without a usable trajectory.

For C-SLAM, we measure how many of the ground-truth revisits each run finds, how many of its loop closures are correct, and how accurate its team map is. A run finds a revisit if it establishes at least one true loop closure on it, and a loop closure is true if its two keyframes lie within 5\,m horizontally and 1.5\,m vertically in the ground truth, the thresholds of the revisits in \cref{sec:gt}. Each system runs once with all loop closures and once with loop closures between robots only. \cref{tab:cslam_loops} reports both runs, together with the number of robots merged into the team map and the team map's ATE. Robots that have not yet closed a loop with each other keep separate maps, so a run can end with several team maps, and we evaluate the one that contains the most robots.

\subsection{Single-Robot SLAM Results}
\label{sec:results}

\input{figures/imu_shocks}

Each robot in a team must first stay localized on its own, since the map it shares with the team is built on its own trajectory. We therefore begin by evaluating how well single-robot SLAM systems track the robots through the conditions in NeuROAM, such as low light, weak texture, glass, crowds, legged motion, and elevator rides. Two research questions (RQs) guide this evaluation.
\begin{itemize}
    \item \textbf{RQ1.} \textit{Accuracy and Completeness.}
    How accurate are the trajectories that single-robot SLAM systems produce under NeuROAM's challenging conditions, and how much of each route does the reported trajectory cover?

    \item \textbf{RQ2.} \textit{Single-Robot Failure Modes.}
    Under which scene and motion conditions do these systems drift or lose tracking, and how do the failure patterns vary across sensor configurations?
\end{itemize}

\Cref{tab:bench_all} reports trajectory error and coverage for each run.
We first examine how accurately each method estimates motion and how much of each route its trajectory covers.
We then use the synchronized camera, LiDAR, and IMU observations to examine where the methods fail and what these failures imply for reliable estimation.

\subsubsection{\textbf{RQ1.} Accuracy and Completeness}

\leavevmode\par

\vspace{2pt}\noindent\textbf{Monocular.}
DROID-SLAM achieves full coverage on all 22 sequences, while MASt3R-SLAM and VGGT-SLAM~2.0 produce partial trajectories on several routes (\cref{tab:bench_all}).
All three methods exhibit scale drift even after Sim(3) alignment.
Measured over 20\,m windows, the median ratio of local scale in the final third of a sequence to that in the first third is 0.56 for DROID-SLAM, 0.20 for MASt3R-SLAM, and 0.35 for VGGT-SLAM~2.0.

\vspace{2pt}\noindent\textbf{Stereo.}
Switching DROID-SLAM from monocular to stereo reduces its median RPE$_t$ from 0.81\,m to 0.20\,m, with full coverage in both configurations.
Stereo also removes its scale drift, with a median scale ratio of 1.00 against 0.56 in monocular mode.
Stereo ORB-SLAM3 achieves a comparable median RPE$_t$ of 0.21\,m on its five complete runs, but covers less than a quarter of each of the three ISEC basement sequences.

\vspace{2pt}\noindent\textbf{Stereo--Inertial.}
Adding the IMU raises ORB-SLAM3's coverage on 17 of the 22 sequences, from a median of 62 to 97\,\%, and on the three ISEC basement sequences from 17--23 to 71--96\,\%.
Among the stereo--inertial methods, ORB-SLAM3 is the most accurate, at a median RPE$_t$ of 0.05\,m, but completes only 7 of the 22 sequences.
VINS-Fusion completes 20 at 0.09\,m, and Basalt 19 at 0.24\,m.
The IMU also makes the full recordings of P0 (Spot), P1 (Scout), and P2 (Hunter) evaluable, but the elevator rides remain difficult. VINS-Fusion completes the recordings of P1 (Scout) and P2 (Hunter), which include 15 elevator rides, at ATEs of 5.39 and 34.10\,m, but diverges in three of the four rides of P0 (Spot). ORB-SLAM3 and Basalt complete none of the recordings and lose track both during the rides and between them.

\vspace{2pt}\noindent\textbf{LiDAR--Inertial.}
DLIOM achieves submeter ATE on 19 of the 22 sequences, including all three ISEC basement traversals, and LIO-SAM on 18, also including the basement traversals, at a median RPE$_t$ of 0.04\,m.
Both record their largest ATE on \texttt{04\_exp} of P3 (Go2-W), a route that includes the long bridge: 6.12\,m for DLIOM and 12.44\,m for LIO-SAM.
LIO-SAM's keyframe path covers 21 sequences (Supplementary \cref{sec:supp-config}) and 94\,\% of \texttt{00\_init} on P2 (Hunter), but on all three full recordings it loses track in the first elevator ride and then diverges. 
We exclude DLIOM from the full-recording benchmark because its loosely coupled implementation does not estimate elevator translation from inertial measurements.

\vspace{2pt}\noindent\textbf{Summary.}
The results follow the sensing modality. The LiDAR--inertial methods are accurate and cover nearly every sequence, whereas the camera-based methods trade accuracy against coverage. Stereo and stereo--inertial ORB-SLAM3 track accurately but leave substantial portions of several routes uncovered, while monocular DROID-SLAM covers every sequence but accumulates large scale errors. Neither low error nor full coverage alone establishes that a method is reliable. The full recordings expose a further limitation, as no method completes all three. Methods that perform well on individual sequences, including VINS-Fusion and LIO-SAM, lose tracking or diverge during elevator rides. Evaluating sustained single-robot SLAM therefore requires measuring both trajectory error and coverage over complete routes, including transitions such as elevator rides.

\input{tables/benchmarking_all}

\subsubsection{\textbf{RQ2.} Single-Robot Failure Modes}
\label{sec:res-where}

\leavevmode\par

We examine the camera images, LiDAR scans, and IMU measurements at locations where the benchmarked systems lose tracking or accumulate large errors.
The recurring failures reveal how scene structure and platform motion affect the evidence available to each estimator.

\vspace{2pt}\noindent\textbf{Visual Tracking in Degraded Scenes.}
Camera-based SLAM is most vulnerable when rapid motion coincides with a degraded view.
Fast motion, low light and weak texture (\cref{fig:failures}a--d) cause the most tracking failures, in both visual and visual--inertial methods.
In the three dark, low-texture basement sequences, MASt3R-SLAM and stereo ORB-SLAM3 lose tracking on every sequence. DROID-SLAM and VGGT-SLAM~2.0 continue to output poses, but with ATEs of 5 to 33\,m on routes of 87 to 228\,m.
Glass, reflections and glare (\cref{fig:failures}e--h) further undermine tracking by introducing misleading correspondences or obscuring the scene structure, and crowds (\cref{fig:failures}i, j) reduce the static visual evidence available for motion estimation.
Stereo--inertial methods achieve the lowest ATE among the complete camera-based runs on 20 of the 22 sequences. Adding the IMU to ORB-SLAM3 also recovers most of the basement sequences that its stereo configuration loses, which shows the value of inertial measurements when visual evidence degrades.
These results motivate methods that recognize when visual evidence is insufficient or misleading, adapt their reliance on other measurements, and recover tracking when informative observations return.

\input{figures/failures}

\vspace{2pt}\noindent\textbf{LiDAR Tracking on the Bridge.}
The long, parallel walls of the bridge (\cref{fig:scenario:lidar_degenerate}) constrain lateral motion but provide little information about displacement along the span.
DLIOM records its largest ATE (6.12\,m) on \texttt{04\_exp} of P3 (Go2-W), which spends 49\,\% of its path on the bridge.
LIO-SAM records its largest ATE (12.44\,m) on the same sequence, where its estimated path is 11\,\% shorter than the ground truth, consistent with displacement along the span being poorly constrained.
On P2 (Hunter), DLIOM achieves ATEs of 0.06 and 0.14\,m (LIO-SAM 0.07 and 0.12\,m) on two sequences that cross the same bridge.
The longer-range, 128-beam LiDAR of P2 (Hunter) can observe buildings at both ends of the bridge (\cref{fig:failures}k), providing additional constraints along the direction of travel.

\vspace{2pt}\noindent\textbf{IMU Initialization and Foot Strikes.}
Inertial measurements help sustain tracking through dark corridors (\cref{fig:failures}c), but visual--inertial methods are sensitive to how the robot moves during initialization and operation.
Fourteen sequences begin as a robot leaves an elevator.
VINS-Fusion diverges at initialization on three of these sequences, for which \cref{tab:bench_all} reports runs started 5\,s later.
On the legged platforms, foot strikes produce repeated acceleration peaks even during straight travel (\cref{fig:imu_shocks}). Basalt is particularly sensitive to these peaks. When its accelerometer noise is set to the value calibrated from a static recording, it fails on seven of the nine sequences of P0 (Spot) and P4 (Go2). With its default value, which is about five times larger, it fails on only one, and \cref{tab:bench_all} reports these runs.
These results show that noise parameters calibrated at rest may not adequately describe effective measurement uncertainty during legged locomotion. 
Zero-velocity updates can provide additional constraints during verified standstills, while exploiting stationary foot contacts during walking requires leg kinematics and contact information. 
Robust initialization during motion and inertial measurement models that account for locomotion remain important directions for estimation across heterogeneous platforms.

\input{tables/cslam_loops}

\subsection{C-SLAM Results}
\label{sec:cslam_bench}
In a C-SLAM system, each robot runs its own odometry and loop closures, and loop closures between robots merge the robots' maps into a team map. The single-robot results in \cref{sec:results} show substantial drift and tracking losses under NeuROAM's conditions. Running C-SLAM on these estimates would mix local estimation errors with failures in collaborative mapping, making their contributions difficult to separate. We therefore give every robot its ground-truth trajectory as odometry, expressed relative to its own starting pose, so that the robots must still find each other. With exact odometry, an ideal system would reproduce the ground truth, so the error of the team map measures what place recognition, loop closures within and between robots, map merging, and communication add. The evaluation thus tests whether the evaluated pipelines can build an accurate team map when the local trajectories are already exact, rather than their ability to correct odometric drift. Two research questions guide this evaluation:
\begin{itemize}
    \item \textbf{RQ3.} \textit{A Coherent Map under Ideal Communication.}
    Given exact odometry and a network that delivers every message, can a C-SLAM system merge the robots' maps into one coherent team map, or do missed and false loop closures distort it?

    \item \textbf{RQ4.} \textit{Measured Communication.}
    How do the measured links change which loop closures between robots are established, both true and false, and how does this affect the team map?
\end{itemize}

\input{figures/cslam_maps}
\input{figures/cslam_false_loops}

\subsubsection{\textbf{RQ3.} A Coherent Map under Ideal Communication}
\label{sec:cslam_aliasing}

\leavevmode\par

\vspace{2pt}\noindent\textbf{Map Consistency with Exact Odometry.}
With ideal communication, both systems merge all five robots, yet neither Swarm-SLAM nor DLIOM multi produces an accurate team map (\cref{tab:cslam_loops}).
Although every robot's odometry is exact, Swarm-SLAM's team-map ATE is 11.1\,m with LiDAR place recognition and 4.6\,m with visual place recognition, while DLIOM multi's is 6.9\,m.
These errors arise from loop closure and map merging rather than odometric drift, showing that merging all robots does not ensure a geometrically consistent team map.

\vspace{2pt}\noindent\textbf{Perceptual Aliasing across Floors.}
The two buildings captured in the dataset, EXP and ISEC, largely repeat their floor plans.
As a result, places on different floors can have nearly identical appearance and geometry.
The true revisits lie along each floor (\cref{fig:cslam_false_loops}a), but 932 of Swarm-SLAM's
1692 intra-robot LiDAR loop closures connect different floors (\cref{fig:cslam_false_loops}b). Swarm-SLAM's robust back end, graduated non-convexity (GNC)~\citep{yang2020graduated}, retains 914 of these false closures, folding the floors onto each other (\cref{fig:cslam_maps}).
Visual place recognition produces fewer cross-floor loop closures, with 430 of 3643 connecting different floors (\cref{fig:cslam_false_loops}c).
DLIOM multi accepts far fewer intra-robot loop closures, but 43 of its 143 still connect different floors
(\cref{fig:cslam_false_loops}d). In both evaluated systems, cross-floor matches thus survive geometric verification, and in Swarm-SLAM also robust estimation. This suggests that current loop-closure pipelines are not designed for the repeated structure of multi-floor buildings.

\vspace{2pt}\noindent\textbf{Loop Closures between Robots.}
Disabling intra-robot loop closures substantially reduces map distortion, lowering the ATE to 4.9\,m (LiDAR) and 3.0\,m (visual) for Swarm-SLAM and to 4.2\,m for DLIOM multi.
False matches remain among the inter-robot loop closures, accounting for about a fifth to a quarter of the LiDAR closures. All 103 of Swarm-SLAM's false matches among its 497 inter-robot loop closures connect different floors, as do 57 of the 111 false matches among DLIOM multi's 411.
Both systems also miss much of the overlap between robots. Of the 103 ground-truth revisits between robots, Swarm-SLAM detects a true loop closure in 30 and DLIOM multi in 58 with LiDAR place recognition.
The systems thus accept false inter-robot matches while missing many valid revisits. Reliable collaboration requires improving both the detection of shared places and the rejection of incorrect correspondences.

\subsubsection{\textbf{RQ4.} Measured Communication}
\label{sec:cslam_comm}

\leavevmode\par

Communication determines which loop closures between robots become available to the estimator. To examine how this affects the team map, we replay NeuROAM's measured links and compare the result with ideal communication.
Because the odometry is exact, loop closures between robots are needed only to merge the robots' maps. Beyond those, true closures leave the team map unchanged and false ones distort it. What matters is therefore not how many loop closures the measured links deliver, but \emph{which} ones.
Loop closures within a robot use only that robot's data and do not depend on communication. The measured links leave them nearly unchanged (\cref{tab:cslam_loops}), and their false closures keep the team map inaccurate under both conditions, with a higher error over the measured links. We therefore evaluate communication on the runs that use only loop closures between robots, where the network is the only difference.

\vspace{2pt}\noindent\textbf{Inter-Robot Communication.}
All inter-robot messages pass through a relay that replays the measured link states.
The relay transmits messages only while the pair's radios report a link, using the throughput measured for that pair, and clears the queue when the link goes down.
Across the 81\,min of the runs, robot pairs are connected for 14.2\,\% of the time on average.
The replay also exposed a fault in Swarm-SLAM that is negligible under ideal communication. After a teammate leaves communication range, robots repeatedly transmit previously sent place descriptors and flood the links with over a hundred times more descriptor data than after our fix (Supplementary \cref{tab:cslam_swarmpp}).
Without this fix, Swarm-SLAM detects true loop closures in only 7 of the 103 revisits between robots and merges only three of the five robots. The results in \cref{tab:cslam_loops} use the corrected implementation.

\vspace{2pt}\noindent\textbf{Shared Coverage over Measured Links.}
To measure how much of the overlap between robots remains usable over the measured links, we compare the revisits between robots that each system detects under both conditions.
With LiDAR place recognition, Swarm-SLAM detects 13 of the 103 revisits between robots over the measured links, against 30 under ideal communication, and DLIOM multi detects 20, against 58.
Both systems nevertheless merge all five robots (\cref{fig:cslam_maps}), since DLIOM multi keeps the maps it has received and Swarm-SLAM's robots keep the frame of the robot they last merged with.
The measured links thus limit how much of the robots' shared coverage C-SLAM can exploit, but they do not prevent the robots from merging their maps.

\vspace{2pt}\noindent\textbf{False Loop Closures over Measured Links.}
To determine which loop closures the measured links remove, we compare the true and false loop closures between robots under both conditions.
The measured links remove false loop closures more readily than true ones. Swarm-SLAM's LiDAR configuration establishes 193 true loop closures between robots instead of 394, but only one false closure instead of 103. DLIOM multi establishes 89 instead of 300 true closures and 17 instead of 111 false ones.
This selectivity follows from where radio links form. Robots are usually linked only when they are near each other, and rarely across floors. Over the measured links, a robot receives a teammate's place descriptor only if the two robots are linked when it is sent. The false closures match places on different floors, and the two robots were rarely linked when those places were recorded, so most of these descriptors never arrive.
With fewer false closures, the team-map ATE drops from 4.9 to 0.89\,m (LiDAR) and from 3.0 to 1.9\,m (visual) for Swarm-SLAM, and from 4.2 to 3.9\,m for DLIOM multi.
This protection comes from the limited radio range rather than from accurate loop-closure verification. With a longer radio range, these false loop closures would still be accepted, as they are under ideal communication. Rejecting them therefore remains a task for verification, which neither system performs reliably across floors.

\input{sections/6b_discussion}

%% file: figures/imu_shocks.tex
\begin{figure}[t]
  \centering
  \includegraphics[width=0.9\columnwidth]{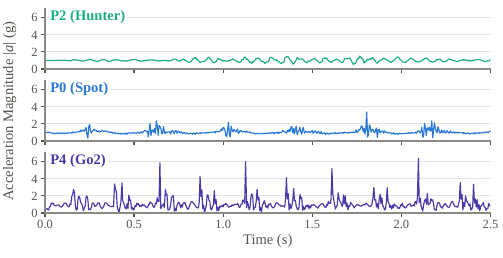}
    \caption{\textbf{Foot strikes in the IMU.} Accelerometer magnitude over 2.5\,s of straight travel is smooth for the wheeled P2 (Hunter) and shows repeated foot strikes for the legged P0 (Spot) and P4 (Go2).}
  \label{fig:imu_shocks}
\end{figure}

%% file: tables/benchmarking_all.tex
\definecolor{fullseqrow}{gray}{0.95}
\ifdefined\condicon\else\newlength{\condh}
\DeclareRobustCommand{\condicon}[1]{\settoheight{\condh}{\faSquare}\csname condicon-#1\endcsname}
\expandafter\def\csname condicon-dark\endcsname{\faMoon}
\expandafter\def\csname condicon-texture\endcsname{\faSquare[regular]}
\expandafter\def\csname condicon-glare\endcsname{\faSun}
\expandafter\def\csname condicon-crowd\endcsname{\faUsers}
\expandafter\def\csname condicon-stairs\endcsname{\tikz[baseline=0pt,x=\condh,y=\condh]\fill (0,0) -- (1,0) -- (1,1) -- (0.667,1) -- (0.667,0.667) -- (0.333,0.667) -- (0.333,0.333) -- (0,0.333) -- cycle;}
\expandafter\def\csname condicon-bridge\endcsname{\tikz[baseline=0pt,x=\condh,y=\condh]{\fill (-0.15,0.70) rectangle (1.15,0.86); \fill (-0.15,0.70) -- (-0.15,0) -- (0.05,0) arc[start angle=180, end angle=0, x radius=0.45, y radius=0.50] -- (1.15,0) -- (1.15,0.70) -- cycle;}}
\expandafter\def\csname condicon-outdoor\endcsname{\faTree}
\expandafter\def\csname condicon-elevator\endcsname{\tikz[baseline=0pt,x=\condh,y=\condh]{\fill[even odd rule] (0.06,0) [rounded corners=0.12\condh] rectangle (0.94,1) (0.18,0.12) rectangle (0.82,0.88); \fill (0.5,0.80) -- (0.72,0.55) -- (0.28,0.55) -- cycle; \fill (0.5,0.20) -- (0.72,0.45) -- (0.28,0.45) -- cycle;}}
\fi
\begin{table*}[p]
\centering
\footnotesize
\setlength{\tabcolsep}{4.5pt}
\ifdefined\benchcolw\else\newlength{\benchcolw}\fi\settowidth{\benchcolw}{\textbf{0.000}}
\begin{tabular}{@{}cll *{10}{w{c}{\benchcolw}}cc@{}}
\toprule
& & & \multicolumn{3}{c}{Monocular} & \multicolumn{2}{c}{Stereo} & \multicolumn{3}{c}{Stereo--Inertial} & \multicolumn{2}{c}{\makecell{LiDAR--\\Inertial}} & & \\
\cmidrule(lr){4-6} \cmidrule(lr){7-8} \cmidrule(lr){9-11} \cmidrule(lr){12-13}
\textbf{Payload} & \textbf{Sequence} & \textbf{Metric} & \rotatebox{90}{DROID-SLAM} & \rotatebox{90}{MASt3R-SLAM} & \rotatebox{90}{VGGT-SLAM 2.0} & \rotatebox{90}{DROID-SLAM} & \rotatebox{90}{ORB-SLAM3} & \rotatebox{90}{Basalt} & \rotatebox{90}{ORB-SLAM3} & \rotatebox{90}{VINS-Fusion} & \rotatebox{90}{LIO-SAM} & \rotatebox{90}{DLIOM} & \textbf{Conditions} & \makecell[bc]{\textbf{Length}\\\textbf{[m]}} \\
\midrule
\multirow{24}{*}{\rotatebox[origin=c]{90}{\textbf{P0} (Spot)}} & \multirow{4}{*}{00\_isec\_part1} & ATE\,[m] & 11.07 & \textcolor{gray}{7.377} & 9.846 & 17.09 & \textcolor{gray}{16.65} & \textbf{3.008} & \textcolor{gray}{2.153} & 3.870 & 0.308 & 0.133 & \multirow{4}{*}{\makecell{\condicon{glare} \\ \condicon{stairs}}} & \multirow{4}{*}{333} \\
&  & RPE$_t$\,[m] & 0.855 & \textcolor{gray}{0.900} & 1.103 & 0.272 & \textcolor{gray}{0.426} & 0.247 & \textcolor{gray}{0.241} & \textbf{0.169} & 0.058 & 0.036 &  &  \\
&  & RPE$_r$\,[$^\circ$] & 5.08 & \textcolor{gray}{2.02} & 16.78 & 4.47 & \textcolor{gray}{7.72} & \textbf{0.54} & \textcolor{gray}{0.61} & 0.80 & 1.20 & 0.29 &  &  \\
&  & Cov.\,[\%] & 100 & \textcolor{gray}{52} & 100 & 100 & \textcolor{gray}{53} & 100 & \textcolor{gray}{66} & 100 & 100 & 100 &  &  \\
\cmidrule{2-15}
& \multirow{4}{*}{02\_isec\_basement} & ATE\,[m] & 5.614 & \textcolor{gray}{7.134} & 6.182 & 5.412 & \textcolor{gray}{0.125} & 1.772 & \textcolor{gray}{0.602} & \textbf{0.514} & 0.079 & 0.109 & \multirow{4}{*}{\makecell{\condicon{dark} \\ \condicon{texture} \\ \condicon{elevator}}} & \multirow{4}{*}{87} \\
&  & RPE$_t$\,[m] & 0.406 & \textcolor{gray}{1.553} & 1.620 & 0.113 & \textcolor{gray}{0.055} & 1.022 & \textcolor{gray}{0.140} & \textbf{0.058} & 0.029 & 0.087 &  &  \\
&  & RPE$_r$\,[$^\circ$] & 4.62 & \textcolor{gray}{17.38} & 10.32 & 4.96 & \textcolor{gray}{0.46} & 1.70 & \textcolor{gray}{0.51} & \textbf{0.37} & 0.45 & 2.20 &  &  \\
&  & Cov.\,[\%] & 100 & \textcolor{gray}{35} & 100 & 100 & \textcolor{gray}{20} & 100 & \textcolor{gray}{91} & 100 & 100 & 100 &  &  \\
\cmidrule{2-15}
& \multirow{4}{*}{04\_exp\_part1} & ATE\,[m] & 10.92 & \textcolor{gray}{0.043} & 12.89 & 3.897 & \textcolor{gray}{18.20} & \textbf{2.895} & 11.79 & 4.986 & 4.439 & 1.158 & \multirow{4}{*}{\makecell{\condicon{stairs} \\ \condicon{elevator}}} & \multirow{4}{*}{522} \\
&  & RPE$_t$\,[m] & 0.786 & \textcolor{gray}{0.052} & 0.844 & \textbf{0.064} & \textcolor{gray}{1.069} & 0.235 & 1.812 & 0.171 & 0.051 & 0.114 &  &  \\
&  & RPE$_r$\,[$^\circ$] & 2.90 & \textcolor{gray}{0.29} & 11.66 & 0.75 & \textcolor{gray}{9.27} & 0.79 & 1.72 & \textbf{0.44} & 0.51 & 1.88 &  &  \\
&  & Cov.\,[\%] & 100 & \textcolor{gray}{3} & 100 & 100 & \textcolor{gray}{78} & 100 & 100 & 100 & 100 & 100 &  &  \\
\cmidrule{2-15}
& \multirow{4}{*}{06\_exp\_part2} & ATE\,[m] & 21.62 & \multirow{3}{*}{\ding{55}} & 14.65 & 6.436 & \textcolor{gray}{0.563} & \textbf{2.164} & \textcolor{gray}{1.343} & \textcolor{gray}{0.850} & 7.248 & 2.194 & \multirow{4}{*}{\makecell{\condicon{texture} \\ \condicon{stairs} \\ \condicon{elevator}}} & \multirow{4}{*}{274} \\
&  & RPE$_t$\,[m] & 1.045 &  & 1.075 & \textbf{0.154} & \textcolor{gray}{0.179} & 0.490 & \textcolor{gray}{0.634} & \textcolor{gray}{0.082} & 0.228 & 0.163 &  &  \\
&  & RPE$_r$\,[$^\circ$] & 5.05 &  & 12.09 & 4.85 & \textcolor{gray}{3.52} & \textbf{1.18} & \textcolor{gray}{0.64} & \textcolor{gray}{0.50} & 2.44 & 2.04 &  &  \\
&  & Cov.\,[\%] & 100 & 0 & 100 & 100 & \textcolor{gray}{35} & 100 & \textcolor{gray}{48} & \textcolor{gray}{98} & 100 & 100 &  &  \\
\cmidrule{2-15}
& \multirow{4}{*}{08\_exp\_part\_3} & ATE\,[m] & 9.473 & \textcolor{gray}{1.116} & 18.23 & 8.217 & 6.329 & \multirow{3}{*}{\ding{55}} & 6.649 & \textbf{3.223} & 0.172 & 0.158 & \multirow{4}{*}{\makecell{\condicon{elevator}}} & \multirow{4}{*}{295} \\
&  & RPE$_t$\,[m] & 0.360 & \textcolor{gray}{0.240} & 1.388 & 0.144 & \textbf{0.117} &  & 0.306 & 0.263 & 0.049 & 0.027 &  &  \\
&  & RPE$_r$\,[$^\circ$] & 0.77 & \textcolor{gray}{0.50} & 2.75 & 1.56 & 1.24 &  & \textbf{0.58} & 0.72 & 0.81 & 0.45 &  &  \\
&  & Cov.\,[\%] & 100 & \textcolor{gray}{21} & 100 & 100 & 100 & 0 & 100 & 100 & 100 & 100 &  &  \\
\cmidrule{2-15}
& \cellcolor{fullseqrow} & \cellcolor{fullseqrow}ATE\,[m] & \cellcolor{fullseqrow}-- & \cellcolor{fullseqrow}-- & \cellcolor{fullseqrow}-- & \cellcolor{fullseqrow}-- & \cellcolor{fullseqrow}-- & \cellcolor{fullseqrow}\textcolor{gray}{28.69} & \cellcolor{fullseqrow}\textcolor{gray}{68.41} & \cellcolor{fullseqrow} & \cellcolor{fullseqrow} & \cellcolor{fullseqrow}-- & \cellcolor{fullseqrow} & \cellcolor{fullseqrow} \\
& \cellcolor{fullseqrow} & \cellcolor{fullseqrow}RPE$_t$\,[m] & \cellcolor{fullseqrow}-- & \cellcolor{fullseqrow}-- & \cellcolor{fullseqrow}-- & \cellcolor{fullseqrow}-- & \cellcolor{fullseqrow}-- & \cellcolor{fullseqrow}\textcolor{gray}{1.108} & \cellcolor{fullseqrow}\textcolor{gray}{24.59} & \cellcolor{fullseqrow} & \cellcolor{fullseqrow} & \cellcolor{fullseqrow}-- & \cellcolor{fullseqrow} & \cellcolor{fullseqrow} \\
& \cellcolor{fullseqrow} & \cellcolor{fullseqrow}RPE$_r$\,[$^\circ$] & \cellcolor{fullseqrow}-- & \cellcolor{fullseqrow}-- & \cellcolor{fullseqrow}-- & \cellcolor{fullseqrow}-- & \cellcolor{fullseqrow}-- & \cellcolor{fullseqrow}\textcolor{gray}{1.08} & \cellcolor{fullseqrow}\textcolor{gray}{0.75} & \cellcolor{fullseqrow}\multirow{-3}{*}{\ding{55}} & \cellcolor{fullseqrow}\multirow{-3}{*}{\ding{55}} & \cellcolor{fullseqrow}-- & \cellcolor{fullseqrow} & \cellcolor{fullseqrow} \\
& \cellcolor{fullseqrow}\multirow{-4}{*}{Full sequence} & \cellcolor{fullseqrow}Cov.\,[\%] & \cellcolor{fullseqrow}-- & \cellcolor{fullseqrow}-- & \cellcolor{fullseqrow}-- & \cellcolor{fullseqrow}-- & \cellcolor{fullseqrow}-- & \cellcolor{fullseqrow}\textcolor{gray}{33} & \cellcolor{fullseqrow}\textcolor{gray}{67} & \cellcolor{fullseqrow}0 & \cellcolor{fullseqrow}0 & \cellcolor{fullseqrow}-- & \cellcolor{fullseqrow}\multirow{-4}{*}{} & \cellcolor{fullseqrow}\multirow{-4}{*}{1670} \\
\midrule
\multirow{24}{*}{\rotatebox[origin=c]{90}{\textbf{P1} (Scout)}} & \multirow{4}{*}{01\_exp\_floor\_2} & ATE\,[m] & 10.98 & 21.51 & 15.79 & 2.439 & 2.235 & 1.527 & 0.438 & \textbf{0.246} & 0.170 & 0.102 & \multirow{4}{*}{\makecell{\condicon{crowd}}} & \multirow{4}{*}{247} \\
&  & RPE$_t$\,[m] & 0.439 & 1.665 & 1.109 & 0.237 & 0.984 & 0.250 & \textbf{0.039} & 0.066 & 0.033 & 0.033 &  &  \\
&  & RPE$_r$\,[$^\circ$] & 4.72 & 0.43 & 3.67 & 3.99 & 11.96 & 0.40 & \textbf{0.26} & 0.68 & 0.31 & 0.80 &  &  \\
&  & Cov.\,[\%] & 100 & 100 & 100 & 100 & 100 & 100 & 100 & 100 & 100 & 100 &  &  \\
\cmidrule{2-15}
& \multirow{4}{*}{11\_exp\_floor\_7} & ATE\,[m] & 4.813 & 10.41 & 14.64 & 0.886 & \textcolor{gray}{9.323} & 0.808 & \textcolor{gray}{0.317} & \textbf{0.187} & 0.145 & 0.191 & \multirow{4}{*}{\makecell{\condicon{elevator}}} & \multirow{4}{*}{180} \\
&  & RPE$_t$\,[m] & 0.847 & 0.863 & 1.029 & 0.043 & \textcolor{gray}{0.828} & 0.096 & \textcolor{gray}{0.023} & \textbf{0.037} & 0.068 & 0.054 &  &  \\
&  & RPE$_r$\,[$^\circ$] & 1.90 & 0.54 & 7.18 & 1.82 & \textcolor{gray}{5.48} & 0.39 & \textcolor{gray}{0.24} & \textbf{0.22} & 0.39 & 0.86 &  &  \\
&  & Cov.\,[\%] & 100 & 100 & 100 & 100 & \textcolor{gray}{90} & 100 & \textcolor{gray}{93} & 100 & 100 & 100 &  &  \\
\cmidrule{2-15}
& \multirow{4}{*}{13\_exp\_to\_isec} & ATE\,[m] & 6.425 & \textcolor{gray}{6.670} & 16.63 & 8.666 & \textcolor{gray}{0.626} & 1.223 & \textcolor{gray}{0.585} & \textbf{0.258} & 0.147 & 0.109 & \multirow{4}{*}{\makecell{\condicon{elevator}}} & \multirow{4}{*}{241} \\
&  & RPE$_t$\,[m] & 0.319 & \textcolor{gray}{1.849} & 1.372 & 0.360 & \textcolor{gray}{0.074} & 0.165 & \textcolor{gray}{0.020} & \textbf{0.039} & 0.037 & 0.038 &  &  \\
&  & RPE$_r$\,[$^\circ$] & 7.30 & \textcolor{gray}{1.54} & 15.06 & 6.95 & \textcolor{gray}{0.58} & 0.97 & \textcolor{gray}{0.24} & \textbf{0.19} & 0.37 & 1.03 &  &  \\
&  & Cov.\,[\%] & 100 & \textcolor{gray}{65} & 100 & 100 & \textcolor{gray}{91} & 100 & \textcolor{gray}{92} & 100 & 100 & 100 &  &  \\
\cmidrule{2-15}
& \multirow{4}{*}{\makecell[l]{15\_isec\_floor\_\\0\_basement}} & ATE\,[m] & 10.69 & \textcolor{gray}{6.524} & 13.23 & 7.815 & \textcolor{gray}{0.064} & \textbf{2.731} & \textcolor{gray}{0.101} & \textcolor{gray}{0.280} & 0.117 & 0.090 & \multirow{4}{*}{\makecell{\condicon{dark} \\ \condicon{texture} \\ \condicon{elevator}}} & \multirow{4}{*}{130} \\
&  & RPE$_t$\,[m] & 0.920 & \textcolor{gray}{2.082} & 1.263 & \textbf{0.178} & \textcolor{gray}{0.046} & 0.861 & \textcolor{gray}{0.032} & \textcolor{gray}{0.044} & 0.049 & 0.051 &  &  \\
&  & RPE$_r$\,[$^\circ$] & 8.22 & \textcolor{gray}{23.77} & 23.34 & 5.85 & \textcolor{gray}{0.74} & \textbf{1.01} & \textcolor{gray}{0.44} & \textcolor{gray}{0.48} & 0.47 & 0.90 &  &  \\
&  & Cov.\,[\%] & 100 & \textcolor{gray}{68} & 100 & 100 & \textcolor{gray}{23} & 100 & \textcolor{gray}{71} & \textcolor{gray}{94} & 100 & 100 &  &  \\
\cmidrule{2-15}
& \multirow{4}{*}{21\_isec\_floor\_3} & ATE\,[m] & 4.734 & 11.36 & 6.154 & 0.351 & \textcolor{gray}{0.219} & 0.368 & 0.190 & \textbf{0.173} & 0.286 & 0.107 & \multirow{4}{*}{\makecell{\condicon{dark} \\ \condicon{elevator}}} & \multirow{4}{*}{149} \\
&  & RPE$_t$\,[m] & 3.327 & 1.116 & 0.621 & 0.119 & \textcolor{gray}{0.046} & 0.084 & \textbf{0.048} & 0.065 & 0.057 & 0.051 &  &  \\
&  & RPE$_r$\,[$^\circ$] & 1.86 & 0.71 & 4.91 & 5.70 & \textcolor{gray}{0.44} & 0.55 & \textbf{0.32} & 0.39 & 0.48 & 0.87 &  &  \\
&  & Cov.\,[\%] & 100 & 100 & 100 & 100 & \textcolor{gray}{60} & 100 & 100 & 100 & 100 & 100 &  &  \\
\cmidrule{2-15}
& \cellcolor{fullseqrow} & \cellcolor{fullseqrow}ATE\,[m] & \cellcolor{fullseqrow}-- & \cellcolor{fullseqrow}-- & \cellcolor{fullseqrow}-- & \cellcolor{fullseqrow}-- & \cellcolor{fullseqrow}-- & \cellcolor{fullseqrow}\textcolor{gray}{3.540} & \cellcolor{fullseqrow}\textcolor{gray}{7.623} & \cellcolor{fullseqrow}5.389 & \cellcolor{fullseqrow} & \cellcolor{fullseqrow}-- & \cellcolor{fullseqrow} & \cellcolor{fullseqrow} \\
& \cellcolor{fullseqrow} & \cellcolor{fullseqrow}RPE$_t$\,[m] & \cellcolor{fullseqrow}-- & \cellcolor{fullseqrow}-- & \cellcolor{fullseqrow}-- & \cellcolor{fullseqrow}-- & \cellcolor{fullseqrow}-- & \cellcolor{fullseqrow}\textcolor{gray}{0.171} & \cellcolor{fullseqrow}\textcolor{gray}{0.129} & \cellcolor{fullseqrow}0.117 & \cellcolor{fullseqrow} & \cellcolor{fullseqrow}-- & \cellcolor{fullseqrow} & \cellcolor{fullseqrow} \\
& \cellcolor{fullseqrow} & \cellcolor{fullseqrow}RPE$_r$\,[$^\circ$] & \cellcolor{fullseqrow}-- & \cellcolor{fullseqrow}-- & \cellcolor{fullseqrow}-- & \cellcolor{fullseqrow}-- & \cellcolor{fullseqrow}-- & \cellcolor{fullseqrow}\textcolor{gray}{0.42} & \cellcolor{fullseqrow}\textcolor{gray}{0.62} & \cellcolor{fullseqrow}0.60 & \cellcolor{fullseqrow}\multirow{-3}{*}{\ding{55}} & \cellcolor{fullseqrow}-- & \cellcolor{fullseqrow} & \cellcolor{fullseqrow} \\
& \cellcolor{fullseqrow}\multirow{-4}{*}{Full sequence} & \cellcolor{fullseqrow}Cov.\,[\%] & \cellcolor{fullseqrow}-- & \cellcolor{fullseqrow}-- & \cellcolor{fullseqrow}-- & \cellcolor{fullseqrow}-- & \cellcolor{fullseqrow}-- & \cellcolor{fullseqrow}\textcolor{gray}{39} & \cellcolor{fullseqrow}\textcolor{gray}{72} & \cellcolor{fullseqrow}100 & \cellcolor{fullseqrow}0 & \cellcolor{fullseqrow}-- & \cellcolor{fullseqrow}\multirow{-4}{*}{} & \cellcolor{fullseqrow}\multirow{-4}{*}{3027} \\
\bottomrule
\end{tabular}
\caption{SLAM benchmark on all five payloads, with Payloads~0 and~1 on this page and Payloads~2--4 on the next.
RMSE ATE is computed after SE(3) alignment, except for the three monocular methods, which use Sim(3) alignment.
RPE$_t$ and RPE$_r$ are computed over 1\,m of path without alignment.
Cov.\ is the share of the ground-truth path that the trajectory covers, and errors are computed over the covered part only, with gray values marking runs that did not cover the whole sequence.
Bold marks the lowest error among camera-based runs that cover the whole sequence.
\ding{55} marks a run with no usable trajectory due to a crash or numerical divergence, and ``--'' marks a run that was not evaluated.
OOM marks a run that ran out of GPU memory.
Length is the ground-truth path length. \condicon{dark}~low light, \condicon{texture}~little texture, \condicon{glare}~glass and glare, \condicon{crowd}~crowds, \condicon{stairs}~stairs, \condicon{bridge}~bridge, \condicon{outdoor}~long outdoor route, and \condicon{elevator}~starts as the robot leaves an elevator.}
\label{tab:bench_all}
\end{table*}

\begin{table*}[p]
\centering
\footnotesize
\setlength{\tabcolsep}{4.5pt}
\ifdefined\benchcolw\else\newlength{\benchcolw}\fi\settowidth{\benchcolw}{\textbf{0.000}}
\begin{tabular}{@{}cll *{10}{w{c}{\benchcolw}}cc@{}}
\toprule
& & & \multicolumn{3}{c}{Monocular} & \multicolumn{2}{c}{Stereo} & \multicolumn{3}{c}{Stereo--Inertial} & \multicolumn{2}{c}{\makecell{LiDAR--\\Inertial}} & & \\
\cmidrule(lr){4-6} \cmidrule(lr){7-8} \cmidrule(lr){9-11} \cmidrule(lr){12-13}
\textbf{Payload} & \textbf{Sequence} & \textbf{Metric} & \rotatebox{90}{DROID-SLAM} & \rotatebox{90}{MASt3R-SLAM} & \rotatebox{90}{VGGT-SLAM 2.0} & \rotatebox{90}{DROID-SLAM} & \rotatebox{90}{ORB-SLAM3} & \rotatebox{90}{Basalt} & \rotatebox{90}{ORB-SLAM3} & \rotatebox{90}{VINS-Fusion} & \rotatebox{90}{LIO-SAM} & \rotatebox{90}{DLIOM} & \textbf{Conditions} & \makecell[bc]{\textbf{Length}\\\textbf{[m]}} \\
\midrule
\multirow{16}{*}{\rotatebox[origin=c]{90}{\textbf{P2} (Hunter)}} & \multirow{4}{*}{00\_init} & ATE\,[m] & 9.796 & \textcolor{gray}{23.15} & \textcolor{gray}{17.38} & \textbf{0.666} & 2.131 & \textcolor{gray}{0.261} & \textcolor{gray}{0.456} & 2.687 & \textcolor{gray}{0.070} & 0.056 & \multirow{4}{*}{\makecell{\condicon{bridge}}} & \multirow{4}{*}{204} \\
&  & RPE$_t$\,[m] & 0.834 & \textcolor{gray}{1.220} & \textcolor{gray}{1.474} & \textbf{0.033} & 0.214 & \textcolor{gray}{0.189} & \textcolor{gray}{0.031} & 0.124 & \textcolor{gray}{0.021} & 0.095 &  &  \\
&  & RPE$_r$\,[$^\circ$] & 0.29 & \textcolor{gray}{0.39} & \textcolor{gray}{2.20} & \textbf{0.28} & 0.41 & \textcolor{gray}{0.39} & \textcolor{gray}{0.27} & 0.38 & \textcolor{gray}{0.25} & 1.04 &  &  \\
&  & Cov.\,[\%] & 100 & \textcolor{gray}{94} & \textcolor{gray}{96} & 100 & 100 & \textcolor{gray}{5} & \textcolor{gray}{91} & 100 & \textcolor{gray}{94} & 100 &  &  \\
\cmidrule{2-15}
& \multirow{4}{*}{02\_neu\_campus} & ATE\,[m] & 71.94 & \textcolor{gray}{48.03} & 75.98 & 37.72 & \textcolor{gray}{5.318} & \textcolor{gray}{2.507} & \textcolor{gray}{9.075} & \textbf{21.86} & 0.250 & 0.366 & \multirow{4}{*}{\makecell{\condicon{crowd} \\ \condicon{outdoor} \\ \condicon{elevator}}} & \multirow{4}{*}{3024} \\
&  & RPE$_t$\,[m] & 3.223 & \textcolor{gray}{1.269} & 4.959 & 3.337 & \textcolor{gray}{1.243} & \textcolor{gray}{0.141} & \textcolor{gray}{0.063} & \textbf{0.167} & 0.029 & 0.071 &  &  \\
&  & RPE$_r$\,[$^\circ$] & 5.04 & \textcolor{gray}{0.48} & 5.68 & 3.86 & \textcolor{gray}{0.98} & \textcolor{gray}{0.48} & \textcolor{gray}{0.33} & \textbf{0.37} & 0.31 & 1.37 &  &  \\
&  & Cov.\,[\%] & 100 & \textcolor{gray}{30} & 100 & 100 & \textcolor{gray}{49} & \textcolor{gray}{25} & \textcolor{gray}{99} & 100 & 100 & 100 &  &  \\
\cmidrule{2-15}
& \multirow{4}{*}{04\_exp} & ATE\,[m] & 8.618 & 19.85 & 19.63 & 2.720 & 3.581 & 2.386 & \textbf{2.275} & 3.539 & 0.116 & 0.141 & \multirow{4}{*}{\makecell{\condicon{bridge} \\ \condicon{elevator}}} & \multirow{4}{*}{301} \\
&  & RPE$_t$\,[m] & 0.238 & 1.349 & 1.318 & \textbf{0.028} & 0.157 & 0.279 & 0.034 & 0.179 & 0.031 & 0.074 &  &  \\
&  & RPE$_r$\,[$^\circ$] & 0.32 & 0.44 & 2.82 & 0.31 & 0.83 & 0.71 & \textbf{0.29} & 0.38 & 0.31 & 1.52 &  &  \\
&  & Cov.\,[\%] & 100 & 100 & 100 & 100 & 100 & 100 & 100 & 100 & 100 & 100 &  &  \\
\cmidrule{2-15}
& \cellcolor{fullseqrow} & \cellcolor{fullseqrow}ATE\,[m] & \cellcolor{fullseqrow}-- & \cellcolor{fullseqrow}-- & \cellcolor{fullseqrow}-- & \cellcolor{fullseqrow}-- & \cellcolor{fullseqrow}-- & \cellcolor{fullseqrow} & \cellcolor{fullseqrow}\textcolor{gray}{10.28} & \cellcolor{fullseqrow}34.10 & \cellcolor{fullseqrow} & \cellcolor{fullseqrow}-- & \cellcolor{fullseqrow} & \cellcolor{fullseqrow} \\
& \cellcolor{fullseqrow} & \cellcolor{fullseqrow}RPE$_t$\,[m] & \cellcolor{fullseqrow}-- & \cellcolor{fullseqrow}-- & \cellcolor{fullseqrow}-- & \cellcolor{fullseqrow}-- & \cellcolor{fullseqrow}-- & \cellcolor{fullseqrow} & \cellcolor{fullseqrow}\textcolor{gray}{0.069} & \cellcolor{fullseqrow}1.414 & \cellcolor{fullseqrow} & \cellcolor{fullseqrow}-- & \cellcolor{fullseqrow} & \cellcolor{fullseqrow} \\
& \cellcolor{fullseqrow} & \cellcolor{fullseqrow}RPE$_r$\,[$^\circ$] & \cellcolor{fullseqrow}-- & \cellcolor{fullseqrow}-- & \cellcolor{fullseqrow}-- & \cellcolor{fullseqrow}-- & \cellcolor{fullseqrow}-- & \cellcolor{fullseqrow}\multirow{-3}{*}{\ding{55}} & \cellcolor{fullseqrow}\textcolor{gray}{0.33} & \cellcolor{fullseqrow}0.59 & \cellcolor{fullseqrow}\multirow{-3}{*}{\ding{55}} & \cellcolor{fullseqrow}-- & \cellcolor{fullseqrow} & \cellcolor{fullseqrow} \\
& \cellcolor{fullseqrow}\multirow{-4}{*}{Full sequence} & \cellcolor{fullseqrow}Cov.\,[\%] & \cellcolor{fullseqrow}-- & \cellcolor{fullseqrow}-- & \cellcolor{fullseqrow}-- & \cellcolor{fullseqrow}-- & \cellcolor{fullseqrow}-- & \cellcolor{fullseqrow}0 & \cellcolor{fullseqrow}\textcolor{gray}{93} & \cellcolor{fullseqrow}100 & \cellcolor{fullseqrow}0 & \cellcolor{fullseqrow}-- & \cellcolor{fullseqrow}\multirow{-4}{*}{} & \cellcolor{fullseqrow}\multirow{-4}{*}{3564} \\
\midrule
\multirow{20}{*}{\rotatebox[origin=c]{90}{\textbf{P3} (Go2-W)}} & \multirow{4}{*}{\makecell[l]{00\_neu\_\\campus\_part1}} & ATE\,[m] & 10.40 & \multirow{3}{*}{OOM} & \textcolor{gray}{68.69} & 23.63 & \textcolor{gray}{2.356} & \textbf{2.088} & \textcolor{gray}{346.9} & 3.684 & 1.436 & 0.468 & \multirow{4}{*}{\makecell{\condicon{outdoor}}} & \multirow{4}{*}{802} \\
&  & RPE$_t$\,[m] & 0.159 &  & \textcolor{gray}{3.016} & 0.113 & \textcolor{gray}{0.557} & 0.176 & \textcolor{gray}{26.69} & \textbf{0.106} & 0.039 & 0.044 &  &  \\
&  & RPE$_r$\,[$^\circ$] & \textbf{0.40} &  & \textcolor{gray}{3.96} & 1.49 & \textcolor{gray}{1.91} & 0.48 & \textcolor{gray}{1.07} & 0.47 & 0.49 & 0.60 &  &  \\
&  & Cov.\,[\%] & 100 & -- & \textcolor{gray}{94} & 100 & \textcolor{gray}{44} & 100 & \textcolor{gray}{61} & 100 & 100 & 100 &  &  \\
\cmidrule{2-15}
& \multirow{4}{*}{\makecell[l]{01\_neu\_\\campus\_part2}} & ATE\,[m] & 22.20 & \textcolor{gray}{18.82} & \textcolor{gray}{43.46} & \textbf{2.030} & \textcolor{gray}{4.960} & 2.248 & \textcolor{gray}{206.0} & 2.835 & 0.777 & 0.376 & \multirow{4}{*}{\makecell{\condicon{outdoor}}} & \multirow{4}{*}{800} \\
&  & RPE$_t$\,[m] & 0.418 & \textcolor{gray}{1.249} & \textcolor{gray}{3.624} & \textbf{0.045} & \textcolor{gray}{0.315} & 0.062 & \textcolor{gray}{2.613} & 0.076 & 0.034 & 0.035 &  &  \\
&  & RPE$_r$\,[$^\circ$] & 0.47 & \textcolor{gray}{1.02} & \textcolor{gray}{4.52} & \textbf{0.45} & \textcolor{gray}{1.40} & 0.50 & \textcolor{gray}{0.60} & 0.60 & 0.46 & 0.76 &  &  \\
&  & Cov.\,[\%] & 100 & \textcolor{gray}{24} & \textcolor{gray}{54} & 100 & \textcolor{gray}{64} & 100 & \textcolor{gray}{99} & 100 & 100 & 100 &  &  \\
\cmidrule{2-15}
& \multirow{4}{*}{\makecell[l]{02\_neu\_\\campus\_part3}} & ATE\,[m] & 21.69 & 42.46 & \textcolor{gray}{31.51} & 5.793 & \textcolor{gray}{2.075} & 1.624 & \textbf{0.784} & 1.042 & 0.379 & 0.196 & \multirow{4}{*}{\makecell{\condicon{crowd} \\ \condicon{bridge} \\ \condicon{outdoor}}} & \multirow{4}{*}{428} \\
&  & RPE$_t$\,[m] & 0.673 & 1.554 & \textcolor{gray}{1.974} & 0.254 & \textcolor{gray}{0.155} & 0.072 & \textbf{0.031} & 0.126 & 0.034 & 0.045 &  &  \\
&  & RPE$_r$\,[$^\circ$] & 5.02 & 0.66 & \textcolor{gray}{5.55} & 3.21 & \textcolor{gray}{2.24} & 0.81 & \textbf{0.43} & 1.06 & 0.48 & 0.80 &  &  \\
&  & Cov.\,[\%] & 100 & 100 & \textcolor{gray}{99} & 100 & \textcolor{gray}{26} & 100 & 100 & 100 & 100 & 100 &  &  \\
\cmidrule{2-15}
& \multirow{4}{*}{04\_exp} & ATE\,[m] & 13.16 & \textcolor{gray}{20.97} & 31.76 & 12.58 & \textcolor{gray}{1.231} & 0.928 & \textcolor{gray}{0.483} & \textbf{0.894} & 12.44 & 6.117 & \multirow{4}{*}{\makecell{\condicon{crowd} \\ \condicon{bridge} \\ \condicon{elevator}}} & \multirow{4}{*}{359} \\
&  & RPE$_t$\,[m] & 0.416 & \textcolor{gray}{1.084} & 1.541 & 0.249 & \textcolor{gray}{0.321} & \textbf{0.119} & \textcolor{gray}{0.090} & 0.120 & 1.392 & 0.610 &  &  \\
&  & RPE$_r$\,[$^\circ$] & 4.04 & \textcolor{gray}{0.80} & 4.63 & 2.83 & \textcolor{gray}{0.90} & 0.61 & \textcolor{gray}{0.51} & \textbf{0.57} & 1.12 & 1.02 &  &  \\
&  & Cov.\,[\%] & 100 & \textcolor{gray}{90} & 100 & 100 & \textcolor{gray}{36} & 100 & \textcolor{gray}{99} & 100 & 100 & 100 &  &  \\
\cmidrule{2-15}
& \multirow{4}{*}{06\_end} & ATE\,[m] & 13.55 & \textcolor{gray}{0.739} & 5.867 & 8.001 & \textcolor{gray}{0.750} & 0.249 & \textcolor{gray}{0.106} & \textbf{0.159} & 0.085 & 0.532 & \multirow{4}{*}{\makecell{\condicon{glare} \\ \condicon{elevator}}} & \multirow{4}{*}{104} \\
&  & RPE$_t$\,[m] & 1.032 & \textcolor{gray}{0.208} & 0.794 & 0.589 & \textcolor{gray}{0.115} & 0.084 & \textcolor{gray}{0.027} & \textbf{0.047} & 0.036 & 0.070 &  &  \\
&  & RPE$_r$\,[$^\circ$] & 16.85 & \textcolor{gray}{0.62} & 6.35 & 11.98 & \textcolor{gray}{2.19} & 1.53 & \textcolor{gray}{0.44} & \textbf{0.51} & 0.63 & 1.31 &  &  \\
&  & Cov.\,[\%] & 100 & \textcolor{gray}{46} & 100 & 100 & \textcolor{gray}{66} & 100 & \textcolor{gray}{85} & 100 & 100 & 100 &  &  \\
\midrule
\multirow{16}{*}{\rotatebox[origin=c]{90}{\textbf{P4} (Go2)}} & \multirow{4}{*}{01\_isec\_1} & ATE\,[m] & 3.004 & 5.246 & 2.770 & 2.376 & 2.968 & \textbf{1.418} & \textcolor{gray}{0.736} & 1.858 & 0.083 & 0.057 & \multirow{4}{*}{\makecell{\condicon{glare} \\ \condicon{crowd}}} & \multirow{4}{*}{161} \\
&  & RPE$_t$\,[m] & 0.369 & 0.867 & 0.527 & 0.302 & 0.393 & \textbf{0.143} & \textcolor{gray}{0.067} & 0.185 & 0.029 & 0.058 &  &  \\
&  & RPE$_r$\,[$^\circ$] & 9.31 & \textbf{0.75} & 5.06 & 9.74 & 2.75 & 0.97 & \textcolor{gray}{0.64} & 0.80 & 0.63 & 1.23 &  &  \\
&  & Cov.\,[\%] & 100 & 100 & 100 & 100 & 100 & 100 & \textcolor{gray}{99} & 100 & 100 & 100 &  &  \\
\cmidrule{2-15}
& \multirow{4}{*}{\makecell[l]{04\_isec\_\\basement\_part2}} & ATE\,[m] & 13.35 & \textcolor{gray}{4.406} & 14.50 & 33.21 & \textcolor{gray}{0.348} & 2.921 & \textcolor{gray}{1.127} & \textbf{0.883} & 0.144 & 0.113 & \multirow{4}{*}{\makecell{\condicon{dark} \\ \condicon{texture}}} & \multirow{4}{*}{228} \\
&  & RPE$_t$\,[m] & 0.873 & \textcolor{gray}{0.352} & 1.241 & 0.273 & \textcolor{gray}{0.199} & 0.399 & \textcolor{gray}{0.188} & \textbf{0.061} & 0.036 & 0.055 &  &  \\
&  & RPE$_r$\,[$^\circ$] & 16.97 & \textcolor{gray}{1.16} & 19.97 & 11.31 & \textcolor{gray}{1.13} & 2.14 & \textcolor{gray}{0.88} & \textbf{0.47} & 0.67 & 1.30 &  &  \\
&  & Cov.\,[\%] & 100 & \textcolor{gray}{12} & 100 & 100 & \textcolor{gray}{17} & 100 & \textcolor{gray}{96} & 100 & 100 & 100 &  &  \\
\cmidrule{2-15}
& \multirow{4}{*}{08\_isec\_floor\_3} & ATE\,[m] & 12.48 & \textcolor{gray}{0.938} & \textcolor{gray}{2.527} & 22.30 & \textcolor{gray}{0.824} & 1.834 & \textbf{0.381} & 0.558 & 0.066 & 0.142 & \multirow{4}{*}{\makecell{\condicon{dark} \\ \condicon{elevator}}} & \multirow{4}{*}{134} \\
&  & RPE$_t$\,[m] & 0.866 & \textcolor{gray}{0.343} & \textcolor{gray}{0.828} & 0.222 & \textcolor{gray}{0.462} & 0.317 & \textbf{0.058} & 0.074 & 0.051 & 0.077 &  &  \\
&  & RPE$_r$\,[$^\circ$] & 18.44 & \textcolor{gray}{0.56} & \textcolor{gray}{11.01} & 18.29 & \textcolor{gray}{4.81} & 1.15 & \textbf{0.67} & 0.82 & 0.90 & 1.69 &  &  \\
&  & Cov.\,[\%] & 100 & \textcolor{gray}{27} & \textcolor{gray}{55} & 100 & \textcolor{gray}{32} & 100 & 100 & 100 & 100 & 100 &  &  \\
\cmidrule{2-15}
& \multirow{4}{*}{15\_exp\_floor\_7} & ATE\,[m] & 12.00 & \multirow{3}{*}{\ding{55}} & 12.60 & 19.63 & \textcolor{gray}{1.406} & 2.301 & \textcolor{gray}{0.180} & \textbf{0.175} & 0.080 & 0.085 & \multirow{4}{*}{\makecell{\condicon{elevator}}} & \multirow{4}{*}{259} \\
&  & RPE$_t$\,[m] & 0.860 &  & 0.710 & 0.454 & \textcolor{gray}{0.364} & 0.417 & \textcolor{gray}{0.037} & \textbf{0.049} & 0.031 & 0.054 &  &  \\
&  & RPE$_r$\,[$^\circ$] & 9.80 &  & 8.63 & 8.96 & \textcolor{gray}{4.35} & 1.05 & \textcolor{gray}{0.62} & \textbf{0.53} & 0.65 & 1.47 &  &  \\
&  & Cov.\,[\%] & 100 & 0 & 100 & 100 & \textcolor{gray}{64} & 100 & \textcolor{gray}{93} & 100 & 100 & 100 &  &  \\
\bottomrule
\end{tabular}
\addtocounter{table}{-1}
\caption{SLAM benchmark on all five payloads (continued from the previous page): Payloads~2--4. }
\end{table*}

%% file: figures/failures.tex
\begin{figure*}[p]
  \centering
  \includegraphics[width=\textwidth]{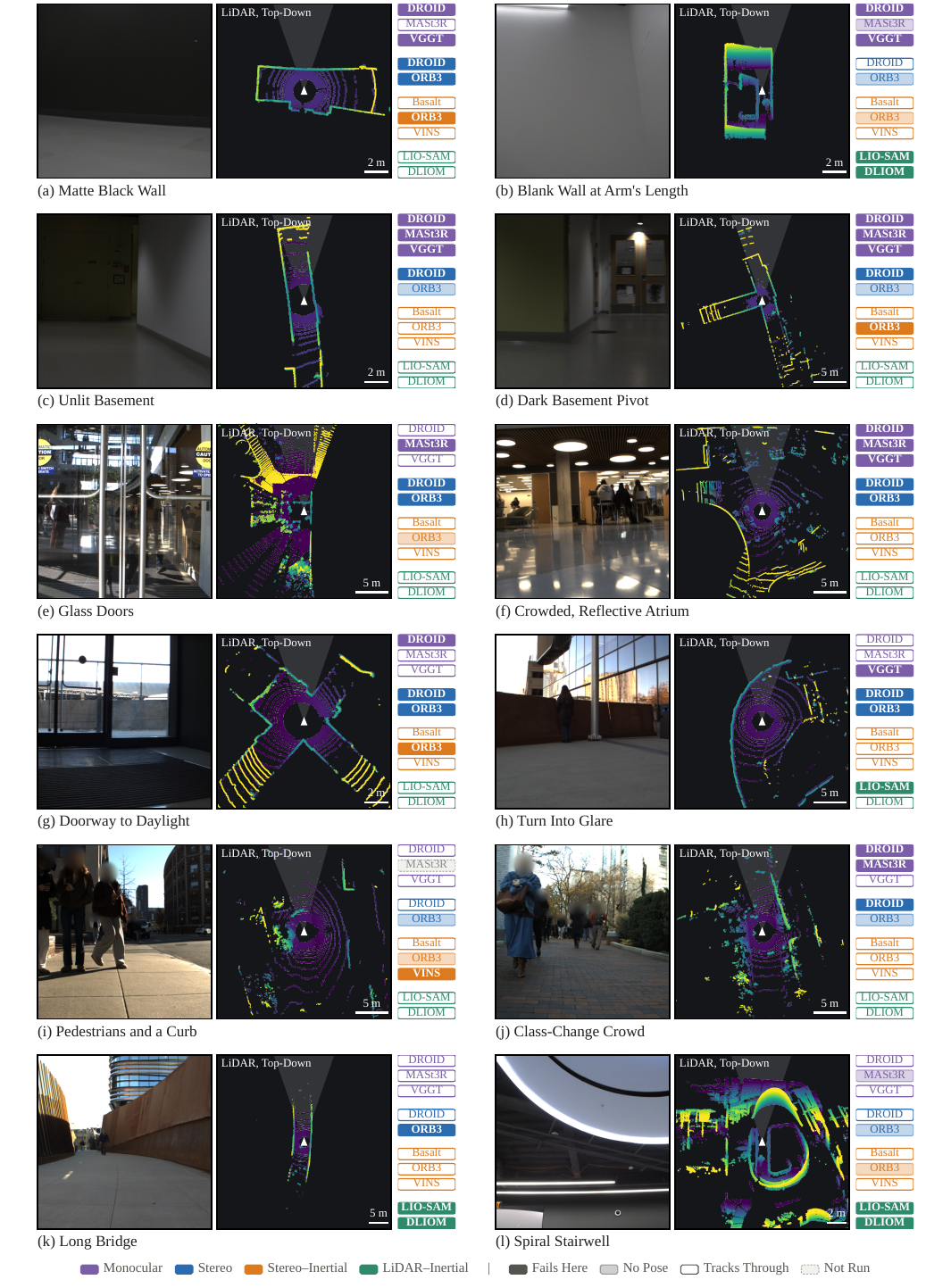}
\caption{\textbf{Benchmark Failures.} Twelve moments at which several
  methods fail within seconds of each other: (a)--(d) fast motion, low light and weak texture, (e)--(h) glass,
  reflections and glare, (i), (j) crowds, and (k), (l) where LiDAR tracking fails (\cref{sec:res-where}). Each card shows the camera image, the LiDAR sweep from above and each SLAM method's state. 
  }
  \label{fig:failures}
\end{figure*}

%% file: tables/cslam_loops.tex
\begin{table*}[t]
\centering
\footnotesize
\setlength{\tabcolsep}{2pt}
\begin{tabular*}{\textwidth}{@{}l@{\extracolsep{\fill}}rrrrrrrrrrrrrr@{}}
\toprule
 & \multicolumn{2}{c}{\textbf{Ground truth}} & \multicolumn{8}{c}{\textbf{Swarm-SLAM}} & \multicolumn{4}{c}{\textbf{DLIOM multi}} \\
\cmidrule(lr){2-3} \cmidrule(lr){4-11} \cmidrule(l){12-15}
 & & & \multicolumn{4}{c}{ideal communication} & \multicolumn{4}{c}{measured links} & \multicolumn{2}{c}{ideal} & \multicolumn{2}{c}{measured} \\
\cmidrule(lr){4-7} \cmidrule(lr){8-11} \cmidrule(lr){12-13} \cmidrule(l){14-15}
 & & & \multicolumn{2}{c}{LiDAR} & \multicolumn{2}{c}{visual} & \multicolumn{2}{c}{LiDAR} & \multicolumn{2}{c}{visual} & \multicolumn{2}{c}{LiDAR} & \multicolumn{2}{c}{LiDAR} \\
\cmidrule(lr){4-5} \cmidrule(lr){6-7} \cmidrule(lr){8-9} \cmidrule(lr){10-11} \cmidrule(lr){12-13} \cmidrule(l){14-15}
 & LiDAR & visual & all & between & all & between & all & between & all & between & all & between & all & between \\
\midrule
Revisits found within a robot & 143 & 59 & 55 & 0 & 26 & 0 & 57 & 0 & 26 & 0 & 15 & 0 & 15 & 0 \\
Revisits found between robots & 103 & 80 & 31 & 30 & 56 & 57 & 14 & 13 & 40 & 38 & 52 & 58 & 23 & 20 \\
\midrule
Loop closures within a robot &  &  & 1692 & 0 & 3643 & 0 & 1692 & 0 & 3660 & 0 & 143 & 0 & 150 & 0 \\
\quad true &  &  & 740 & 0 & 3206 & 0 & 732 & 0 & 3209 & 0 & 26 & 0 & 15 & 0 \\
\quad false, another floor &  &  & 932 & 0 & 430 & 0 & 940 & 0 & 444 & 0 & 43 & 0 & 53 & 0 \\
Loop closures between robots &  &  & 502 & 497 & 1219 & 1197 & 206 & 194 & 898 & 888 & 334 & 411 & 104 & 106 \\
\quad true &  &  & 396 & 394 & 1191 & 1168 & 204 & 193 & 892 & 881 & 253 & 300 & 92 & 89 \\
\midrule
Robots merged (of 5) &  &  & 5 & 5 & 5 & 5 & 5 & 5 & 5 & 5 & 5 & 5 & 5 & 5 \\
Team map ATE (m) &  &  & 11.1 & 4.9 & 4.6 & 3.0 & 13.8 & 0.89 & 10.3 & 1.9 & 6.9 & 4.2 & 8.0 & 3.9 \\
\bottomrule
\end{tabular*}
\caption{Loop closures of C-SLAM with ground-truth odometry, with ideal communication and over measured links. A run finds a revisit if it closes at least one true loop closure on it. \emph{All} runs use every loop closure, and \emph{between} runs use loop closures between robots only.}
\label{tab:cslam_loops}
\end{table*}

%% file: figures/cslam_maps.tex
\begin{figure*}[t]
  \centering
  \includegraphics[width=\textwidth]{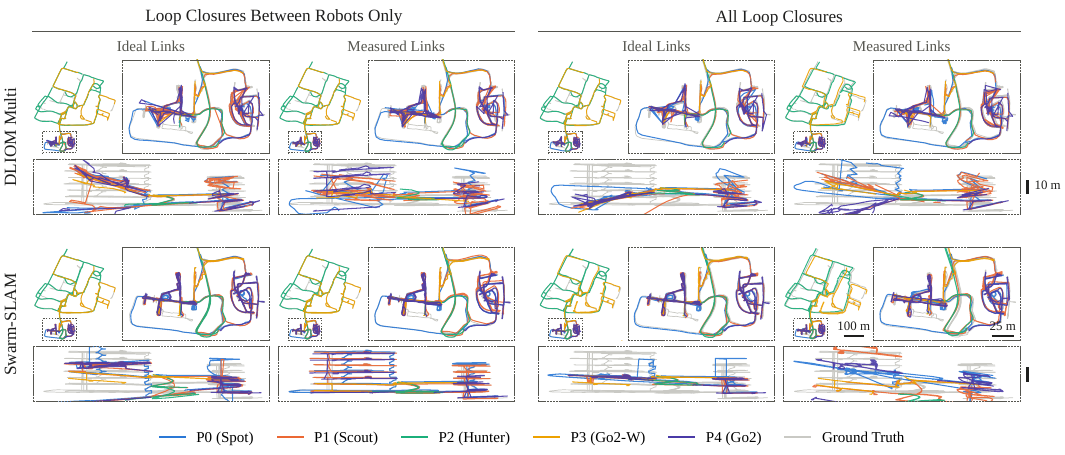}
  \caption{\textbf{C-SLAM team maps over ideal and measured links.} Final team map generated by DLIOM multi and Swarm-SLAM with LiDAR place recognition and ground-truth odometry.}
  \label{fig:cslam_maps}
\end{figure*}

%% file: figures/cslam_false_loops.tex
\begin{figure}[t]
  \centering
  \includegraphics[width=\columnwidth]{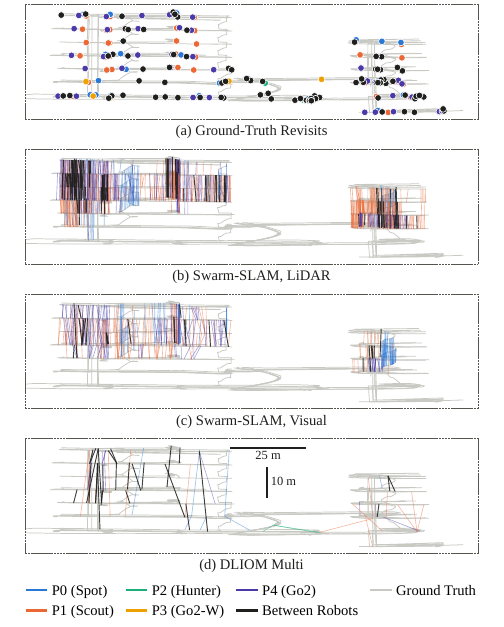}
  \caption{\textbf{False loop closures across floors.} (a)~The ground-truth revisits. (b)--(d)~The loop closures that join two different floors.}
  \label{fig:cslam_false_loops}
\end{figure}

%% file: sections/6b_discussion.tex
\section{Discussion}
\label{sec:discussion}

Our benchmark results point to several open challenges in how robot teams perceive, associate, and communicate in the field. We discuss each challenge together with the experiments that NeuROAM supports, followed by the limitations of the dataset and of our evaluation.

\vspace{2pt}\noindent\textbf{Local Estimation over Complete Routes.}
A C-SLAM system relies on each robot staying localized over its whole route, which remains difficult under NeuROAM's conditions (\cref{sec:results}). 
The LiDAR--inertial methods are the most accurate on individual sequences, while camera-based methods trade accuracy for coverage. None of the evaluated methods completes all three full recordings. 
Many of the failures, however, recur across methods and arise under three conditions, namely rapid motion with a degraded view, geometrically degenerate structure such as the bridge, elevator rides between floors etc. (\cref{sec:res-where}).
NeuROAM provides a test bed for these common challenges. Each of these conditions occurs on several robots, and the full recordings require methods to handle them over a whole route rather than within a single sequence.

\vspace{2pt}\noindent\textbf{Perceptual Aliasing.}
Even with exact odometry, both C-SLAM systems accept false loop closures between floors with similar layouts, and these closures can fold the floors onto each other (\cref{sec:cslam_aliasing}).
This suggests that current SLAM pipelines are not designed with perceptual aliasing in mind, a limitation that NeuROAM's repeated floor plans make clearly visible.
Place recognition and verification therefore need to tell apart places that look alike, rather than only retrieve places that look similar.
NeuROAM's ground-truth revisits within and between robots allow each loop closure to be scored as true or false. Methods can thus be evaluated on how many cross-floor matches they reject, and not only on how many revisits they find.

\vspace{2pt}\noindent\textbf{Deciding What to Share.}
Communication between field robots is typically intermittent, and in NeuROAM, robot pairs are connected for only a small fraction of the deployment (\cref{sec:cslam_comm}).
Under such conditions, an observation may not reach its recipient before the link is lost, so the order in which observations are shared determines which constraints become available to the team.
C-SLAM systems should therefore prioritize shared information by weighing its expected contribution to the team map, including the risk of a false match, against the likelihood that the link fails before delivery.
Because our experiments use exact odometry, loop closures between robots serve only to merge the robots' maps. With drifting local estimates, additional true loop closures are required to correct the drift, which changes the value of each shared observation.
Since the measured links can be replayed, NeuROAM allows sharing policies to be compared under identical connectivity, with either exact or estimated odometry (\cref{sec:enables}).

\vspace{2pt}\noindent\textbf{Limitations.}
NeuROAM was recorded in a single session on one campus, so it does not capture long-term change.
The robots were teleoperated, and their routes and the places where they meet therefore reflect the operators' choices rather than an autonomous exploration policy.
For P3 (Go2-W) and P4 (Go2), only the three longest segments are released, because their full recordings are interrupted by frequent stops.
In addition, the radio monitors on some robots stopped logging for parts of the collection, most notably on P4 (Go2) during its last segment. We treat intervals without logs as disconnected, so the reported connectivity is a lower bound.
The replay used in the C-SLAM experiments with measured links reproduces each link's measured state and throughput, but it does not model latency, packet loss, or the radio channel that the links share.
Finally, our C-SLAM evaluation covers only two systems, both run with exact odometry, and therefore does not show how the results would change in the presence of odometric drift.

%% file: sections/7_conclusion.tex
\section{Conclusion}
\label{sec:conclusion}

We presented NeuROAM, a multi-robot dataset collected by five heterogeneous robots operating simultaneously on Northeastern University's Boston campus.
The robots use a common sensor and radio payload design, GNSS-disciplined timing, and ground truth in a shared world frame.
The release comprises 67 sequences spanning 3.95\,h and 12.7\,km, including 28 elevator rides.

Our benchmark results highlight open challenges in how robot teams perceive, associate, and communicate. 
To perceive reliably, robots must sustain localization under the conditions in which existing SLAM methods repeatedly fail, including rapid motion with degraded visibility, geometrically degenerate surroundings, elevator rides etc. Because these failures are shared across methods, further progress depends on how robustly SLAM systems handle these conditions.
To associate observations correctly, robots must distinguish physically distinct places that look alike. Even with exact odometry, perceptual aliasing is the principal source of error in the NeuROAM team maps.  Place recognition for C-SLAM should therefore pair retrieval with stronger verification.
To communicate effectively over intermittent links, robots must prioritize observations by their expected contribution to the team map. 
These challenges are coupled, as the available links determine which associations a team can form, and the accuracy of each robot's localization determines how useful its observations are to the team.
These findings motivate treating perception, association, and communication as interconnected problems rather than as independent components of collaborative SLAM.

NeuROAM supports studying these challenges jointly, as its robots operate in the same environment during one deployment, revisit each other's routes, and communicate over links that were measured as they moved.
We release the data, calibration, ground truth, radio logs, and payload design to support reproducible evaluation and extensions to additional robots, environments, and recording sessions.

\clearpage
\makeatletter\global\@colroom\@colht\global\vsize\@colht\makeatother

%% file: sections/8_supplementary.tex
\label{MainLastPage}\clearpage
\setcounter{page}{1}
\renewcommand{\thepage}{S\arabic{page}}
\twocolumn[{\sagesf\raggedright
  {\normalsize\textbf{Supplementary Material for}\par}\vskip 3pt{\titlesize\textbf{\papertitle}\par}\vskip 8pt}]
\phantomsection
\addcontentsline{toc}{section}{Supplementary Material}
\setcounter{section}{0}
\renewcommand{\thesection}{S\arabic{section}}
\renewcommand{\theHsection}{S\arabic{section}}
\setcounter{figure}{0}
\renewcommand{\thefigure}{S\arabic{figure}}
\renewcommand{\theHfigure}{S\arabic{figure}}
\setcounter{table}{0}
\renewcommand{\thetable}{S\arabic{table}}
\renewcommand{\theHtable}{S\arabic{table}}

\input{sections/supplementary/1_calibration}

\input{sections/supplementary/2_benchmark_configuration}

\input{sections/supplementary/3_benchmark_evaluation}

%% file: sections/supplementary/1_calibration.tex
\section{Calibration}
\label{sec:supp-calib}

\Cref{tab:calibration} gives the calibration results of all five payloads, obtained as described in \cref{sec:calibration} and released per payload in the Kalibr format. \Cref{fig:calib_overlay} checks these results visually by projecting LiDAR sweeps into the left camera with the released calibration. On all five payloads, the projected points line up with people, door and window frames, and pillars.

\input{tables/calibration}
\input{figures/calib_overlay}

%% file: tables/calibration.tex
\begin{table}[b]
\centering
\scriptsize
\setlength{\tabcolsep}{2pt}
\begin{tabular}{@{}l l r r r r r r r@{}}
\toprule
 & \multicolumn{2}{c}{\textbf{Stereo}} & \multicolumn{2}{c}{\textbf{Camera--IMU}} &
  \multicolumn{4}{c}{\textbf{Camera--LiDAR}} \\
\cmidrule(lr){2-3} \cmidrule(lr){4-5} \cmidrule(l){6-9}
\textbf{P} & $b$ [mm] & $f_x$ [px] & $\|t\|$ [mm] & lag [ms]
  & $x$ & $y$ & $z$ & lag [ms] \\
\midrule
P0 (Spot) & 222.7 & 1469.4 & 184.0 & 10.9 & $+110$ & $-118$ & $-205$ & 20.0 \\
P1 (Scout) & 222.0 & 1473.6 & 158.4 & 10.0 & $+105$ & $-110$ & $-231$ & 20.1 \\
P2 (Hunter) & 223.3 & 1463.9 & 153.0 & 9.0 & $+110$ & $-112$ & $-221$ & 20.5 \\
P3 (Go2-W) & 223.0 & 1472.5 & 206.1 & 9.8 & $+112$ & $-115$ & $-205$ & 20.5 \\
P4 (Go2) & 221.6 & 1464.7 & 166.4 & 11.2 & $+113$ & $-117$ & $-222$ & 19.1 \\
\bottomrule
\end{tabular}
\caption{Calibration results per payload. The stereo baseline is $b$, the focal length of \texttt{cam0} is $f_x$, and the camera--IMU lever arm is $\|t\|$. Each lag is the delay of the camera timestamp relative to the IMU or LiDAR timestamp of the same instant. The camera--IMU lag is the final time offset from the online calibration. The LiDAR origin is given in the frame of the physically left camera, with $x$ to the right, $y$ down, and $z$ forward. Its lateral and vertical components are accurate to about $\pm$5\,mm.}
\label{tab:calibration}
\end{table}

%% file: figures/calib_overlay.tex
\begin{figure*}[t]
  \centering
  \includegraphics[width=\textwidth]{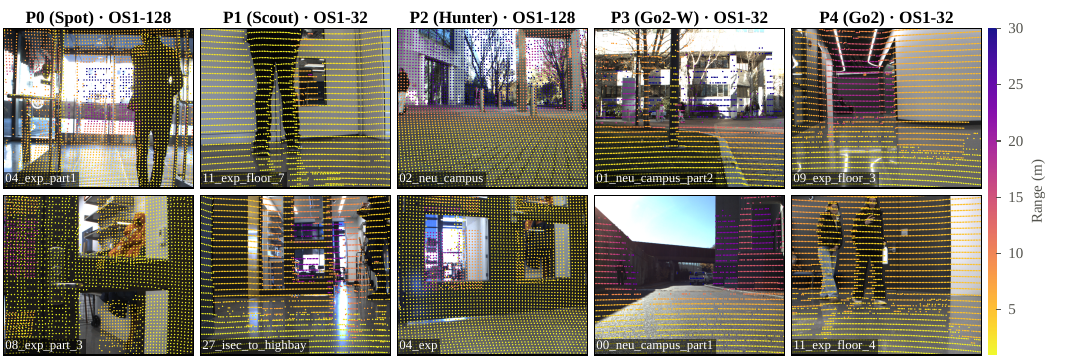}
  \caption{\textbf{LiDAR--camera overlay.} LiDAR sweeps projected into the left camera with the released intrinsics, camera--LiDAR extrinsic, and time offset, with points colored by range.}
  \label{fig:calib_overlay}
\end{figure*}

%% file: sections/supplementary/2_benchmark_configuration.tex
\section{Benchmark Configuration}
\label{sec:supp-config}

This section describes the inputs, configuration changes, and implementation patches used to evaluate each method in \cref{sec:experiments}.

\vspace{2pt}\noindent\textbf{Shared inputs.}
All camera-based methods use the same images, extracted from the recordings at 1224$\times$1024 pixels in 8-bit color at 20\,Hz. Any undistortion, resizing, or frame subsampling specific to a method is described with that method below. Visual--inertial methods use the VN-100 IMU at 200\,Hz. Stereo methods receive the physically left camera as their first camera. On P0 (Spot) and P4 (Go2), this is Kalibr's \texttt{cam1}, and on the other payloads it is \texttt{cam0}. Methods that require a camera calibration use the Kalibr calibration of their payload, with the camera--IMU time offset replaced by the final online estimate (\cref{tab:calibration}).

\vspace{2pt}\noindent\textbf{Hardware.}
All SLAM methods run in Docker containers on a single desktop computer with an Intel Core i9-13900K CPU, 128\,GB of RAM, and an NVIDIA GeForce RTX~3090 GPU with 24\,GB of memory. The C-SLAM systems process the recordings in real time, with their memory capped at 96\,GB.

\vspace{2pt}\noindent\textbf{ORB-SLAM3} (stereo and stereo--inertial).
We use upstream commit \texttt{4452a3c} and supply every stereo frame in real time. To detect more features in low-contrast images, we increase the number of ORB features from 1200 to 4000 and lower the FAST thresholds from 20 and 7 to 10 and 3. We also match features over a wider range of scales by increasing the scale factor from 1.2 to 1.3 and the number of pyramid levels from 8 to 10. On \texttt{06\_exp\_part2} of P0 (Spot), these changes prevent a crash, increase coverage from 32\,\% to 48\,\%, and halve the number of map resets. All other settings follow the upstream configuration.
ORB-SLAM3 has a known race condition during map resets, and runs affected by it are repeated once. On six stereo--inertial entries in \cref{tab:bench_all}, the upstream code crashes during keyframe culling or when processing a frame without IMU samples. Because ORB-SLAM3 exports its trajectory only on exit, these crashes leave no trajectory. For these entries, we report runs of a build with guards around the affected code paths. Two of the guards allow the affected frame to be tracked with visual-only or keyframe-based inertial optimization, and the remaining guards prevent the crash without changing how frames are tracked. We evaluate the poses of all frames in the largest map. ORB-SLAM3 reports these poses in the rectified left-camera frame for stereo runs and in the IMU body frame for stereo--inertial runs.

\vspace{2pt}\noindent\textbf{VINS-Fusion.}
We use upstream commit \texttt{be55a93}, ported to OpenCV~4, with the EuRoC stereo--inertial configuration and its IMU noise parameters. Following the upstream RealSense configuration, we enable online estimation of the camera--IMU time offset, and we set gravity to its local value of 9.8036\,m\,s$^{-2}$. VINS-Fusion receives the same real-time image stream as ORB-SLAM3 and processes every second frame.
We evaluate the keyframe poses produced by the loop-closure node. These poses are missing in two situations even when tracking succeeds. The loop-closure node discards the first ten keyframes, and the estimator creates no keyframes while the robot is stationary. The coverage criteria in \cref{sec:supp-eval} account for both. On three sequences that begin while the robot is moving, initialization diverges. For these sequences, we report runs started 5\,s later but still measure coverage over the entire sequence. On the full recording of P0 (Spot), VINS-Fusion diverges during three of the four elevator rides and does not recover.

\vspace{2pt}\noindent\textbf{Basalt.}
We use Basalt 0.1.7, built from source. The release binary exports its trajectory only after a run finishes, so our only change to the code is to export each pose as soon as it is estimated. A run that crashes therefore still provides the poses estimated before the crash.
We use the EuRoC configuration, whose accelerometer white-noise density of 0.016\,m\,s$^{-2}$\,Hz$^{-1/2}$ is about five times the value of 0.003\,m\,s$^{-2}$\,Hz$^{-1/2}$ calibrated for our IMU at rest. With the calibrated value, the release binary fails on 12 of the 25 sequences in \cref{tab:bench_all}, whereas with the EuRoC value it fails on six, so we use the EuRoC value throughout the benchmark. Because our build keeps the poses estimated before a crash, four of these six runs are reported as incomplete in \cref{tab:bench_all}, and two as failed. This choice matters most on the legged platforms, whose foot strikes produce repeated acceleration peaks during locomotion (\cref{fig:imu_shocks}). The larger value reduces accuracy on the smoothly moving P1 (Scout), where the ATE on \texttt{11\_exp\_floor\_7} increases from 0.44 to 0.81\,m.
Basalt is nondeterministic, and repeated runs with identical inputs can complete, diverge, or fail a consistency check during marginalization. We therefore run each benchmark entry three times, rank the three runs, and report the median.

\vspace{2pt}\noindent\textbf{DROID-SLAM} (monocular and stereo).
We use upstream commit \texttt{2dfd39f} with its published weights and the thresholds in its \texttt{demo.py}. Images are resized to $480\times400$ pixels, and every third frame is processed. Monocular runs use undistorted \texttt{cam0} images. The only change to the configuration is a larger keyframe buffer, sized so that each sequence fits. DROID-SLAM's stereo bundle adjustment assumes a baseline of 0.1\,m, so we scale its estimated translations by the ratio of the calibrated baseline to 0.1\,m.
The \texttt{02\_neu\_campus} sequence of P2 (Hunter) spans about 3\,km and 38\,min and does not fit in GPU memory as a single run. We therefore process it in three segments of about 12\,min each, using every sixth frame, align each segment to the ground truth separately, and concatenate the aligned trajectories. The reported errors for this sequence therefore do not describe an uninterrupted run and cannot be compared directly with errors obtained from a single alignment. MASt3R-SLAM and VGGT-SLAM~2.0 are evaluated on this sequence with the same segmentation and alignment.

\vspace{2pt}\noindent\textbf{MASt3R-SLAM.}
We use upstream commit \texttt{e6f4e3d} with its published checkpoints and its calibrated configuration, which processes every second undistorted \texttt{cam0} image. We relax relocalization by reducing the minimum match fraction it requires from 0.3 to 0.1 and, as in the upstream ETH3D configuration, by disabling its strict mode. MASt3R-SLAM exports keyframe poses only.
Global optimization runs in a separate process whose memory use grows with the number of keyframes, and on eight sequences this process runs out of GPU memory. Tracking then continues without global optimization, as in the upstream implementation. On \texttt{00\_neu\_campus\_part1} of P3 (Go2-W), every attempt also fills the keyframe buffer, whose size is limited by GPU memory, and produces no trajectory. \Cref{tab:bench_all} marks this entry OOM. 

\vspace{2pt}\noindent\textbf{VGGT-SLAM~2.0.}
We use upstream commit \texttt{35327ac} with its published weights and default settings, including loop closure, on the raw \texttt{cam0} images without undistortion. 
The method runs without camera calibration. It predicts the focal length and assumes that the principal point lies at the image center, and we use the same principal point when relating its camera frame to the ground truth. Like MASt3R-SLAM, it exports keyframe poses only.
VGGT-SLAM~2.0 aligns submaps using projective transforms in SL(4). Decomposing such a transform into a camera pose can yield a reflected coordinate frame, on which the upstream trajectory exporter crashes and writes no further poses. We therefore omit the reflected poses from the exported trajectory. As with any other gap, the gaps they leave count as untracked when they exceed 20\,s (\cref{sec:supp-eval}).

\vspace{2pt}\noindent\textbf{LIO-SAM.}
We use upstream commit \texttt{08af3f3} of the ROS~2 branch with the VN-100 IMU and loop closure enabled. We evaluate the final keyframe trajectory, which includes the corrections from all loop closures. LIO-SAM deskews each sweep for rotation only, so each estimated position is that of the middle of the sweep, about 50\,ms after the timestamp of the pose. We do not correct for this offset and evaluate the poses at their reported timestamps, as for the other methods.
Because the keyframe trajectory contains no poses while the robot is stationary or nearly stationary, such intervals count as untracked when they exceed 20\,s. They leave 6\,\% of the path length of \texttt{00\_init} of P2 (Hunter) untracked. 

\vspace{2pt}\noindent\textbf{DLIOM.}
We use upstream commit \texttt{b83b5eb} without modification with its default settings. 
DLIOM receives the Ouster point clouds and the measurements of the Ouster's built-in IMU.

\input{figures/supp_swarmpp}

\vspace{2pt}\noindent\textbf{Swarm-SLAM.}
We build Swarm-SLAM~\cite{lajoie2023swarm} from commit \texttt{fccf887} of its \texttt{cslam} package and correct five implementation faults that NeuROAM exposed (\cref{fig:supp_swarmpp}). All Swarm-SLAM results in this paper include these fixes.

\begin{enumerate}
    \item LiDAR loop closures enter the pose graph with their transformation inverted (\cref{fig:supp_swarmpp}a).
    \item Visual loop closures between robots omit the other robot's camera-to-body transformation, which places that robot's body at its camera (\cref{fig:supp_swarmpp}b).
    \item In the back end, an array indexed by robot ID is sized by the number of neighbors, which causes out-of-bounds memory access.
    \item GTSAM's recursive elimination overflows the stacks of its worker threads under heavy load and crashes the back end.
    \item Robots pass a buffer offset where a keyframe ID is expected. Once a teammate has been out of range, they therefore retransmit place descriptors and candidate matches that were already sent (\cref{fig:supp_swarmpp}c).
\end{enumerate}

The fifth fault becomes consequential under intermittent communication. Each robot buffers descriptors that have not yet reached every teammate. When a teammate leaves communication range, the buffer extends back to the last descriptor sent to it. The indexing error causes robots to republish the end of this buffer every 0.5\,s (\cref{fig:supp_swarmpp}c). Under ideal communication, the buffer contains only one or two descriptors, and the effect is negligible. With and without the fix, the team maps differ by at most 0.4\,m, and the number of detected revisits differs by at most one.

Under measured communication, repeated transmissions flood the available links (\cref{fig:supp_swarmpp}d, \cref{tab:cslam_swarmpp}). In the LiDAR run without the fix, the robots publish 83\,GB of descriptors, of which 4\,GB are delivered. Heartbeat messages used to detect teammates queue behind these descriptors. With the fix, the robots publish 0.7\,GB, and heartbeats arrive whenever a link is available. Swarm-SLAM then finds 206 inter-robot LiDAR loop closures instead of 60 and merges all five robots in every run. Visual place recognition benefits less because its descriptors are smaller, detecting 40 inter-robot revisits instead of 31.

We also change two parameters and the ScanContext implementation. The broker, which selects the candidate loop closures between robots for the whole team, selects one candidate per second for both place-recognition modalities, whereas the upstream LiDAR configuration selects one every 5\,s. We also reduce the time an optimizing robot waits for requested pose graphs from 3600\,s to 60\,s, the value of the visual configuration, so that a request lost on a link that goes down does not stall optimization for the rest of the run. Finally, we vectorize ScanContext without changing its descriptors. With the original Python loop implementation, robots running in real time skip 50--70\,\% of their keyframes.

Swarm-SLAM does not maintain a separate team map. After optimization, each participating robot retains its estimates in the optimizing robot's frame, even after communication is lost. Our build logs these frame assignments. We evaluate the final estimates of robots sharing a frame as the team map, using a single alignment to ground truth.

\input{tables/cslam_swarmpp}
\input{figures/supp_gt_revisits}

\vspace{2pt}\noindent\textbf{DLIOM multi.}
We run DLIOM with PinNet descriptors under ROS~2 Jazzy. PinNet computes a descriptor for each keyframe, and GICP verifies inter-robot matches. A map node searches for loop closures within 20\,m and merges another robot's pose graph when a match passes pairwise consistency maximization (PCM).
We use voxel sizes of 0.2\,m for odometry and 0.5\,m for the map node. For intra-robot matching, we retain PinNet's code default, which requires candidate keyframes to be more than 20 keyframes apart.
We make three implementation changes. PinNet skips keyframes with too few points for its network, such as those taken at elevator doors, which otherwise crash the PinNet node. Keyframes received from other robots are downsampled with the same 0.5\,m voxel grid as a robot's own keyframes, without which the map nodes exceed the 96\,GB memory limit. Loop closures within a robot pass the same PCM check as matches between robots, since registrations that turn a scan upside down otherwise enter the graph and can crash the map node.
DLIOM multi does not maintain a separate team map. Each robot merges received maps into its own. We evaluate the map containing the most robots, breaking ties by the lowest ATE.

%% file: figures/supp_swarmpp.tex
\begin{figure*}[t]
  \centering
  \includegraphics[width=\textwidth]{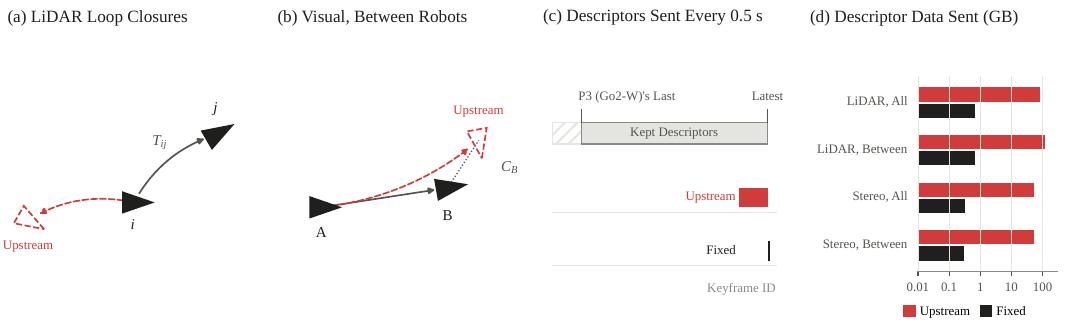}
  \caption{\textbf{Implementation faults corrected in Swarm-SLAM.}
(a)~Fault (1) in a LiDAR loop closure between keyframes $i$ and~$j$. Registration returns $T_{ji}$, but the upstream implementation inserts it as $T_{ij}$, placing $j$ at the dashed pose.
(b)~Fault (2) in a visual loop closure between robots A and~B. The upstream implementation treats B's camera-to-body transform $C_B$ as the identity, placing B's body at its camera, shown dashed.
(c)~Fault (5) in descriptor transmission, repeated every 0.5\,s. The robot retains descriptors after the last one sent to the teammate that has been out of range longest, P3 (Go2-W) in this example. Even when no new descriptor is available, the upstream implementation retransmits the newest buffered descriptors. The corrected implementation publishes only new descriptors.
(d)~Total descriptor data published by all five robots during replay of the measured links, with and without fix (5), shown on a logarithmic scale.}
  \label{fig:supp_swarmpp}
\end{figure*}

%% file: tables/cslam_swarmpp.tex
\begin{table}[t]
\centering
\footnotesize
\setlength{\tabcolsep}{4pt}
\begin{tabular*}{\columnwidth}{@{}l@{\extracolsep{\fill}}rrr@{}}
\toprule
 & Descriptors & Heartbeats & Timed-out \\
 & sent (GB) & delivered (\%) & optimizations \\
\midrule
\textbf{Without fix (5)} & & & \\
\quad LiDAR, all & 82.6 & 10.6 & 17 \\
\quad LiDAR, between & 120.1 & 12.8 & 16 \\
\quad visual, all & 54.3 & 14.2 & 22 \\
\quad visual, between & 54.3 & 14.1 & 21 \\
\addlinespace
\textbf{With fix (5)} & & & \\
\quad LiDAR, all & 0.68 & 14.3 & 14 \\
\quad LiDAR, between & 0.65 & 14.1 & 18 \\
\quad visual, all & 0.33 & 14.3 & 15 \\
\quad visual, between & 0.31 & 14.3 & 21 \\
\bottomrule
\end{tabular*}
\caption{Communication of Swarm-SLAM over the measured links, without and with fix (5), which stops robots from retransmitting place descriptors. Descriptors sent is the total size of the place descriptors that the five robots publish. Heartbeats delivered is the share of heartbeats that reach their recipient. For comparison, a pair of robots is linked 14.2\,\% of the time. Timed-out optimizations counts the optimizations that are abandoned after waiting 60\,s for a requested pose graph.}
\label{tab:cslam_swarmpp}
\end{table}

%% file: figures/supp_gt_revisits.tex
\begin{figure*}[t]
  \centering
  \includegraphics[width=\textwidth]{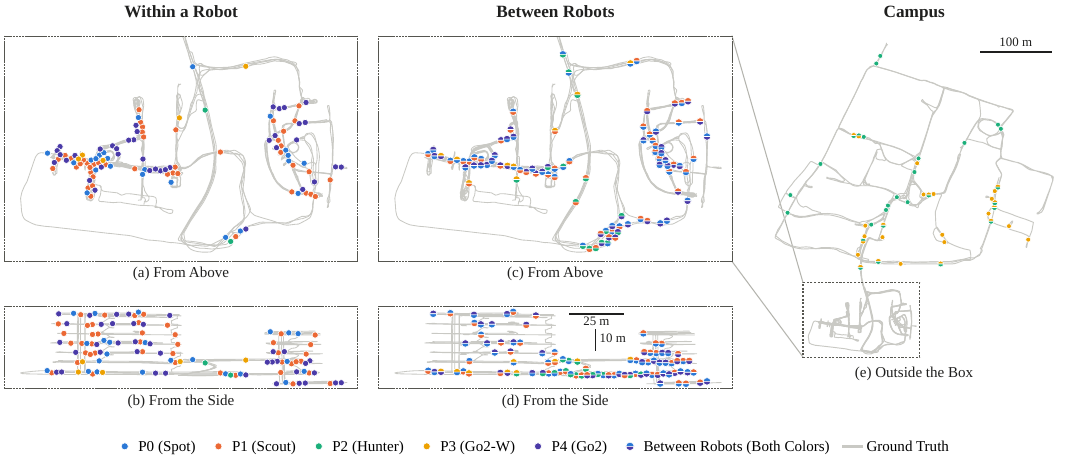}
  \caption{\textbf{Ground-truth revisits.} Each dot marks one revisit (\cref{sec:gt}) on its later pass, shifted slightly along the pass where dots would otherwise overlap. The 143 revisits within a robot are drawn in that robot's color, and the 103 revisits between robots in the colors of both robots, with the revisiting robot's color in the upper half. (a), (b)~Revisits within a robot and (c), (d)~revisits between robots in the dashed box around ISEC and EXP, from above and from the side, at true scale. (e)~The revisits on the remaining campus.}
  \label{fig:supp_gt_revisits}
\end{figure*}

%% file: sections/supplementary/3_benchmark_evaluation.tex
\section{Benchmark Evaluation}
\label{sec:supp-eval}

This section describes how we compute the metrics defined in \cref{sec:experiments}.

\vspace{2pt}\noindent\textbf{Common frame and clock.}
Each method reports poses $\mathbf{E}_k = \mathbf{T}_{\mathrm{w}',s}(t_k)$ of its own sensor frame $s$, which is a camera, a rectified camera, or an IMU body.
We carry each estimate into the ground-truth body frame, $\mathbf{T}_{\mathrm{w}',\mathrm{imu}}(t_k) = \mathbf{E}_k\,\mathbf{T}_{\mathrm{imu},s}^{-1}$, where $\mathbf{T}_{\mathrm{imu},s} = \mathbf{T}_{\mathrm{imu},\mathrm{lidar}}\,\mathbf{T}_{\mathrm{lidar},s}$ and $\mathbf{T}_{\mathrm{lidar},s}$ is assembled for each method from the calibrated extrinsics (\cref{sec:calibration}).
We shift camera timestamps onto the LiDAR clock by the camera--LiDAR calibrated offset in \cref{tab:calibration}.

\vspace{2pt}\noindent\textbf{Trajectory errors.}
The ATE is computed after SE(3) alignment, or after Sim(3) alignment for the monocular methods, whose scale is fitted on the camera positions.
RPE$_t$ and RPE$_r$ are the RMSE of the translation and rotation errors over consecutive, non-overlapping stretches of 1\,m of ground-truth path, without alignment.
Monocular estimates are scaled by their Sim(3) factor, and stretches across a tracking gap are dropped.

\vspace{2pt}\noindent\textbf{Coverage and completion.}
Coverage treats gaps of more than 20\,s between estimated poses as untracked. This threshold accommodates methods such as MASt3R-SLAM and VGGT-SLAM~2.0, which export keyframe poses only and may produce no new poses during stationary or slow motion despite maintaining tracking. 
A run is classified as complete if its coverage rounds to 100\,\%. We also classify twelve runs with 97.6--99.4\,\% coverage as complete after checking their uncovered intervals against ground truth. In six runs, four of LIO-SAM and two of VGGT-SLAM~2.0, these intervals are stationary periods without keyframes, with at most 1.1\,m of displacement. In five runs, one of stereo--inertial ORB-SLAM3 and four of VINS-Fusion, tracking starts at most 2\,s late. In one run of MASt3R-SLAM, the last second has no keyframe.

A run is classified as failed (\ding{55}) if it exports no trajectory, if it diverges, or if its poses cover less than 1\,\% of the ground-truth path. A run that crashes after exporting poses is scored on those poses. Divergence is defined as an aligned path length differing from ground truth by more than a factor of ten, or a monocular alignment scale outside $[10^{-3},10^{3}]$.

\vspace{2pt}\noindent\textbf{Local scale.}
To quantify the scale drift of the monocular methods in \cref{sec:results}, we divide each continuously tracked stretch into consecutive windows of 20\,m of ground-truth path and align each window to the ground truth separately with Sim(3). The local scale of a window is the inverse of its fitted alignment scale, so a value of 1 means that the estimate has the correct size there and 0.5 that it is half as large. Windows of 10, 30, and 50\,m lead to the same conclusions.

\vspace{2pt}\noindent\textbf{C-SLAM loop closures (\cref{tab:cslam_loops}).} Ground-truth revisits are defined in \cref{sec:gt} and shown in \cref{fig:supp_gt_revisits}.
A revisit is detected if a run establishes at least one true loop closure between a keyframe on the revisit and a keyframe on the corresponding earlier path. To classify a loop closure, we look up the ground-truth poses of its two keyframes at their timestamps. It is classified as true if these poses are within 5\,m horizontally and 1.5\,m vertically, and as \emph{false, another floor} if they are separated vertically by more than 1.5\,m. A robot is considered merged if its entire trajectory is included in the team map.